\pdfoutput=1
\documentclass[conference]{IEEEtran}

\usepackage[T1]{fontenc}
\usepackage{times}
\usepackage[numbers,sort&compress]{natbib}
\usepackage{graphicx,booktabs,amsmath,xcolor}
\newif\ifRSSSubmission
\RSSSubmissiontrue
\PassOptionsToPackage{final}{changes}
\input{useful_packages}

\newcommand{\captionbelowtable}{}
\newcommand{\benchfont}{}
\newcommand{\tablecaption}[2]{\caption{#1}\label{#2}}
\definecolor{tabAccent}{HTML}{174E69}
\definecolor{tabRule}{HTML}{C5CBCE}
\definecolor{tabGroup}{HTML}{5B6670}
\definecolor{tabOurs}{HTML}{E8F1F2}
\newcommand{\tabtop}{\arrayrulecolor{tabAccent}\specialrule{0.9pt}{0pt}{2pt}\arrayrulecolor{tabRule}}
\newcommand{\tabmid}{\specialrule{0.4pt}{1.5pt}{1.5pt}}
\newcommand{\tabbottom}{\arrayrulecolor{tabAccent}\specialrule{0.9pt}{2pt}{0pt}\arrayrulecolor{black}}
\newcommand{\tabhead}[1]{\textcolor{tabAccent}{\bfseries #1}}
\newcommand{\tabgroup}[1]{\textcolor{tabGroup}{\scshape #1}}
\newcommand{\oursrow}{\rowcolor{tabOurs}}

\makeatletter
\def\tablename{Tab.}
\long\def\@makecaption#1#2{%
  \ifx\@captype\@IEEEtablestring\else\@IEEEfigurecaptionsepspace\fi
  \setbox\@tempboxa\hbox{\normalfont\footnotesize {\bfseries #1.}~~ #2}%
  \ifdim\wd\@tempboxa>\hsize
    \setbox\@tempboxa\hbox{\normalfont\footnotesize {\bfseries #1.}~~ }%
    \parbox[t]{\hsize}{\normalfont\footnotesize\noindent\unhbox\@tempboxa#2}%
  \else
    \hbox to\hsize{\normalfont\footnotesize\hfil\box\@tempboxa\hfil}%
  \fi
  \ifx\@captype\@IEEEtablestring\@IEEEtablecaptionsepspace\fi}
\makeatother

\usepackage{pgfplots}
\usepgfplotslibrary{fillbetween}
\pgfplotsset{compat=1.18}
\pdfmapline{+exo-regular Exo-Regular "ECEncoding ReEncodeFont" <ec.enc <figs/src/fonts/exo-regular.pfb}
\pdfmapline{+exo-medium Exo-Medium "ECEncoding ReEncodeFont" <ec.enc <figs/src/fonts/exo-medium.pfb}
\pdfmapline{+exo-bold Exo-Bold "ECEncoding ReEncodeFont" <ec.enc <figs/src/fonts/exo-bold.pfb}
\DeclareFontFamily{T1}{simonexo}{}
\DeclareFontShape{T1}{simonexo}{m}{n}{<->figs/src/fonts/exo-regular}{}
\DeclareFontShape{T1}{simonexo}{medium}{n}{<->figs/src/fonts/exo-medium}{}
\DeclareFontShape{T1}{simonexo}{b}{n}{<->figs/src/fonts/exo-bold}{}
\DeclareFontShape{T1}{simonexo}{bx}{n}{<->ssub*simonexo/b/n}{}
\newcommand{\plotfont}{\fontencoding{T1}\fontfamily{simonexo}\selectfont}
\newcommand{\plotmediumseries}{\fontseries{medium}\selectfont}

\newenvironment{simonplot}{%
  \plotfont
  \pgfkeys{/pgf/number format/assume math mode=true}%
}{}

\definecolor{plotBlue}{HTML}{54788B}
\definecolor{plotTeal}{HTML}{698D81}
\definecolor{plotClay}{HTML}{B18572}
\definecolor{plotViolet}{HTML}{94849D}
\definecolor{plotInk}{HTML}{35434A}
\definecolor{plotAxis}{HTML}{9EA9AD}
\definecolor{plotGrid}{HTML}{E5E9EA}
\definecolor{studyTeal}{HTML}{2F7F83}
\definecolor{studyRose}{HTML}{A75F79}
\newcommand{\resultlabelfont}{\plotfont\fontsize{7.25}{8}\selectfont}

\pgfplotsset{
  paper axis/.style={
    axis lines*=left, axis line style={plotAxis, line width=.45pt},
    tick align=outside, tick style={plotAxis, line width=.45pt},
    ymajorgrids, grid style={plotGrid, line width=.35pt},
    tick label style={text=plotInk}, label style={text=plotInk},
    title style={text=plotInk},
  },
  results axis/.style={
    paper axis, scale only axis, major tick length=1.7pt,
    tick label style={font=\resultlabelfont, inner sep=1.4pt},
    label style={font=\plotfont\footnotesize\plotmediumseries, inner sep=1.4pt},
  },
}

\definecolor{referenceTeal}{HTML}{107787}
\usepackage[
  colorlinks=true,
  allcolors=referenceTeal,
  allbordercolors=referenceTeal,
  pagebackref=true,
]{hyperref}
\renewcommand*{\backref}[1]{}
\renewcommand*{\backrefalt}[4]{\ifnum #1>0 #2\fi}

\newcommand{\prog}{\textcolor{referenceTeal}{\boldsymbol{\mathcal{P}}}}
\newcommand{\progterm}[1]{\textcolor{referenceTeal}{\textbf{\emph{#1}}}}
\makeatletter
\newcommand{\dBase}{\@ifnextchar[{\simon@dBase}{\textcolor{referenceTeal}{\boldsymbol{\Delta\mathcal{B}}}}}
\def\simon@dBase[#1]{\textcolor{referenceTeal}{\boldsymbol{\Delta\mathcal{B}_{#1}}}}
\newcommand{\dEE}{\@ifnextchar[{\simon@dEE}{\textcolor{referenceTeal}{\boldsymbol{\Delta\mathcal{E}}}}}
\def\simon@dEE[#1]{\textcolor{referenceTeal}{\boldsymbol{\Delta\mathcal{E}_{#1}}}}
\makeatother

\makeatletter
\newcommand{\teaserfigure}{%
  \@ifpackageloaded{caption}{\captionsetup{type=figure}}{\def\@captype{figure}}}
\makeatother

\makeatletter
\newif\ifapptoc@on
\newcommand{\apptocmark}{}%
\def\apptoc@split#1{\def\apptoc@all{#1}\apptoc@split@i#1\@nnil: \@nnil\@nil}
\def\apptoc@split@i#1: #2\@nnil#3\@nil{\def\apptoc@tit{#2}\apptoc@split@ii#1\@nnil~\@nnil\@nil}
\def\apptoc@split@ii#1~#2\@nnil#3\@nil{\def\apptoc@lab{#2}\ifx\apptoc@lab\@empty\let\apptoc@tit\apptoc@all\fi}
\def\apptoc@label#1{\hbox to\hangindent{\color{referenceTeal}#1\hfil}}
\def\apptoc@row#1#2#3#4#5#6#7{%
  \begingroup
    #1\parindent\z@ \parskip\z@skip
    \leftskip#2\relax \hangindent#3\relax \hangafter\@ne
    \rightskip2.1em\@plus1fil\relax \parfillskip-2.1em\relax
    \hyphenpenalty\@M \exhyphenpenalty\@M \interlinepenalty\@M
    \pdfprotrudechars\z@ \pdfadjustspacing\z@%
    \noindent\hyperlink{#7}{#4\nobreak#5\nobreak\hbox to1.15em{\hss\color{referenceTeal}#6}}\par
  \endgroup
  \penalty\@M}
\def\apptoc@row@section#1#2#3{%
  \apptoc@split{#1}%
  \penalty\z@ \addvspace{5.5pt}%
  \apptoc@row{\normalfont\small}{\z@}{1.45em}%
    {\ifx\apptoc@lab\@empty\else\apptoc@label{\bfseries\apptoc@lab}\fi{\color{black}\apptoc@tit}}%
    {\hskip.8em\@plus1fill}{#2}{#3}}
\def\apptoc@row@subsection#1#2#3{%
  \apptoc@row{\normalfont\footnotesize}{13.05pt}{2.85em}{{\color{plotInk}#1}}%
    {\hskip.55em{\color{plotAxis}\nobreak\leaders\hbox to.62em{\hss.\hss}\hfill}\nobreak\hskip.3em}{#2}{#3}}
\def\apptoc@line#1#2#3#4{%
  \ifapptoc@on\expandafter\@firstofone\else\expandafter\@gobble\fi
  {\@ifundefined{apptoc@row@#1}{}{\@nameuse{apptoc@row@#1}{#2}{#3}{#4}}}}
\newcommand{\apptoc@list}{%
  \begingroup
    \apptoc@onfalse \let\apptocmark\apptoc@ontrue
    \let\contentsline\apptoc@line \let\numberline\apptoc@label
    \if@filesw\ifdefined\RerunFileCheck
      \RerunFileCheck{\jobname.toc}{\@ifundefined{tf@toc}{}{\immediate\closeout\tf@toc}}%
        {Rerun to get the appendix contents list right}%
    \fi\fi
    \@starttoc{toc}%
  \endgroup}
\newcommand{\appendixcontents}{%
  \twocolumn[{%
    \addtocontents{toc}{\protect\apptocmark}%
    \@nobreaktrue%
    \section*{\vrule height\topskip width\z@\relax Appendix Contents}%
    \begingroup
      \multicolsep\z@skip \raggedcolumns
      \begin{multicols}{2}
        \apptoc@list
      \end{multicols}
    \endgroup
    \@nobreakfalse%
    \vskip8pt
    {\color{plotAxis}\hrule height.4pt}%
    \vskip\dbltextfloatsep
  }]}
\makeatother

\title{{\scshape Do as SIMON Says}: Agentic \textbf{S}elf-\textbf{I}mproving \\\textbf{M}oti\textbf{on} Synthesis for Humanoid Robots}

\author{\authorblockN{Runpei Dong}
\authorblockA{
UIUC,
Amazon FAR}
\and
\authorblockN{Xialin He}
\authorblockA{UIUC,
Amazon FAR}
\and
\authorblockN{Saurabh Gupta$^{\dagger}$}
\authorblockA{UIUC}
\and
\authorblockN{C. Karen Liu$^{\dagger}$\thanks{$^{\dagger}$Co-advising.}}
\authorblockA{Stanford University,
Amazon FAR}
}

\hypersetup{
  unicode=true,
  pdftitle={Do as SIMON Says: Agentic Self-Improving Motion Synthesis for Humanoid Robots},
  pdfauthor={Runpei Dong, Xialin He, Saurabh Gupta, C. Karen Liu},
  pdfsubject={Agentic Self-Improving Motion Synthesis, Sim-to-Real Control, and Real-World Learning for Humanoid Robots},
  pdfkeywords={Humanoid Robots, Agentic Robot Learning, Self-Improving Motion Synthesis, Coding Agents, Recursive Self-Improvement, Whole-Body Control, Sim-to-Real Transfer, Real-World Agentic Learning, Motion Retargeting},
  pdfdisplaydoctitle=true,
  bookmarksnumbered=true,
  bookmarksopen=true,
  bookmarksopenlevel=1
}

\IEEEoverridecommandlockouts
\IEEEaftertitletext{%
  \vspace{-17.5pt}{\centering \href{https://simon-agentic-humanoid.github.io/}{\textcolor{runpei-orange}{\texttt{\textbf{simon-agentic-humanoid.github.io}}}}\par}\vspace{12pt}%
  \begin{minipage}{\textwidth}
    \teaserfigure
    \centering
    \input{figs/src/teaser_half_tikz}
    \par\vspace{-3pt}
    \caption{\textbf{Autonomous real-world executions on Unitree G1 without teleoperation.}
      \textit{Left (agentic sim-to-real):} SIMON's synthesized data trains a vision-language planner over \mbox{HERO-S} that autonomously controls G1 using \textit{only egocentric depth} across (a) navigation and crawling, (b) stairs, (c) box transportation, and (d) household tasks (quotes denote commands; crawling and household runs are qualitative, while Table~\ref{tab:real} quantifies the rest).
      \textit{Right (real-world agentic learning at test time):} SIMON learns directly on the real-world robot using \textit{only egocentric RGB-D} (without simulation or weight updates), with each task shown at its two stages: (e) snack restocking (\textit{``pick up the snack bag lying on the floor and place it on the top shelf~\ldots''}), (f) coke fetching (\textit{``open the red refrigerator, grasp the coke inside it and hold it in hand''}), and (g) bimanual sweeping of a paper ball into a dustpan.}
    \label{fig:hardware}
    \par\vspace{0.85\baselineskip}
  \end{minipage}%
}

\begin{document}
\maketitle

\setcounter{topnumber}{1}

\begin{figure*}[t]
  \centering
  \input{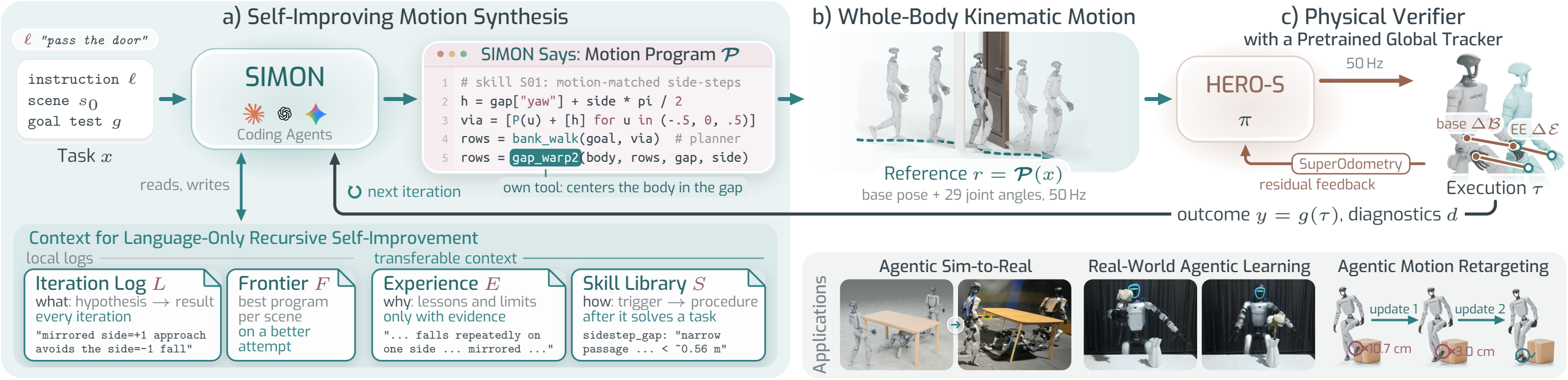}
  \caption{\textbf{SIMON overview.}
    (a) Given task $x=(\ell,s_0,g)$, SIMON reads and updates \emph{local logs} (log $L$, frontier $F$) and \emph{transferable context} (experience $E$, skill library $S$) without weight updates, writing a motion program $\prog$ with supplied and self-created tools (\eg, geometric path warps).
    (b) Running $\prog(x)$ yields a 50\,Hz whole-body reference $r$ (base pose and 29 joint angles).
    (c) A physical verifier executes $r$ via a pretrained global tracker (\eg, \mbox{HERO-S} with base $\Delta\mathcal{B}$ and EE $\Delta\mathcal{E}$ residual feedback), returning outcome $y=g(\tau)$ and diagnostics $d$ to iteratively revise $\prog$, powering applications (bottom).}
  \label{fig:overview}
  \vspace{-2pt}
\end{figure*}

\begin{abstract}
This paper studies agentic humanoid robot learning through self-improving motion synthesis, leveraging coding agents' reasoning, tool use, and continual learning.
Our approach builds on three insights: (1) high-DoF whole-body motion can be produced by editable \textit{code}, (2) comparing kinematic references with physical execution reveals the kinematic--dynamic mismatch behind failures, and (3) language-only recursive self-improvement distills verified reflections, tools, and skills into transferable context without weight updates.
We present SIMON, a framework built on \textit{code as self-improving motion synthesis} over a two-level hierarchy: it writes 50\,Hz whole-body motion programs, executes them via a physical verifier (our odometry-aware global tracker \mbox{HERO-S}), diagnoses failures, and distills solved programs into reusable skills.
From scratch, with only language specifications and no motion priors or walking policy, SIMON solves 98.4\% of 1,856 simulated scenes in one session/group (100.0\% across eight), outperforming a learned-walking coding agent (76.5\%) and replacing \mbox{HERO-S} with a local tracker (56.6\%).
Transferring learned context to novel scenes raises first-attempt manipulation success from 34.7\% to 77.3\% (vs.\ 20.7\% without context).
On public benchmarks with onboard vision, zero demos, and zero weight updates, SIMON solves 89/90 SIMPLE layouts agent-free over \mbox{HERO-S} (90/90 online, vs.\ 87/90 ATLAS and 84/90 best 100-demo policy) and reaches 48.3\% on 40-task HumanoidDojo under disclosed low-level control (vs.\ 30.8\% best 50-demo policy; 48.8\% vs.\ 4.8\% for GPT-6-Astra on default starts).
Beyond simulation, SIMON enables three applications: compiling verified skills into an agent-free generator yields $\sim$600K episodes for \textit{agentic sim-to-real} (53/60 real-robot trials); running on hardware without simulation enables \textit{real-world agentic learning at test time} from RGB-D across six two-stage tasks (\eg, opening a fridge to fetch a Coke; 60.0\% full-task success over 10 trials/task, 54.0\% on five unseen tasks without task priors); and revising references from rollouts improves \textit{agentic motion retargeting} by +2.1\% to +4.8\%.
\end{abstract}

\section{Introduction}\label{sec:introduction}
\begin{flushright}
  \vspace{-2pt}\emph{And God said, ``Let there be light,'' and there was light.}\\
  \emph{--- Genesis 1:3}
\end{flushright}
\vspace{-2pt}

\looseness=-1 A fast-and-slow hierarchy~\cite{kahneman2011thinking,bjorck2025gr00t,figure2025helix,figure2026helix02,hu2026halo,wang2026vlk} that pairs a high-frequency low-level tracker with slower high-level scene-conditioned motion generation is an effective paradigm for robot whole-body control.
Yet while humanoid trackers keep evolving~\cite{Exbody24,Hover24,luo2025sonic,liao2025beyondmimic,holosoma2026}, scaling humanoid robot learning across diverse locomotion and loco-manipulation tasks remains bottlenecked by motion synthesis: a tracker follows a given reference trajectory, whereas existing pipelines still rely on human teleoperation, motion capture, or task-specific video~\cite{li2023omomo,HumanPlus24,OmniH2O24,grail2026,allshire2025videomimic,weng2025hdmi,wang2026prism} for each new task.
Motivated by tabletop manipulation coding agents that write, run, and debug robot code~\cite{liang2022code,bagherieh2026amp,zhang2026cleo} and accumulate verified code routines as reusable ``skills''~\cite{wang2024voyager,lu2026aspire,fu2026capx}, we build SIMON for agentic humanoid learning via self-improving motion synthesis and ask: \textit{how can coding agents synthesize coupled whole-body motions, revise them from physical feedback, and continually reuse what they learn on novel scenes?}

Operating over this two-level hierarchy (Fig.~\ref{fig:overview}), SIMON takes language specifications of the task and scene to iteratively develop \progterm{motion programs}, executable software producing 50\,Hz whole-body kinematic trajectories executed in physics by a pretrained tracker, tackling three challenges:

\looseness=-1 \textbf{(i) High-dimensional, coupled whole-body coordination.}
Unlike tabletop manipulation, humanoid whole-body control (\eg, ducking under desks, side-stepping narrow doorways, or deep-squat lifting) requires jointly coordinating a 6-DoF floating base and 29 body joints at 50\,Hz while maintaining balance and environmental contact—intractable for LLMs to specify or revise directly as raw joint sequences.
Thus, rather than outputting raw trajectories, SIMON generates motion via editable \emph{code}, calling supplied and self-created \emph{tools} (\eg, inverse kinematics or trajectory optimization) and parameterizing scene geometry (\eg, stance offset and squat depth) so programs generalize across layouts and objects.

\textbf{(ii) Bridging the kinematic--dynamic mismatch via physical verification.}
Kinematic plausibility (\eg, collision-free inverse kinematics alone) does not ensure physical success under a tracker: dynamic execution inevitably \textit{deviates} from its reference due to contact dynamics, actuator limits, and tracking lag.
Thus, SIMON couples code synthesis with a physical \emph{verifier} that returns rich execution diagnostics—such as command-vs.-rollout deviations, contact forces, and renders—rather than a binary success/failure flag, letting the agent diagnose failures and revise the program.

\looseness=-1 \textbf{(iii) Scaling via language-only recursive self-improvement (RSI)~\cite{favaro2026rsi}.}
Synthesizing motions from scratch for each scene does not scale.
With model weights frozen, SIMON tracks run progress in \emph{local logs} (an \emph{iteration log} and a \emph{frontier} storing each scene's best program) and distills \emph{transferable context}: verified failure and tracker-limit reflections enter \emph{experience}, and solved programs enter a \emph{skill library} of parameterized routines indexed by applicability triggers (Fig.~\ref{fig:overview}(a)).
SIMON reuses this context across novel scenes, unseen objects, and concurrent sessions, and we compile its verified skills into a test-time agent-free generator (\mbox{SIMON-Gen}).

\looseness=-1 Given only language task instructions and text scene and goal specifications (plus rollout diagnostics from our odometry-aware global tracker \mbox{HERO-S}), SIMON starts from an empty context—with no motion bank, reference motions, walking policies, or human intervention—and solves 98.4\% of 1,856 simulated scenes in one session (100.0\% across eight cooperating sessions), outperforming a skill-discovery coding agent (ASPIRE~\cite{lu2026aspire}) paired with a learned walking policy~\cite{zhao2026agile} (76.5\%) and an ablation replacing \mbox{HERO-S} with a local tracker (SONIC~\cite{luo2025sonic}, 56.6\%).
Learned context transfers across scenes, raising first-attempt manipulation success from 34.7\% to 77.3\% (vs.\ 20.7\% isolated).
On public benchmarks using onboard vision—with zero demonstrations and zero weight updates—compiled \mbox{SIMON-Gen} solves 89/90 SIMPLE~\cite{wei2026simple} layouts over \mbox{HERO-S} (90/90 online, surpassing 100-demo policies at 84/90 and ATLAS~\cite{ren2026atlas} at 87/90), while \mbox{SIMON} reaches 48.3\% (51.4 progress) on 40-task HumanoidDojo-Main~\cite{guo2026humanoiddojo} under disclosed low-level control (vs.\ 30.8\% best 50-demo policy) and 48.8\% vs.\ 4.8\% for GPT-6-Astra~\cite{openai2026gpt6astra,guo2026humanoiddojo} on default starts.
\begin{figure*}[t]
  \centering
  \input{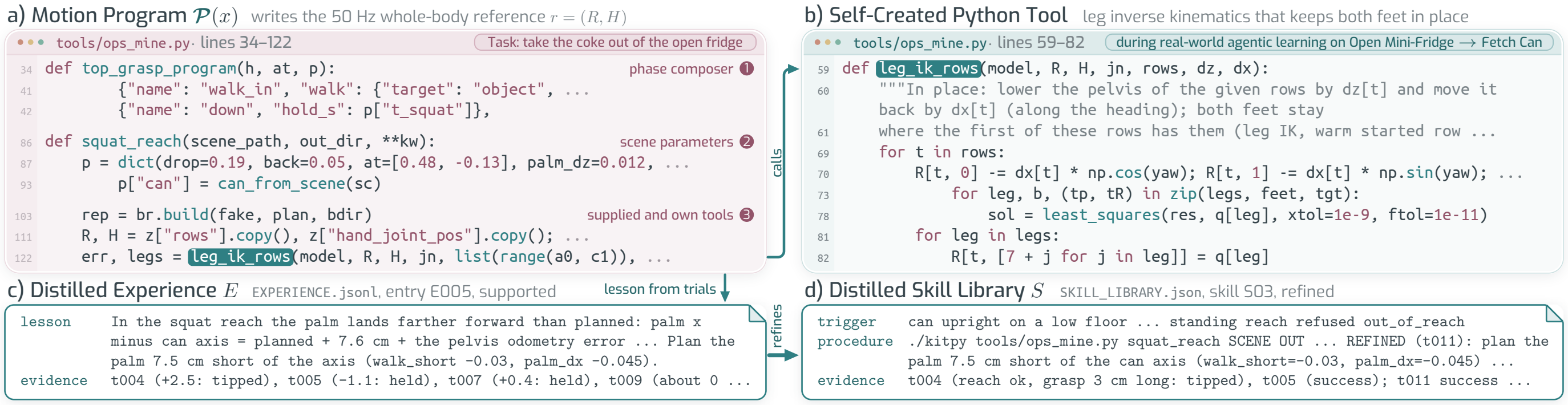}
  \caption{\textbf{Qualitative anatomy of SIMON's self-authored motion program, Python tool, and distilled context (from real-world G1 mini-fridge trials).}
    (a) Motion program $\prog(x)$ computes scene-grounded parameters from $s_0$, chains whole-body phases in a composer, and invokes supplied and self-created tools to output a 50\,Hz whole-body reference $r$.
    (b) Operating offline without web access, SIMON authors reusable numerical tools in Python, such as warm-started leg inverse kinematics that keeps both feet in place.
    (c,d) Verified diagnostics and winning revisions enter transferable context $(E,S)$ as experience entries (\eg, measured EE overshoot during squatting and the compensated target offset) and skills (a trigger, a procedure with the calibrated offsets, and the trials that support it).
    Text is quoted from SIMON's files; gutter numbers are file line numbers and ``...'' marks omissions.}
  \label{fig:artifacts}
  \vspace{-3pt}
\end{figure*}

\looseness=-1 As an agentic humanoid learning framework, SIMON powers three regimes: \emph{a) vision-language control via agentic sim-to-real}, where \mbox{SIMON-Gen} expands seed clips into $\sim$600K episodes for an egocentric-depth planner over \mbox{HERO-S} completing 53/60 real-robot trials (Fig.~\ref{fig:hardware}, left); \emph{b) real-world agentic learning at test time} from egocentric \mbox{RGB-D} without simulation, demos, or weight updates across six two-stage tasks (\eg, fridge Coke retrieval and snack restocking), averaging 60.0\% full-task success over 10 trials/task (54.0\% on five unseen tasks without task priors; Fig.~\ref{fig:hardware}, right); and \emph{c) agentic motion retargeting} from rollouts (+2.1\% to +4.8\% at equal training).

\section{Related Work}\label{sec:related}
\vspace{-5pt}
\looseness=-1 \noindent\textbf{Code as X and self-improving coding agents.}
Executable code generated by foundation models has become a versatile representation across robotics and vision—expressing situated control policies~\cite{liang2022code,singh2023progprompt}, symbolic solvers and runtime constraint monitors~\cite{ReKep24,chen2025codeassymbolic,zhou2025codeasmonitor}, rewards and sim-to-real randomization~\cite{yu2023languagetorewards,ma2024eureka,ma2024dreureka,xie2024text2reward}, simulation tasks and dynamics~\cite{wang2024gensim,wang2024robogen,tang2024worldcoder,dainese2024cwm}, and visual programs~\cite{suris2023vipergpt,yu2026codingdino}.
Closing the execution loop extends verbal failure reflection over fixed primitives~\cite{huang2022inner,liu2023reflect,shinn2023reflexion} to skill-accumulating coding agents~\cite{wang2024voyager,lu2026aspire,fu2026capx,shen2026embodiedswe,bagherieh2026amp,zhang2026cleo,xiao2026enpire,wang2026rpg,gao2026kinex} and language-only recursive self-improvement (RSI)~\cite{favaro2026rsi,zhang2025dgm,srikanth2026aide2}.
However, prior embodied coding agents target fixed-base arms or decoupled mobile bases~\cite{zhao2026agile}, while humanoid agents command fixed skill or body interfaces~\cite{yuan2025being0,lu2026hitch}, compile online exploration over local trackers (RAX~\cite{huang2026rax}), rely on human validation~\cite{motio2026}, reward evolution~\cite{interevolve2026,li2026autostagerl}, or policy updates~\cite{zhang2026intermimicgen}, or use video session-RL (ATLAS~\cite{ren2026atlas}), world-model/skill harnesses (WB-RSI~\cite{zhang2026wbrsi}, InterHarness~\cite{zhu2026interharness}), or code policies (AGenCode~\cite{liu2026agencode};~\cite{choi2026hugo,xu2026sparsetobody,thinker2026rsi,liu2026agenthoi}; Appendix~\ref{app:concurrent}).
SIMON instead formulates \emph{code as self-improving whole-body motion synthesis}: it authors coupled 50\,Hz floating-base motion programs and numerical tools verified in physics by \mbox{HERO-S}, closing a \emph{language-only RSI} loop whose transferable context $(E,S)$ powers data curation, real-world learning, and retargeting without human validation or weight updates.

\looseness=-1 \noindent\textbf{Humanoid motion tracking and retargeting.}
Physics-based motion imitation~\cite{DeepMimic18} has scaled from expressive controllers~\cite{Exbody24,Hover24,WoCoCo24} and teleoperation~\cite{HumanPlus24,OmniH2O24} to foundation, open trackers~\cite{liao2025beyondmimic,holosoma2026,li2026bfmzero,zhao2025resmimic,chen2026scenebot,zhu2026clot,xie2025kungfubot,pan2026ams,cao2026hiwet,xie2026ttco,he2026matcha} such as SONIC~\cite{luo2025sonic}.
For the world-frame accuracy that scene-level tasks require, \mbox{HERO-S}, trained from scratch on a SONIC-style quantized encoder--decoder, adds HERO's~\cite{dong2026hero} EE residuals and SuperOdometry~\cite{zhao2025resilient} base lookahead residuals.
Retargeting maps human captures~\cite{pavlakos2019smplx,li2023omomo} via kinematic optimization~\cite{araujo2025gmr,OmniRetarget25}, learned correspondences~\cite{cao2026umr}, closed-loop physics/supervision refinement~\cite{he2026ultra,xiong2026trackback,liu2026mimicx}, or planning~\cite{HumanoidMimicGen26}; SIMON complements these by revising code and distilling RL rollouts to cut dynamic slip and overhang.

\noindent\textbf{Humanoid visuomotor policies.}
Generative visuomotor policies, from VLAs~\cite{RT2_23,bjorck2025gr00t,jiang2026wholebodyvla,hu2026openhlm} to diffusion policies~\cite{DiffusionPolicy25} and flow-matching transformers~\cite{lipman2023flow,peebles2023scalable}, hinge on physically feasible demonstrations.
Recent humanoid works plan in latent spaces (LeVERB~\cite{xue2025leverb}, FIBER~\cite{lin2026fiber}), train or distill visual RL policies (VIRAL~\cite{he2026viral}, DoorMan~\cite{xue2026doorman}, ULTRA~\cite{he2026ultra}, VisualMimic~\cite{yin2025visualmimic}, SUGARv2~\cite{wu2026sugarv2};~\cite{bohlinger2026forgetmenot}), chain motion-matched or physics-based interaction skills (PHP~\cite{wu2026php};~\cite{pan2025tokenhsi,yu2025skillmimicv2,wang2025physhsi,lin2026lessmimic}), learn whole-body kinematic generators over a tracker from synthetic scenes (HALO~\cite{hu2026halo}, VLK~\cite{wang2026vlk}, TANGO~\cite{li2026tango}, HuScale~\cite{cai2026huscale};~\cite{fu2026demohlm,wang2026kimodopolicy,zhang2026curry}), or learn from video world models, generated videos, and human data (GRAIL~\cite{grail2026}, PRISM~\cite{wang2026prism}, Workhorse~\cite{hu2026workhorse};~\cite{bi2026genhoi,wang2026humanx,wu2026sugar,shi2026egohumanoid}).
We compile SIMON's verified skills into agent-free \mbox{SIMON-Gen}, which generates large-scale simulated episodes to train an egocentric-depth vision-language flow-matching planner over \mbox{HERO-S}.

\section{Agentic Self-Improving Motion Synthesis}
\label{sec:method}

\looseness=-1 SIMON is an agentic humanoid learning framework over a 50\,Hz kinematic reference $r$ (Fig.~\ref{fig:overview}): across scenes, it iteratively develops and verifies motion programs (Sec.~\ref{sec:interface}--\ref{sec:case}) and compiles verified skills into a test-time agent-free generator $G^\star$ (\mbox{SIMON-Gen}), powering agentic sim-to-real, real-world agentic learning, and agentic motion retargeting (Sec.~\ref{sec:production}).

\subsection{Code as Self-Improving Motion Synthesis}
\label{sec:interface}
\label{sec:research}

\begin{figure}[t]
  \centering
  \input{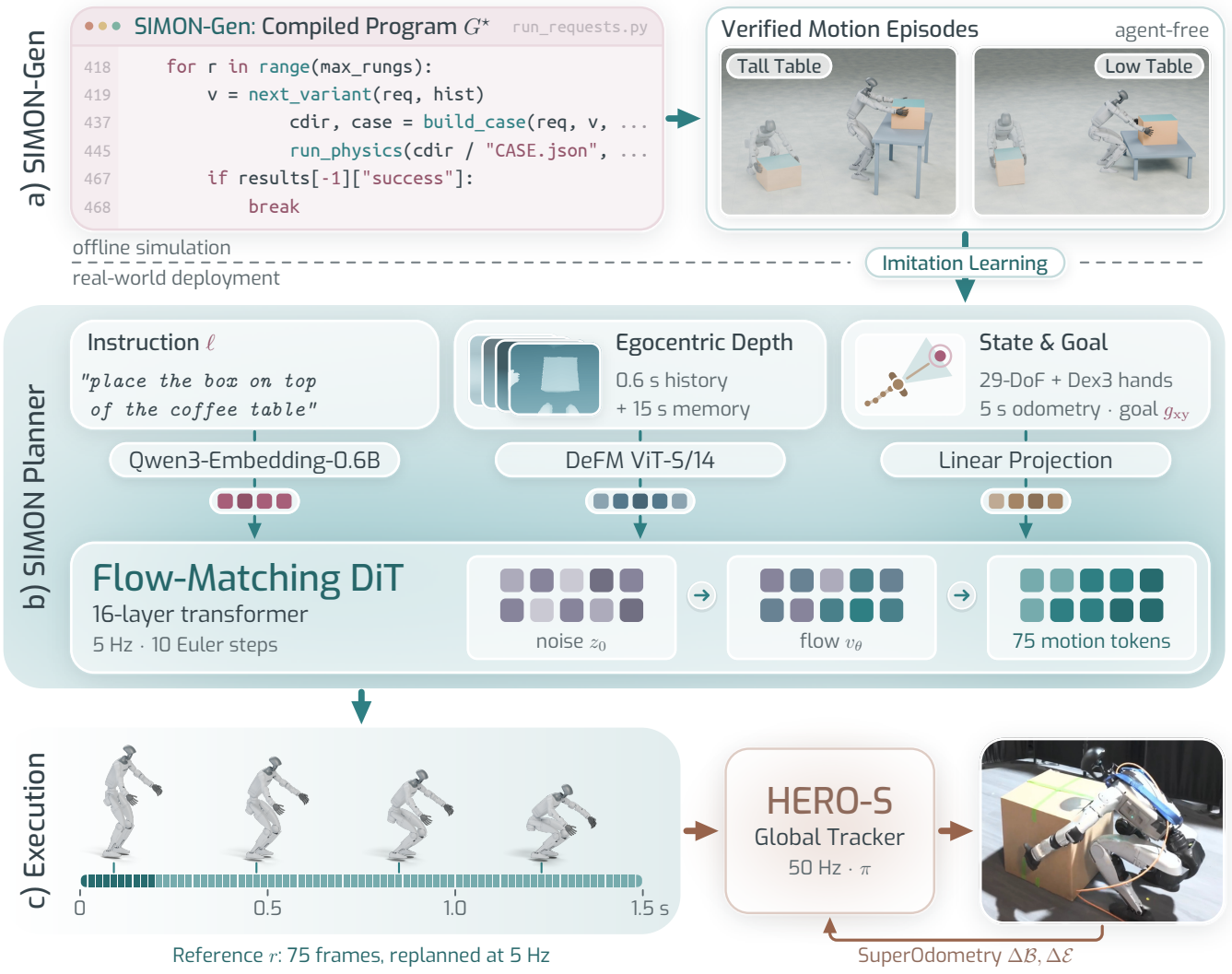}
  \vspace{-4pt}
  \caption{\textbf{Agent-free data synthesis (\mbox{SIMON-Gen}) and visuomotor control (\mbox{SIMON Planner}).}
    (a) Compiled program $G^\star$ adapts parameterized trajectories to randomized simulation scenes without test-time LLM calls.
    Code is excerpted from the box-transportation generator (gutter: file line numbers; ``...'': omissions), illustrated on two recorded rollouts.
    (b) A 16-layer flow-matching DiT fuses frozen Qwen3 language tokens, DeFM egocentric depth and posed-depth memory tokens, and proprioception/goal embeddings at 5\,Hz into 1.5\,s whole-body references $r$, tracked at 50\,Hz by \mbox{HERO-S} on G1 (c).}
  \label{fig:planner}
  \vspace{-4pt}
\end{figure}

Given task scenes $\{x_i\}$ where $x=(\ell,s_0,g)$ specifies an instruction $\ell$, initial scene $s_0$, and binary goal test $g$, SIMON operates collectively across scenes to synthesize \progterm{motion programs} $\prog$ via iterative development with a physical \emph{verifier}.
Running $\prog(x)$ outputs a 50\,Hz reference $r$ with frames $r_t\in SE(3)\times\mathbb{R}^{n}$ (base pose and $n=29$ body joints, plus 14 hand joints when dexterous).
The verifier runs $r$ via a pretrained tracker $\pi$ under dynamics $\Phi$ and scores the execution $\tau$,
\begin{equation}
  r=\prog(x), \quad
  \tau=\Phi(s_0,r;\pi), \quad y=g(\tau)\in\{0,1\},
  \label{eq:task-execution}
\end{equation}
returning $(y,d)$ with diagnostics $d$ (first unmet criterion, trajectories, contact forces, and renders).

\noindent\textbf{Motion program structure and revisions.}
Each Python program $\prog$ has three parts (Fig.~\ref{fig:artifacts}(a)): \ding{192} \emph{tools}—callable functions (supplied or self-created, \eg, inverse kinematics, footstep plans, or geometric path warps) producing keyframes or segments—\ding{193} a \emph{composer} chaining task phases, and \ding{194} \emph{scene parameters} computed from $s_0$ (\eg, stance offset, squat depth, and hand-press depth) so $\prog$ generalizes across object sizes and placements.
SIMON iteratively revises $\prog$—adjusting parameter formulas (\eg, deeper hand press), offsetting targets by measured tracking error, adding a composer branch (wider clearance), or writing a tool (bimanual squeeze).

\noindent\textbf{Supplied tools and offline tool creation.}
Supplied tools provide kinematics, offline pose/collision checks, and $r$-vs.-$\tau$ trace readouts.
Operating offline \textit{without} web search or external packages beyond standard numerical libraries, SIMON authors analytical and optimization tools in Python when supplied tools fall short (Fig.~\ref{fig:artifacts}(b)), \eg, leg IK, sequential SOCP/QP trajectory solvers~\cite{lobo1998applications,goulart2024clarabel}, ZMP/CoM controllers~\cite{kajita2003biped}, geometric path warps, and error compensators.

\noindent\textbf{Iterative closed-loop development.}
Each iteration (Fig.~\ref{fig:overview}) runs seven steps over the scene pool: (1) inspect unsolved-scene diagnostics; (2) cluster scenes by failure mechanism and pick the largest cluster with an untried fix (\emph{self-scheduling}); (3) state a falsifiable hypothesis with a testable prediction; (4) revise $\prog$ (optionally abstracting reusable code as a tool) with offline checks; (5) verify on a scene batch; (6) retain $\prog$ on scenes where it beats the prior best; and (7) log verified experience.

\begin{figure}[t]
  \centering
  \newcommand{\placementFont}{\plotfont\fontsize{6.5}{7.2}\selectfont}
  \newcommand{\caseHeading}[3]{%
    {\placementFont\plotmediumseries\strut\color{#2}%
      \tikz[baseline=-.5ex]\draw plot[mark=#3,mark size=1.25pt] coordinates {(0,0)};%
      \kern2pt #1\par}\vspace{2pt}}
  \newcommand{\placementFrame}[2]{%
    \begin{minipage}[t]{\dimexpr(\linewidth-2pt)/3\relax}
      \centering
      \includegraphics[viewport=390bp 53bp 756bp 528bp,clip,width=\linewidth]
        {figs/src/box_righting/#1-#2s.jpg}\par
      \vspace{1pt}{\placementFont #2\,s\par}
    \end{minipage}}
  \newcommand{\placementSequence}[4]{%
    \begin{minipage}[t]{.308\linewidth}
      \vspace{0pt}\centering
      \caseHeading{#1}{#3}{#4}
      \placementFrame{#2}{32.6}\hfill
      \placementFrame{#2}{35.2}\hfill
      \placementFrame{#2}{43.6}\par
    \end{minipage}}
  \newcommand{\crouchFrame}[6]{%
    \begin{minipage}[t]{.308\linewidth}
      \vspace{0pt}\centering
      \caseHeading{#1}{#2}{#3}
      \begin{tikzpicture}
        \node[anchor=south west,inner sep=0pt,outer sep=0pt] (pose) at (0,0)
          {\includegraphics[width=\linewidth]{figs/src/rail_clearance/#4.jpg}};
        \begin{scope}[x={(pose.south east)},y={(pose.north west)}]
          #5
        \end{scope}
      \end{tikzpicture}\par
      \vspace{1pt}{\placementFont #6\par}
    \end{minipage}}
  \pgfplotsset{case axis/.style={
    results axis, width=\dimexpr\linewidth-17pt\relax,
    tick label style={font=\plotfont\fontsize{6.2}{7}\selectfont,inner sep=1pt},
    label style={font=\placementFont,inner sep=1pt},
    every axis plot/.append style={line join=round},
  }}

  \placementSequence{Original}{stitch}{studyRose}{square*}\hfill
  \placementSequence{SIMON Uses SOCP\,\cite{lobo1998applications}}{socp}{studyTeal}{*}\hfill
  \begin{minipage}[t]{.36\linewidth}
    \vspace{0pt}\centering
    {\placementFont\plotmediumseries\strut Box Tilt (deg)\par}\vspace{2pt}
    \begin{simonplot}
      \hspace*{10pt}\begin{tikzpicture}[trim axis left,trim axis right]
        \begin{axis}[
          case axis, height=33pt,
          xmin=30, xmax=45, ymin=-5, ymax=100,
          xtick={30,35,40}, extra x ticks={45}, extra x tick labels={45\,s},
          extra x tick style={tick label style={anchor=north east, xshift=1pt}},
          ytick={0,45,90},
          legend style={at={(.005,.99)},anchor=north west,draw=none,fill=none,
            inner sep=.5pt,font=\plotfont\fontsize{6}{6.7}\selectfont,
            /tikz/every even column/.append style={column sep=1pt}},
          legend image code/.code={\draw[#1] (0,0) -- (8pt,0);},
        ]
          \pgfplotsinvokeforeach{32.6,35.2,43.6}{%
            \draw[plotAxis,densely dotted,line width=.35pt]
              (axis cs:#1,0) -- (axis cs:#1,93);}
          \addplot[studyRose,line width=1pt,forget plot,mark=square*,mark size=1.16pt,
            mark indices={131,261,681},mark options={draw=white,line width=.22pt}]
            table[x=time,y=original]{figs/src/box_righting/tilt.dat};
          \addplot[plotViolet,dashed,line width=.85pt]
            table[x=time,y=collocation]{figs/src/box_righting/tilt.dat};
          \addlegendentry{Direct Colloc.}
          \addplot[studyTeal,line width=1.1pt,forget plot,mark=*,mark size=1.23pt,
            mark indices={131,261,681},mark options={draw=white,line width=.22pt}]
            table[x=time,y=socp]{figs/src/box_righting/tilt.dat};
        \end{axis}
      \end{tikzpicture}\par
    \end{simonplot}
  \end{minipage}\par
  \vspace{5pt}

  \sbox0{\includegraphics[width=.308\linewidth]{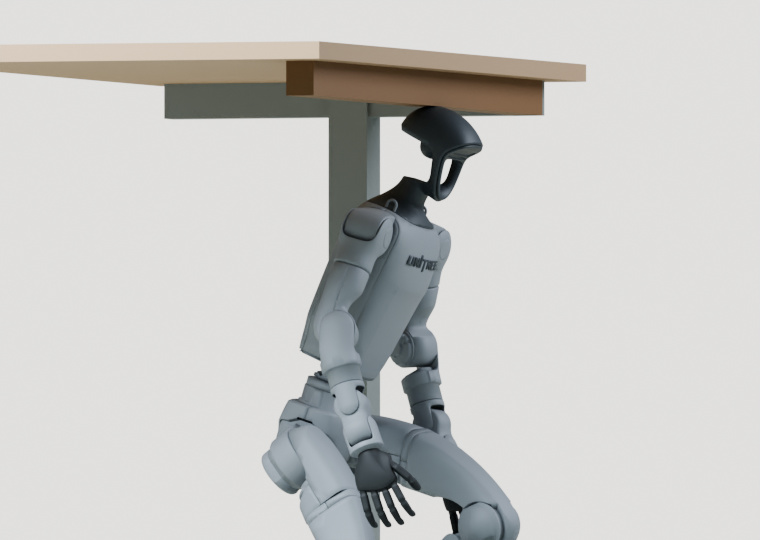}}%
  \edef\crouchImageHeight{\the\ht0}%
  \crouchFrame{Original Crouch}{studyRose}{square*}{original}{%
    \draw[studyRose,line width=.8pt,preaction={draw=white,line width=1.55pt}]
      (.56984,.80360) circle[radius=1.8pt];
  }{Rail contact}\hfill
  \crouchFrame{SIMON Sits Back}{studyTeal}{*}{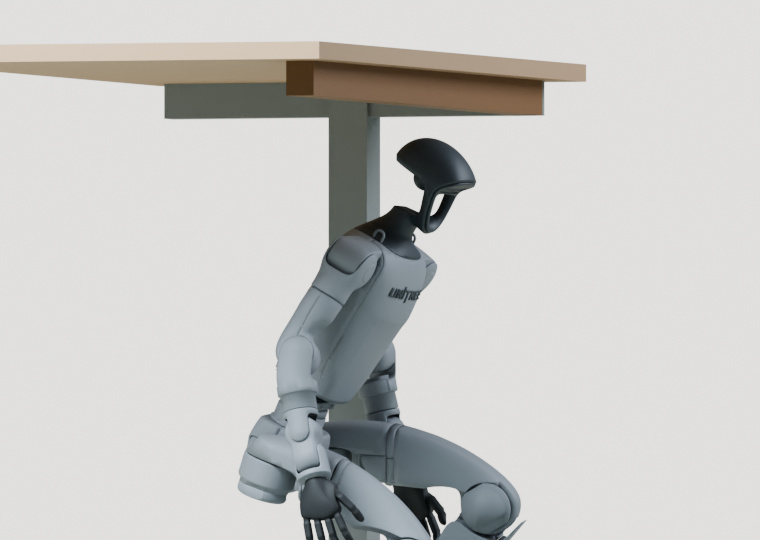}{%
    \draw[studyTeal,line width=.75pt,preaction={draw=white,line width=1.4pt}]
      (.56048,.74496) -- (.56048,.80522)
      (.54648,.74496) -- (.57448,.74496) (.54648,.80522) -- (.57448,.80522);
  }{5.6\,cm clearance}\hfill
  \begin{minipage}[t]{.36\linewidth}
    \vspace{0pt}\centering
    {\placementFont\plotmediumseries\strut Body Contact Force (kN)\par}\vspace{2pt}
    \begin{simonplot}
      \hspace*{10pt}\begin{tikzpicture}[trim axis left,trim axis right]
        \begin{axis}[
          case axis, height=\crouchImageHeight,
          xmin=6.4, xmax=8.4, ymin=-.07, ymax=1.6,
          xtick={6.5,7,7.5,8}, xticklabels={6.5,7,7.5,8\,s}, ytick={0,0.7,1.4},
        ]
          \draw[plotAxis,densely dotted,line width=.4pt]
            (axis cs:7.36,0) -- (axis cs:7.36,1.50);
          \addplot[studyRose,line width=1pt,mark=square*,mark indices={49},
            mark size=1.45pt,mark options={draw=white,line width=.24pt}]
            table[x=time,y expr=\thisrow{original}/1000]{figs/src/rail_clearance/force.dat};
          \addplot[studyTeal,line width=1pt,mark=*,mark indices={49},
            mark size=1.45pt,mark options={draw=white,line width=.24pt}]
            table[x=time,y expr=\thisrow{revised}/1000]{figs/src/rail_clearance/force.dat};
        \end{axis}
      \end{tikzpicture}\par
    \end{simonplot}
  \end{minipage}
  \caption{\textbf{How SIMON revises whole-body motion from execution feedback.}
    \emph{Box placement (top):} re-solving 14-DoF arm trajectories via an SOCP cuts set-down tilt at 35.2\,s from $49^\circ$ (original) and $27^\circ$ (collocation) to $0.4^\circ$, raising upright placements from 3/5 to 5/5.
    \emph{Under-desk crouch (bottom):} diagnosing ankle-limit base lag, SIMON shifts the base 8\,cm back with deeper pitch, eliminating the 1,404\,N rail collision at 7.36\,s (5.6\,cm clearance; dev.\ cases, Appendix~\ref{app:cases}).}
  \label{fig:case-study}
  \vspace{-4pt}
\end{figure}

\noindent\textbf{Skill creation, reuse, and compilation ($G^\star$).}
After iteration $j$, SIMON holds \emph{local logs} $(L_j,F_j)$ and \emph{transferable context} $(E_j,S_j)$ without weight updates (Fig.~\ref{fig:overview}(a), Fig.~\ref{fig:artifacts}(c,d); Appendix~\ref{app:synthesis}): $L_j$ records hypotheses, edits, and outcomes; frontier $F_j(x)$ keeps each scene's best program so retries never regress; and experience $E_j$ links failure mechanisms and tracker limits to trial evidence.
Once a program solves a scene, SIMON abstracts it (with authored tools) into $S_j$ as a reusable \emph{skill}—a parameterized Python routine with its applicability trigger and trial evidence; in new sessions, $(L,F)$ reset while $(E_j,S_j)$ transfers for in-context continual learning~\cite{wang2024voyager} and language-only RSI~\cite{favaro2026rsi,zhang2025dgm,srikanth2026aide2}.
Externalizing $(E,S)$ also enables \emph{concurrent cooperating sessions} to draw disjoint scene batches while reading and updating shared experience and skills.
After learning on a task family, we prompt a coding agent to compile the verified skills and ordered fallback branches into a Python generator $G^\star$ (\emph{\mbox{SIMON-Gen}}; Fig.~\ref{fig:planner}(a); Appendix~\ref{app:simon-gen-compile}) that runs \emph{agent-free at test time}, generating $r_k=G^\star(x,k,d_{<k})$ on unseen scenes.

\subsection{Case Study: How SIMON Synthesizes Motion}
\label{sec:case}

With the low-level tracker frozen, SIMON solves tasks by shaping $r$—its base route and posture, timing, and hand and foot contacts (Fig.~\ref{fig:case-study}; Appendix~\ref{app:cases}).

\noindent\textbf{Posture and route within tracker limits.}
Under a desk (Fig.~\ref{fig:case-study}, bottom), an initial crouch solved 54\% of scenes as the tracked base stayed 7--15\,cm above $r$ at the ankle-pitch limit, causing 1,404\,N rear-rail contact.
SIMON logged this limit and shifted the base 8\,cm back with deeper pitch, predicting $\ge$70\% of unsolved scenes would pass; 86\% did with zero rail contact.
Through 0.44--0.52\,m doorways, it turned side-on, centered on the gap, and biased the base 1.5\,cm forward for tracker lag, solving all scenes (open-loop IK planning: 0\% on both).

\noindent\textbf{Modulating contact force via the reference.}
For box transportation, shifting each hand target 2.5\,cm inward commanded a tighter squeeze, raising walking hand contact from 0 to 99.9\% and preventing drops during transport.

\noindent\textbf{Authoring trajectory optimizers.}
When a box tilted $49^\circ$ at set-down (Fig.~\ref{fig:case-study}, top), SIMON re-solved the 14-DoF arm placement via sequential SOCPs~\cite{lobo1998applications}—minimizing joint motion while keeping relative end-effector (EE) distance within 2\,mm—cutting tilt to $0.4^\circ$ (5/5 upright vs.\ 3/5 initially).

\noindent\textbf{Compensating execution residuals.}
On new grasp-and-place scenes, feeding back Trial~1 wrist error (5.5\,cm, $9.2^\circ$) turned a miss into a grasp, and offsetting release targets cut placement error from 20.8 to 0.9\,cm, akin to goal adjustment~\cite{dong2026hero}.

\begin{figure}[t]
  \centering
  \pgfplotstableread[col sep=comma]{figs/src/research_wall_time.csv}\timeCurves

  \pgfplotstableread[col sep=comma]{figs/src/research_llm_cost.csv}\runCosts
  \input{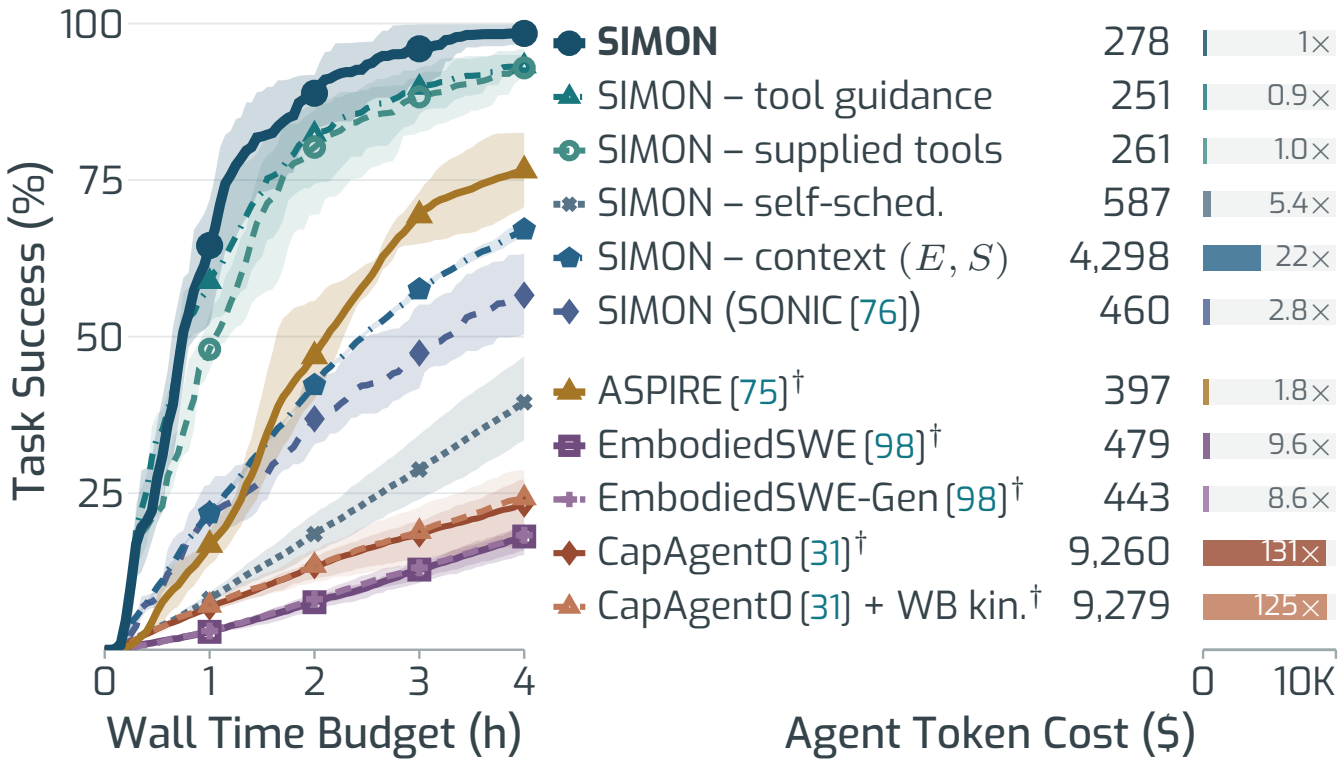}

  \definecolor{curveSimon}{HTML}{174E69}
  \definecolor{curveCreate}{HTML}{18767D}
  \definecolor{curveTools}{HTML}{438D86}
  \definecolor{curveTracker}{HTML}{4C6291}
  \definecolor{curveOrder}{HTML}{587386}
  \definecolor{curveSharing}{HTML}{286489}
  \definecolor{curveCap}{HTML}{994B32}
  \definecolor{curveCapKin}{HTML}{BF7958}
  \definecolor{curveAspire}{HTML}{A67627}
  \definecolor{curveSWE}{HTML}{704B7D}
  \definecolor{curveGen}{HTML}{97719D}
  \newcommand{\costbarhalfheight}{2.4pt}
  \pgfmathsetlengthmacro{\costgutter}{1.618 * 2 * \costbarhalfheight}
  \tikzset{
    cost label/.style={font=\resultlabelfont, text=plotInk, inner sep=0pt, yshift=-2.25pt},
    cost multiple/.style={font=\plotfont\fontsize{5.3}{5.3}\selectfont, text=plotInk!78, inner sep=0pt},
    simon curve/.style={curveSimon, solid, mark=*, line width=1.9pt},
    create curve/.style={curveCreate, dashdotted, mark=triangle, line width=1.15pt},
    tools curve/.style={curveTools, densely dashed, mark=o, line width=1.15pt},
    tracker curve/.style={curveTracker, dashed, mark=diamond*, line width=1.22pt},
    order curve/.style={curveOrder, densely dotted, mark=x, line width=1.3pt},
    sharing curve/.style={curveSharing, dashdotted, mark=pentagon*, line width=1.2pt},
    cap curve/.style={curveCap, solid, mark=diamond, line width=1.15pt},
    cap kin curve/.style={curveCapKin, densely dashed, mark=triangle, line width=1.15pt},
    aspire curve/.style={curveAspire, solid, mark=triangle*, line width=1.4pt},
    swe curve/.style={curveSWE, solid, mark=square, line width=1.3pt},
    gen curve/.style={curveGen, densely dashed, mark=+, line width=1.2pt},
  }
  \pgfplotsset{
    research panel/.style={
      results axis, height=.477\linewidth,
      mark size=1.6pt, mark options={solid},
    },
  }
  \newcommand{\runband}[3]{%
    \addplot[draw=none, forget plot, name path=lower#1] table[x=hours,y=#1Lo]{\timeCurves};
    \addplot[draw=none, forget plot, name path=upper#1] table[x=hours,y=#1Hi]{\timeCurves};
    \addplot[draw=none, fill=#2, fill opacity=#3, forget plot]
      fill between[of=lower#1 and upper#1];
  }
  \newcommand{\timecurve}[2]{%
    \addplot[#1,mark indices={21,41,61,81}]
      table[x=hours,y=#2]{\timeCurves};
  }
  \newcommand{\costtimes}{\kern-.35pt\raisebox{.1pt}{\fontsize{4.1}{4.1}\selectfont$\times$}\kern-.9pt}
  \newcommand{\legendcite}[1]{\hspace{.13em}{\fontsize{6.25}{7}\selectfont\cite{#1}}}
  \newcommand{\costbar}[5]{%
    \pgfplotstablegetelem{0}{#4}\of\runCosts
    \expandafter\drawcostbar\expandafter{\pgfplotsretval}{#1}{#2}{#3}{#5}{#4}%
  }
  \newcommand{\drawcostbar}[6]{%
    \coordinate (amountEdge) at ([xshift=-\costgutter]axis cs:0,#4);
    \coordinate (methodStart) at ([xshift=-106.5pt]amountEdge);
    \draw[#2] plot[mark indices={2}, mark size=1.45pt, mark options={solid}]
      coordinates {
        ([xshift=-8pt]methodStart) ([xshift=-5pt]methodStart) ([xshift=-2pt]methodStart)
      };
    \node[cost label, anchor=base west] at (methodStart) {#5};
    \node[cost label, anchor=base east, xshift=2pt] at (amountEdge)
      {\pgfmathprintnumber[fixed,precision=0,1000 sep={,}]{#1}};
    \path[fill=plotGrid!50] ([yshift=-\costbarhalfheight]axis cs:0,#4)
      rectangle ([yshift=\costbarhalfheight]axis cs:10000,#4);
    \path[fill=#3!82] ([yshift=-\costbarhalfheight]axis cs:0,#4)
      rectangle ([yshift=\costbarhalfheight]axis cs:#1,#4);
    \pgfmathparse{#1>6000}%
    \ifnum\pgfmathresult=1
      \node[cost multiple, text=white, anchor=east, xshift=-.9pt] at (axis cs:#1,#4)
        {\csname costmultiple@#6\endcsname\costtimes};
    \else
      \node[cost multiple, anchor=east, xshift=-.8pt] at (axis cs:10000,#4)
        {\csname costmultiple@#6\endcsname\costtimes};
    \fi
  }

  \begin{simonplot}
  \begin{tikzpicture}
    \begin{axis}[
      research panel, name=success, clip marker paths=false,
      width={\dimexpr.351\linewidth-9.5pt\relax},
      xmin=0, xmax=4, ymin=0, ymax=102, xtick={0,1,2,3,4},
      ytick={25,50,75,100},
      y axis line style={draw=none}, ytick style={draw=none},
      yticklabel style={anchor=east, xshift=6.2pt, inner sep=.65pt, fill=white},
      ylabel={Task Success (\%)},
      ylabel style={at={(axis description cs:0,.5)}, anchor=south, yshift=8.1pt},
      xlabel={Wall Time Budget (h)}, xlabel style={name=timeLabel},
    ]
      \runband{NoCreation}{curveCreate}{.12}
      \runband{NoTools}{curveTools}{.13}
      \runband{SONIC}{curveTracker}{.19}
      \runband{FixedOrder}{curveOrder}{.17}
      \runband{EmbodiedSWEGen}{curveGen}{.24}
      \runband{EmbodiedSWE}{curveSWE}{.2}
      \runband{NoMemory}{curveSharing}{.15}
      \runband{CaP}{curveCap}{.13}
      \runband{CaPKin}{curveCapKin}{.12}
      \runband{ASPIRE}{curveAspire}{.21}
      \runband{SIMON}{curveSimon}{.20}
      \timecurve{create curve}{NoCreation}
      \timecurve{tools curve}{NoTools}
      \timecurve{tracker curve}{SONIC}
      \timecurve{order curve}{FixedOrder}
      \timecurve{sharing curve}{NoMemory}
      \timecurve{cap curve}{CaP}
      \timecurve{cap kin curve}{CaPKin}
      \timecurve{swe curve}{EmbodiedSWE}
      \timecurve{gen curve}{EmbodiedSWEGen}
      \timecurve{aspire curve}{ASPIRE}
      \timecurve{simon curve}{SIMON}
    \end{axis}

    \begin{axis}[
      research panel, at={(success.south east)}, anchor=south west,
      xshift={\dimexpr120pt+\costgutter\relax},
      width={\dimexpr.13\linewidth-\costgutter\relax},
      xmin=0, xmax=10000, ymin=.2, ymax=12.1, scaled x ticks=false,
      xtick={0,10000}, xticklabels={0,\makebox[0pt][r]{10K}},
      xticklabel style={inner xsep=0pt},
      ytick=\empty, ymajorgrids=false, axis x line*=bottom, axis y line=none,
      axis line style={plotAxis, line width=.55pt},
      xlabel={Agent Token Cost (\$)}, xlabel style={xshift=-52.5pt}, clip=false,
    ]
      \costbar{simon curve}{curveSimon}{11.5}{SIMON}{\textbf{SIMON}}
      \costbar{create curve}{curveCreate}{10.5}{NoCreation}{SIMON \textendash{} tool guidance}
      \costbar{tools curve}{curveTools}{9.5}{NoTools}{SIMON \textendash{} supplied tools}
      \costbar{order curve}{curveOrder}{8.5}{FixedOrder}{SIMON \textendash{} self-sched.}
      \costbar{sharing curve}{curveSharing}{7.5}{NoMemory}{SIMON \textendash{} context $(E,S)$}
      \costbar{tracker curve}{curveTracker}{6.5}{SONIC}{SIMON (SONIC\legendcite{luo2025sonic})}
      \costbar{aspire curve}{curveAspire}{5}{ASPIRE}{ASPIRE\legendcite{lu2026aspire}$^{\dagger}$}
      \costbar{swe curve}{curveSWE}{4}{EmbodiedSWE}{EmbodiedSWE\legendcite{shen2026embodiedswe}$^{\dagger}$}
      \costbar{gen curve}{curveGen}{3}{EmbodiedSWEGen}{EmbodiedSWE-Gen\legendcite{shen2026embodiedswe}$^{\dagger}$}
      \costbar{cap curve}{curveCap}{2}{CaP}{CapAgent0\legendcite{fu2026capx}$^{\dagger}$}
      \costbar{cap kin curve}{curveCapKin}{1}{CaPKin}{CapAgent0\legendcite{fu2026capx} + WB kin.$^{\dagger}$}
    \end{axis}
    \coordinate (topRight) at (current bounding box.north east);
    \coordinate (bottomLeft) at (current bounding box.west |- timeLabel.south);
    \pgfresetboundingbox
    \path[use as bounding box] (bottomLeft) rectangle (topRight);
  \end{tikzpicture}\par
  \end{simonplot}
  \caption{\textbf{Online agentic learning and ablations across 1,856 simulated scenes.}
    Left: completion vs.\ wall-clock budget (4\,h/group, $\le$10 trials/scene; shaded: 3-run range), where SIMON reaches 98.4\% from scratch and ablations isolate self-scheduling, context $(E,S)$, global tracking, and tools.
    Right: mean API cost/run (full 10-trial run for CapAgent0) and cost/solved scene vs.\ SIMON ($\times$).
    $^{\dagger}$Uses pretrained AGILE~\cite{zhao2026agile} walking (SIMON: none).}
  \label{fig:agentic}
  \vspace{-4pt}
\end{figure}

\subsection{Downstream Applications of SIMON}
\label{sec:production}
\label{sec:planner}
\label{sec:tracker}

\noindent\textbf{Agentic sim-to-real for vision-language control.}
Because scene-grounded execution needs world-frame base and EE accuracy beyond local joint tracking, both SIMON and our vision-language planner execute $r$ via \emph{\mbox{HERO-S}}: encoding reference window $\mathcal{R}_t$ into quantized tokens $z_t$~\cite{luo2025sonic}, \mbox{HERO-S} fuses proprioception $o_t$, local EE residuals $\dEE$~\cite{dong2026hero}, and 0.4\,s SuperOdometry~\cite{zhao2025resilient} base lookahead residuals $\dBase[t]$ (Fig.~\ref{fig:overview}(c); Appendix~\ref{app:tracker}) to output joint-position residuals
\begin{equation}
  a_t = \pi(z_t,o_t,\dEE[t],\dEE[t-4:t],\dBase[t])\in\mathbb{R}^{29},
  \label{eq:tracker}
\end{equation}
trained via PPO~\cite{schulman2017proximal} under pose, velocity, and global-root rewards with default simulated SuperOdometry noise (Appendix~\ref{app:heros-dr}).
Trained via \emph{imitation learning (IL)} (Fig.~\ref{fig:planner}; Appendix~\ref{app:planner}), \emph{SIMON Planner} is a flow-matching~\cite{lipman2023flow} diffusion transformer~\cite{peebles2023scalable} taking $\ell$, a 2D walking/placing goal, egocentric depth, proprioception with a 5\,s history, and 15\,s posed-depth memory (frozen Qwen3-Embedding-0.6B~\cite{zhang2025qwen3embedding} and DeFM ViT-S/14~\cite{patel2026defm}) to generate 1.5\,s whole-body motions $r$ (29-DoF, 5\,Hz; 14-DoF hands) for \mbox{HERO-S}, using Fast-FoundationStereo~\cite{wen2026fastfoundationstereo} stereo depth on G1.
To curate IL data, we run \mbox{SIMON-Gen} ($G^\star$) on seed motions—BONES walks, BONES-SEED crawls~\cite{bones2026seed} (analytic stair footholds), six analytic low-grasp clips adapted across boxes/supports, and GRAIL pickups~\cite{grail2026}—yielding $\sim$600K verified episodes.

\noindent\textbf{Real-world agentic learning at test time.}
SIMON also runs directly on a real-world G1 over \mbox{HERO-S} from egocentric RGB-D \emph{without simulation access}, making hardware trials the sole physical verifier: with frozen weights and zero demonstrations, SIMON estimates scene geometry $s_0$ from head RGB-D, writes and checks $\prog$ offline, executes $r$ on G1, and updates $(L,F,E,S)$ from post-trial RGB-D feedback $(y,d)$.

\noindent\textbf{Agentic motion retargeting.}
Human-to-humanoid retargeting faces the same kinematic--dynamic mismatch as from-scratch synthesis: kinematic pose mapping ignores embodiment dynamics, causing foot sliding, missed contacts, or CoM drift under RL tracking.
Treating each human--object clip~\cite{pavlakos2019smplx,li2023omomo} as scene input $x$, SIMON develops a whole-body retargeting program $\prog$ from kinematic diagnostics to produce initial references $r^{(0)}$ (or starts from external retargeters~\cite{OmniRetarget25}), then alternates RL training with rollout distillation—filtering and averaging successful rollouts on $r^{(k)}$ into feasible references $r^{(k+1)}$.

\section{Evaluating Self-Improving Motion Synthesis}
\label{sec:experiments}

\looseness=-1 We first evaluate SIMON's motion synthesis, continual self-improvement, and whole-body tracking in simulation:
{\setlength{\leftmargini}{13pt}%
\begin{itemize}\setlength{\itemsep}{1.5pt}
  \item \textbf{Q1:} Can code synthesize whole-body motion from~scratch?
  \item \textbf{Q2:} Can language-only context $(E,S)$ transfer, scale, and run agent-free?
  \item \textbf{Q3:} Does world-frame tracking matter for contextual humanoid control?
\end{itemize}}

\begin{table}[t]
  \tablecaption{\textbf{Task success rate (\%) across 1,856 simulated scenes ($\pm$ SD, three runs).}
    $^{\dagger}$Uses the pretrained AGILE~\cite{zhao2026agile} walking policy (SIMON uses none).
    $^{\star}$Runs compiled Python branches at test time with no LLM calls (\$0), whereas EmbodiedSWE-Gen queries an LLM (\$443/run).}{tab:synthesis}
  \centering
  \benchfont\scriptsize
  \definecolor{HeadGray}{HTML}{4B5563}
  \setlength{\tabcolsep}{3.27pt}%
  \renewcommand{\arraystretch}{1.02}
  \newcommand{\benchhead}[1]{\tabhead{#1}}
  \newcommand{\subhead}[2]{\begin{tabular}[c]{@{}c@{}}\benchhead{#1}\\[-1pt]\benchhead{#2}\end{tabular}}
  \newcommand{\benchmean}[2]{#1\textpm#2}
  \newcommand{\benchbold}[2]{\textbf{#1}\textpm\textbf{#2}}
  \newcommand{\benchgroup}[1]{%
    \multicolumn{5}{@{}l@{}}{\tabgroup{#1}}}
  \begin{tabular}{@{}lcccc@{}}
    \tabtop
    \benchhead{Method} & \benchhead{Nav.} & \subhead{Grasp \&}{Place}
      & \subhead{Box}{Transportation} & \benchhead{Avg.} \\
    \tabmid
    \benchgroup{Online Agentic Learning (4\,h / Group, 10 Trials / Scene)} \\
    EmbodiedSWE~\cite{shen2026embodiedswe}$^{\dagger}$
      & \benchmean{24.4}{4.5} & \benchmean{13.8}{2.5}
      & \benchmean{16.0}{1.3} & \benchmean{18.1}{2.6} \\
    CapAgent0~\cite{fu2026capx}$^{\dagger}$
      & \benchmean{38.1}{5.1} & \benchmean{11.6}{4.1}
      & \benchmean{20.0}{8.0} & \benchmean{23.2}{5.6} \\
    \hspace{6pt}+ WB kin.
      & \benchmean{37.1}{5.5} & \benchmean{15.7}{5.2}
      & \benchmean{19.9}{6.6} & \benchmean{24.2}{5.7} \\
    ASPIRE~\cite{lu2026aspire}$^{\dagger}$
      & \benchmean{94.2}{2.0} & \benchmean{70.1}{8.7}
      & \benchmean{65.4}{12.1} & \benchmean{76.5}{5.9} \\
    \oursrow \textbf{SIMON}
      & \benchbold{100.0}{0.0} & \benchbold{97.0}{3.8}
      & \benchbold{98.2}{1.4} & \benchbold{98.4}{1.6} \\
    \tabmid
    \benchgroup{Motion Data Generators (Unseen Scenes)} \\
    EmbodiedSWE-Gen~\cite{shen2026embodiedswe}$^{\dagger}$ (1 trial)
      & \benchmean{14.6}{2.3} & \benchmean{4.1}{4.0}
      & \benchmean{0.8}{0.2} & \benchmean{6.5}{2.0} \\
    \hspace{6pt}+ within 10 trials (\$443/run)
      & \benchmean{27.3}{2.5} & \benchmean{11.8}{3.4}
      & \benchmean{15.8}{3.0} & \benchmean{18.3}{2.1} \\
    \oursrow \textbf{\mbox{SIMON-Gen}}$^{\star}$ (1 trial, \$0)
      & \benchmean{97.9}{0.4} & \benchmean{84.9}{0.8}
      & \benchmean{91.9}{0.7} & \benchmean{91.6}{0.1} \\
    \oursrow \hspace{6pt}+ within 5 trials (\$0)
      & \benchmean{99.0}{0.5} & \benchmean{93.3}{1.1}
      & \benchmean{99.0}{0.1} & \benchmean{97.1}{0.6} \\
    \oursrow \hspace{6pt}\textbf{+ within 10 trials (\$0)}
      & \benchbold{99.0}{0.4} & \benchbold{94.1}{1.0}
      & \benchbold{99.6}{0.1} & \benchbold{97.6}{0.4} \\
    \tabmid
    \benchgroup{Agent-Free Planning and Parameter Search} \\
    Kinematic Planner (SONIC~\cite{luo2025sonic})
      & \benchmean{8.7}{0.9} & \benchmean{0.5}{0.2}
      & \benchmean{0.8}{0.5} & \benchmean{3.4}{0.5} \\
    Cross-entropy search~\cite{rubinstein1999cross}$^{\dagger}$
      & \benchmean{6.5}{1.2} & \benchmean{4.2}{1.0}
      & \benchmean{0.8}{0.2} & \benchmean{3.8}{0.2} \\
    Best-of-$N$ search~\cite{bergstra2012random}$^{\dagger}$
      & \benchmean{6.9}{0.3} & \benchmean{4.1}{0.5}
      & \benchmean{1.0}{0.3} & \benchmean{4.0}{0.3} \\
    Kinematic Planner (\mbox{HERO-S})
      & \benchmean{35.6}{0.1} & \benchmean{8.0}{0.4}
      & \benchmean{21.4}{1.2} & \benchmean{21.6}{0.5} \\
    \tabbottom
  \end{tabular}
  \captionbelowtable
  \vspace{-5pt}
\end{table}

\begin{figure*}[t]
  \centering
  \pgfplotstableread[col sep=comma]{figs/src/session_scaling.csv}\sessionCurves
  \colorlet{ogpInitial}{studyTeal}
  \colorlet{ogpNew}{studyRose}
  \definecolor{budgetOne}{HTML}{93C5C4}
  \definecolor{budgetTwo}{HTML}{6AA9AB}
  \definecolor{budgetThree}{HTML}{438C92}
  \definecolor{budgetFive}{HTML}{286D77}
  \definecolor{budgetTen}{HTML}{10424F}
  \definecolor{sessOne}{HTML}{6BAFB2}
  \definecolor{sessFour}{HTML}{2A747E}
  \definecolor{sessEight}{HTML}{10424F}
  \pgfplotsset{
    grasp panel/.style={
      results axis, scale only axis,
      width=.2146\linewidth, height=82pt,
      xmin=-16, xmax=1020, xtick={0,500,1000}, xticklabels={0,500,1K},
      ymin=0, ymax=128, ytick={0,25,50,75,100},
      y axis line style={draw=none}, ytick style={draw=none},
      yticklabel style={inner sep=.65pt},
      scaled x ticks=false, clip marker paths=false,
      label style={font=\plotfont\fontsize{7.5}{8.5}\selectfont\plotmediumseries},
      legend cell align=left,
      legend style={at={(.5,1)}, anchor=north, yshift=-3.0pt,
        font=\plotfont\fontsize{6.2}{7.0}\selectfont,
        text=plotInk, fill=none, draw=none, inner sep=0pt,
        nodes={inner xsep=1.2pt, inner ysep=0pt}},
    },
    shared axis/.style={yticklabels={}, anchor=south west},
  }
  \tikzset{
    curve label/.style={font=\resultlabelfont, inner sep=1pt},
    key title/.style={font=\plotfont\fontsize{6.2}{7.0}\selectfont, text=plotInk,
      anchor=center, inner sep=0pt, yshift=-.5pt},
    panel name/.style={font=\normalfont\rmfamily\fontsize{7.8}{8.8}\selectfont\bfseries,
      text=black, anchor=north, align=center, inner sep=0pt, yshift=-3.5pt},
    transfer guide/.style={draw=plotAxis, line width=.55pt, densely dashed},
  }
  \newcommand{\sessband}[3]{%
    \addplot[draw=none, forget plot, name path=sLow#1] table[x=hours,y=#1Lo]{\sessionCurves};
    \addplot[draw=none, forget plot, name path=sHigh#1] table[x=hours,y=#1Hi]{\sessionCurves};
    \addplot[draw=none, fill=#2, fill opacity=#3, forget plot]
      fill between[of=sLow#1 and sHigh#1];
  }
  \begin{simonplot}
  \begin{tikzpicture}
    \begin{axis}[
      grasp panel, name=transfer,
      xlabel={Iteration}, xlabel style={name=transferX},
      ylabel={Success Rate (\%)},
      legend columns=2,
      legend style={yshift=1.5pt, /tikz/every even column/.append style={column sep=5pt}},
      legend image code/.code={\draw[#1] (0pt,0pt) -- (8.5pt,0pt);},
    ]
      \draw[transfer guide] (axis cs:704,0) -- (axis cs:704,{100*2173/2560});
      \addplot[const plot, ogpInitial, line width=1.65pt, line join=round]
        table[x=loop_id,y expr={100*\thisrow{accepted}/640}]{figs/src/ogp_source.dat}
        node[pos=1, circle, fill=ogpInitial, draw=white, line width=.5pt, inner sep=1.4pt] {}
        node[pos=1, curve label, anchor=south east, yshift=1.1pt, text=ogpInitial]
          {\textbf{91.9\%}};
      \addlegendentry{16 Objects}
      \addplot[const plot, ogpNew, line width=1.45pt, line join=round]
        table[x=round,y expr={100*\thisrow{accepted}/2560}]{figs/src/ogp_transfer.dat};
      \addlegendentry{64 Novel Objects}
      \addplot[only marks, forget plot, ogpNew, mark=diamond*, mark size=2.4pt,
        mark options={fill=white, line width=.85pt}]
        coordinates {(704,{100*2173/2560})};
      \node[curve label, anchor=east, align=right, inner sep=0pt, xshift=-3pt, text=ogpNew]
        at (axis cs:704,31) {Iter 704\\\textbf{84.9\%}};
    \end{axis}

    \newcommand{\budgetcurve}[2]{%
      \addplot[#2] table[x=checkpoint,y expr={100*\thisrow{within#1}/1024}]
        {figs/src/ogp_research_budget.dat};
      \addlegendentry{#1}%
    }
    \coordinate (pResearch) at ([xshift=14pt]transfer.south east);
    \begin{axis}[
      grasp panel, shared axis, name=research, at={(pResearch)},
      xlabel={Context Checkpoint}, xlabel style={name=researchX},
      legend columns=5,
      legend style={/tikz/every odd column/.append style={column sep=.4pt},
        /tikz/every even column/.append style={column sep=2.6pt}},
      legend image code/.code={\draw[#1, mark repeat=2, mark phase=2]
        plot coordinates {(0pt,0pt) (3.4pt,0pt) (6.8pt,0pt)};},
      mark size=1.4pt, mark options={solid},
    ]
      \budgetcurve{1}{budgetOne, line width=1.4pt, densely dashed, mark=triangle,
        mark options={solid, draw=budgetOne!55!budgetThree, fill=white, line width=.7pt}}
      \budgetcurve{2}{budgetTwo, line width=1.15pt, mark=diamond*}
      \budgetcurve{3}{budgetThree, line width=1.2pt, dashed, mark=square,
        mark options={solid, fill=white, line width=.65pt}}
      \budgetcurve{5}{budgetFive, line width=1.3pt, mark=square*, mark size=1.35pt}
      \budgetcurve{10}{budgetTen, line width=1.6pt, mark=*, mark size=1.7pt,
        mark options={draw=white, line width=.35pt}}
      \node[curve label, anchor=south east, inner sep=0pt, yshift=3.2pt, text=budgetTen]
        at (axis cs:1012,{100*779/1024}) {\textbf{75.5\%}};
      \node[curve label, anchor=north east, inner sep=0pt, yshift=-3pt, text=budgetOne!62!black]
        at (axis cs:1012,{100*459/1024}) {44.8\%};
    \end{axis}
    \node[key title] at ([yshift=1pt]research.north) {In-Context Trial Budget $k$};

    \input{figs/src/knowledge_learning_curve}
    \coordinate (pKnowledge) at ([xshift=14pt]research.south east);
    \begin{axis}[
      grasp panel, shared axis, name=knowledge, at={(pKnowledge)},
      xmin=-4, xmax=132, xtick={0,64,128}, xticklabels={0,64,128},
      xlabel={Scenes Attempted}, xlabel style={name=knowledgeX},
      legend columns=2,
      legend style={yshift=1.5pt, /tikz/every even column/.append style={column sep=5pt}},
      legend image code/.code={\draw[#1] (0pt,0pt) -- (8.5pt,0pt);},
    ]
      \addplot[const plot, draw=none, forget plot, name path=sharedLow]
        table[x=edge,y=sharedlo]{figs/src/knowledge_learning_curve.dat};
      \addplot[const plot, draw=none, forget plot, name path=sharedHigh]
        table[x=edge,y=sharedhi]{figs/src/knowledge_learning_curve.dat};
      \addplot[draw=none, fill=ogpInitial, fill opacity=.16, forget plot]
        fill between[of=sharedLow and sharedHigh];
      \addplot[const plot, draw=none, forget plot, name path=isolatedLow]
        table[x=edge,y=isolatedlo]{figs/src/knowledge_learning_curve_isolated.dat};
      \addplot[const plot, draw=none, forget plot, name path=isolatedHigh]
        table[x=edge,y=isolatedhi]{figs/src/knowledge_learning_curve_isolated.dat};
      \addplot[draw=none, fill=ogpNew, fill opacity=.16, forget plot]
        fill between[of=isolatedLow and isolatedHigh];
      \addplot[const plot, ogpInitial, line width=1.65pt, line join=round]
        table[x=edge,y=shared]{figs/src/knowledge_learning_curve.dat};
      \addlegendentry{With $(E,S)$}
      \addplot[const plot, ogpNew, line width=1.3pt, densely dashed]
        table[x=edge,y=isolated]{figs/src/knowledge_learning_curve_isolated.dat};
      \addlegendentry{Isolated}
      \node[curve label, anchor=north, text=ogpInitial, yshift=-1.6pt]
        at (axis cs:104.5,\knowledgeLastBinLow) {\textbf{\knowledgeLastBin\%}};
      \node[curve label, anchor=south, text=ogpNew, yshift=1.6pt]
        at (axis cs:104.5,\isolatedLastBinHigh) {\isolatedLastBin\%};
    \end{axis}

    \coordinate (pSessions) at ([xshift=17pt]knowledge.south east);
    \begin{axis}[
      grasp panel, shared axis, name=sessions, at={(pSessions)},
      xmin=0, xmax=4.08, xtick={0,1,2,3,4}, xticklabels={0,1,2,3,4},
      xlabel={Wall Time Budget (h)}, xlabel style={name=sessionsX},
      legend columns=3,
      legend style={at={(.46,1)}, /tikz/every odd column/.append style={column sep=.5pt},
        /tikz/every even column/.append style={column sep=4.2pt}},
      legend image code/.code={\draw[#1, mark indices={2}, mark size=1.3pt, mark options={solid}]
        plot coordinates {(0pt,0pt) (3.8pt,0pt) (7.6pt,0pt)};},
      mark size=1.35pt, mark options={solid},
    ]
      \sessband{SIMON1}{sessOne}{.15}
      \sessband{SIMON4}{sessFour}{.15}
      \sessband{SIMON8}{sessEight}{.17}

      \addplot[sessOne, densely dashed, line width=1.35pt, mark=diamond*, mark size=1.4pt,
        mark options={solid}, mark indices={21,41,61,81}]
        table[x=hours,y=SIMON1]{\sessionCurves};
      \addlegendentry{$\times$1}

      \addplot[sessFour, solid, line width=1.45pt, mark=square*, mark size=1.2pt, mark indices={21,41,61,81}]
        table[x=hours,y=SIMON4]{\sessionCurves};
      \addlegendentry{$\times$4}

      \addplot[sessEight, solid, line width=1.8pt, mark=*, mark indices={21,41,61,81},
        mark options={draw=white, line width=.3pt}]
        table[x=hours,y=SIMON8]{\sessionCurves};
      \addlegendentry{\textbf{$\times$8}}

      \node[curve label, anchor=south east, inner sep=0pt, yshift=2.2pt, text=sessEight]
        at (axis cs:4.02,100.0) {\textbf{100.0\%}};
      \node[curve label, anchor=south east, align=right, inner sep=0pt, text=sessEight]
        at (axis cs:4.02,9.0) {$\ge$95\% solved:\\\textbf{1.35\,h} ($\times$8) vs.\ 2.75\,h ($\times$1)};
    \end{axis}
    \node[key title] at ([yshift=1pt]sessions.north) {SIMON Cooperating Sessions};

    \node[panel name] at (transferX.south |- researchX.south)
      {(a) Context Transferability};
    \node[panel name] at (researchX.south)
      {(b) In-Context Scalability};
    \node[panel name] at (knowledgeX.south |- researchX.south)
      {(c) First-Attempt Success};
    \node[panel name] at (sessionsX.south |- researchX.south)
      {(d) Multi-Session Scaling};
  \end{tikzpicture}\par
  \end{simonplot}
  \vspace{-3pt}
  \caption{\textbf{Context transfer, continual scaling, and parallel multi-session synthesis.}
    (a)~Transferring context $(E,S)$ from 16 objects (91.9\%) accelerates learning across 64 unseen objects (2,560 scenes, reaching 84.9\% by iteration 704).
    (b)~Compiled success on 1,024 GRAIL~\cite{grail2026} pickups improves steadily across context checkpoints and trial budgets $k$ (44.8\% at $k{=}1$ to 75.5\% at $k{=}10$).
    (c)~Passing $(E,S)$ across fresh per-scene sessions raises first-attempt (Trial~1) success from 34.7\% to 77.3\%, vs.\ 20.7\% isolated (95\% CI).
    (d)~Parallel SIMON sessions ($\times$1, $\times$4, $\times$8) sharing $(E,S)$ and the scene queue reach $\ge$95\% completion $2.0\times$ faster (1.35 vs.\ 2.75\,h) and lift 4\,h completion from 98.4\% to 99.5\% and \textbf{100.0\%} (shaded: 3-run range).}
  \label{fig:ogp-transfer}
  \vspace{-8pt}
\end{figure*}

\looseness=-1 \noindent\textbf{Experimental setup.}
\label{sec:setup}
To answer \textbf{Q1}--\textbf{Q3} (Secs.~\ref{sec:hypothesis}--\ref{sec:tracking}) and downstream \textbf{Q4} (Sec.~\ref{sec:data}), we build a benchmark of 1,856 randomized scenes across 16 task groups in three coupled whole-body families without reference motions (Table~\ref{tab:main}; Appendix~\ref{app:benchmark}): \emph{Contextual Navigation} (704 scenes: obstacle courses, stairs, low-clearance ceilings/tables, and 0.44--0.52\,m gaps), \emph{Object Grasp and Place} (576 scenes: 7-DoF Dex3 manipulation of unseen household objects across table, floor, and bin layouts), and \emph{Box Transportation} (576 scenes: bimanual lifting, transport, and upright set-down across variable box sizes and heights).
Rollouts run in MuJoCo~\cite{todorov2012mujoco} at 50\,Hz and are scored by a binary verifier $y=g(\tau)\in\{0,1\}$ checking goal tolerances, uprightness, balance, and non-foot contact limits (Table~\ref{tab:app-tasks}); success is averaged uniformly across subtasks and families.

\textbf{Baselines and regimes.}
In \emph{online agentic learning} (Table~\ref{tab:synthesis}, top; Fig.~\ref{fig:agentic}), coding agents (Claude Opus~5.5~\cite{anthropic2026prices,bedrock2026prices}) receive privileged scene geometry $s_0$ and rollout diagnostics $(y,d)$ for up to 10 trials per scene within 4\,h per 128-scene group (three runs).
Notably, baselines start with a stronger locomotion prior: ASPIRE~\cite{lu2026aspire}, CapAgent0~\cite{fu2026capx}, and EmbodiedSWE~\cite{shen2026embodiedswe} command a learned walking policy (AGILE~\cite{zhao2026agile}) paired with upper-body IK, whereas SIMON starts with an empty context, no walking policy, and no motion bank, authoring 50\,Hz whole-body references from scratch.
Here \emph{from scratch} refers to the agent's motion knowledge, as \mbox{HERO-S} is pretrained and frozen. Privileged geometry $s_0$ and goal checks $g$ are available only during synthesis and are withheld from \mbox{SIMON Planner} at deployment (Sec.~\ref{sec:data}).
For \emph{motion generation} on unseen scenes (Table~\ref{tab:synthesis}, middle), \mbox{SIMON-Gen} ($G^\star$) runs compiled Python fallback branches without an agent at test time (\$0 LLM), whereas EmbodiedSWE-Gen~\cite{shen2026embodiedswe} queries an LLM at test time to adapt its synthesized code.

\subsection{Whole-Body Motion Synthesis}
\label{sec:hypothesis}

\looseness=-1 To address \textbf{Q1} (\emph{Can code synthesize whole-body motion from scratch?}), we evaluate online synthesis across all 1,856 scenes (Table~\ref{tab:synthesis}; Fig.~\ref{fig:agentic}).
With \mbox{HERO-S} frozen and no weight updates, single-session SIMON revises only 50\,Hz references $r$ and solves $98.4\pm 1.6$\% of scenes from scratch (\$278/run).
By contrast, open-loop Kinematic Planner (A$^\star$~\cite{hart1968astar} footsteps + analytical IK) solves 21.6\% (0.0\% on floor picks, low clearance, and narrow gaps), while Best-of-$N$~\cite{bergstra2012random} (4.0\%) and cross-entropy~\cite{rubinstein1999cross} (3.8\%) score 0.0\% on floor picks and $<5\%$ on low clearance/gaps, as geometry and random perturbations ignore tracker lag, ankle limits, and contact preload.

Coding agents equipped with AGILE~\cite{zhao2026agile} walking go much further: ASPIRE~\cite{lu2026aspire} reaches $76.5\pm 5.9$\% ($1.8\times$ SIMON's cost per solved scene), outperforming CapAgent0~\cite{fu2026capx} (23.2\%--24.2\%, $125\times$--$131\times$) and EmbodiedSWE~\cite{shen2026embodiedswe} (18.1\%, $9.6\times$), which spend their wall-clock budgets debugging isolated scenes.
Still, under the same 4\,h budget, decoupling walking from arm IK leaves a 21.9-point gap behind SIMON (70.1\% vs.\ 97.0\% grasp-and-place; 65.4\% vs.\ 98.2\% box transportation): a velocity-commanded walker cannot pitch the pelvis under low rails, adapt footholds on variable stairs, or coordinate deep squats with bimanual squeezing and level set-down.

\looseness=-1 \textbf{Ablation of synthesis mechanisms.}
Ablations in Fig.~\ref{fig:agentic} isolate what drives SIMON's efficiency.
Replacing self-scheduling with a fixed scene order stalls on early outliers, cutting 4\,h completion from 98.4\% to 39.7\% ($5.4\times$ cost/solved scene; round-robin on manipulation: 89.0\%).
Removing context $(E,S)$—eight isolated per-scene sessions rediscovering tracker limits—drops completion to 67.2\% at \textbf{22$\times$} cost/solved scene (\$4,298/run).
Whereas self-scheduling, global tracking (Sec.~\ref{sec:tracking}), and $(E,S)$ drive binary completion, withholding supplied tools (92.9\%) or tool-creation prompts (93.3\%) mainly degrades contact precision and motion quality, dropping quality-gated success from 92.1\% to 85.7\% and 80.6\% (Appendix~\ref{app:synthesis}).

\begin{table*}[t]
  \tablecaption{\textbf{Closed-loop policy success rate (\%) across 1,856 simulated scenes ($\pm$ SD, three seeds, one rollout per scene).}
    Visual (\cmark): egocentric vision/depth only, without privileged state; --: outside method scope; 0.0: evaluated, 0\% success.
    $^{\dagger}$Released checkpoint given Kinematic Planner references and simulator object poses; $^{\ddagger}$uses depth plus privileged A$^\star$~\cite{hart1968astar} waypoints and box-carry phase cues (baseline implementations in Appendix~\ref{app:policy-baselines}).}{tab:main}
  \centering
  \benchfont\scriptsize
  \definecolor{HeadGray}{HTML}{4B5563}
  \setlength{\tabcolsep}{1.57pt}%
  \renewcommand{\arraystretch}{1.12}
  \newcommand{\benchhead}[1]{\tabhead{#1}}
  \newcommand{\subhead}[2]{\textcolor{tabAccent}{\bfseries\begin{tabular}[b]{@{}c@{}}#1\\[-1.5pt]#2\end{tabular}}}
  \newcommand{\benchmean}[2]{#1\textpm#2}
  \newcommand{\benchbold}[2]{\textbf{#1}\textpm\textbf{#2}}
  \begin{tabular}{@{}lc*{17}{c}@{}}
    \tabtop
    & & \multicolumn{5}{c}{\benchhead{\textsc{Contextual Navigation}}}
      & \multicolumn{6}{c}{\benchhead{\textsc{Object Grasp and Place}}}
      & \multicolumn{5}{c}{\benchhead{\textsc{Box Transportation}}} & \\
    \benchhead{Method} & \benchhead{Visual}
      & \subhead{Obst.}{Avoid} & \subhead{Stairs}{Up/Dn} & \subhead{Low}{Clear.}
      & \subhead{Narrow}{Gap} & \benchhead{Mean}
      & \subhead{Table}{Pick} & \subhead{Floor}{Pick}
      & \subhead{Floor$\to$}{Table} & \subhead{Table$\to$}{Bin} & \subhead{Floor$\to$}{Bin} & \benchhead{Mean}
      & \subhead{Floor$\to$}{Table} & \subhead{Floor$\to$}{Floor} & \subhead{Table$\to$}{Floor}
      & \subhead{Pick \&}{Hold} & \benchhead{Mean} & \benchhead{Avg.} \\
    \tabmid
    GRAIL~\cite{grail2026}$^{\dagger}$ & \xmark
      & -- & -- & -- & -- & --
      & 7.3 & 0.0 & 0.0 & 5.2 & 0.0 & \benchmean{2.5}{0.8}
      & -- & -- & -- & -- & -- & -- \\
    FIBER~\cite{lin2026fiber} & \cmark
      & -- & -- & -- & -- & --
      & 12.5 & 0.0 & -- & -- & -- & --
      & -- & -- & -- & -- & -- & -- \\
    FIBER~\cite{lin2026fiber}$^{\ddagger}$ & \xmark
      & 13.8 & 17.2 & 0.0 & 0.0 & \benchmean{7.7}{0.6}
      & -- & -- & -- & -- & -- & --
      & 0.1 & 1.0 & 1.3 & 8.3 & \benchmean{2.7}{1.4} & -- \\
    End-to-End Visual IL & \cmark
      & 19.3 & 16.2 & 11.7 & 0.0 & \benchmean{11.8}{1.1}
      & 1.3 & 0.0 & 0.0 & 0.0 & 0.0 & \benchmean{0.3}{0.2}
      & 0.0 & 0.8 & 2.3 & 1.0 & \benchmean{1.0}{0.2} & \benchmean{4.4}{0.4} \\
    Hierarchical RL~\cite{he2026viral} & \xmark
      & 14.6 & 42.4 & 0.0 & 2.3 & \benchmean{14.8}{0.7}
      & 0.8 & 0.0 & 0.0 & 23.7 & 0.5 & \benchmean{5.0}{1.0}
      & 0.3 & 0.0 & 1.8 & 0.0 & \benchmean{0.5}{0.7} & \benchmean{6.8}{0.2} \\
    End-to-End RL & \xmark
      & 17.7 & 46.9 & 0.0 & 1.8 & \benchmean{16.6}{1.7}
      & 0.0 & 0.0 & 0.0 & 0.0 & 0.0 & \benchmean{0.0}{0.0}
      & 3.6 & 1.0 & 7.0 & 9.4 & \benchmean{5.3}{4.8} & \benchmean{7.3}{2.1} \\
    \oursrow \textbf{SIMON Planner} & \cmark
      & \textbf{77.3} & \textbf{69.8} & \textbf{64.8} & \textbf{24.7} & \benchbold{59.2}{0.9}
      & \textbf{34.9} & \textbf{35.2} & \textbf{20.3} & \textbf{29.7} & \textbf{31.5} & \benchbold{30.3}{1.2}
      & \textbf{83.1} & \textbf{89.6} & \textbf{80.7} & \textbf{99.0} & \benchbold{88.1}{2.1} & \benchbold{59.2}{1.1} \\
    \tabbottom
  \end{tabular}
  \captionbelowtable
  \vspace{-5pt}
\end{table*}

\looseness=-1 \textbf{Public benchmarks.}
On SIMPLE~\cite{wei2026simple} and HumanoidDojo-Main~\cite{guo2026humanoiddojo} (Table~\ref{tab:external}; Appendix~\ref{app:public-bench}), 8 SIMON sessions (Claude Fable~5.2) author onboard-RGB programs over \mbox{HERO-S} with zero demos.
On SIMPLE, \mbox{SIMON-Gen} (\$0 LLM) solves \textbf{89/90} unseen layouts—beating ATLAS~\cite{ren2026atlas} (87/90) and 100-demo policies—while cold-start online \mbox{SIMON} reaches 64/90, 87/90, and \textbf{90/90} at Success@1/2/3 (1.4\,min, 1.32 tries/layout).
On HumanoidDojo, exploration yields one frozen 40-task program (\mbox{SIMON}, $\le$250 VLM calls/rollout; no test demos, code edits, or episode memory) plus zero-LLM \mbox{SIMON-Gen}.
Programs read only onboard RGB, proprioception, IMU, and leg odometry ($\le 37.6$\,cm drift); \mbox{HERO-S} reads simulator pelvis pose internally (no sim LiDAR), while simulated SuperOdometry noise preserves 30/30 on SIMPLE XMoveBendPick and shifts tracking $\le 7.9\%$ (Appendices~\ref{app:public-bench},~\ref{app:heros55k}).
Over 20 random starts/task, \mbox{SIMON} scores 36.6\% / 45.4 (24\,h) and \textbf{48.3\%} / \textbf{51.4} (48\,h, beating all 50-demo policies; 30.8\% / 44.0 best), and \textbf{48.8\%} / 47.0 on default starts vs.\ 4.8\% / 15.0 for GPT-6-Astra~\cite{openai2026gpt6astra,guo2026humanoiddojo}. With zero simulator pose over local GEAR-SONIC~\cite{luo2025sonic}, 24\,h \mbox{SIMON} (19.4\% / 28.6) still beats three 50-demo policies and GPT-6-Astra while confirming \mbox{HERO-S}'s global gain; \mbox{SIMON-Gen} (14.1\% / 26.8, \$0) marks the limit of coded RGB rules across 40 tasks, motivating neural distillation (Sec.~\ref{sec:data}).

\begin{table}[t]
  \tablecaption{\textbf{Evaluation on public humanoid loco-manipulation benchmarks} (protocols in Appendix~\ref{app:public-bench}).
    Across both benchmarks, SIMON performs \emph{zero weight updates} and uses \emph{zero demonstrations}; ``Exploration on Train-Split Scenes'' denotes offline synthesis on disjoint training layouts/starts (never sealed test splits) before compiling agent-free \mbox{SIMON-Gen} (\$0 LLM) or freezing online \mbox{SIMON}.
    (a)~SIMPLE~\cite{wei2026simple}: successes out of 30 test layouts across three tasks (10 each for L0--L2 over \mbox{HERO-S}; baselines from~\cite{wei2026simple}) for \mbox{SIMON-Gen} (1 rollout, 0\,s, \$0 LLM) vs.\ cold-start online \mbox{SIMON} on test layouts (Success@$k$, 1.4\,min/layout, 8 sessions).
    (b)~HumanoidDojo-Main~\cite{guo2026humanoiddojo}: success (\%) / progress (0--100) over 40 tasks $\times$ 20 rollouts from 20 sealed randomized starts, or $^{\dagger}$default starts (local leg-odometry evaluation over \mbox{HERO-S} or native GEAR-SONIC~\cite{luo2025sonic}; 48\,h online \mbox{SIMON}: 20.9 VLM calls/rollout, \$0.81/rollout; \mbox{SIMON-Gen}: 0 calls, \$0). Bold: best per protocol (1-rollout/online; randomized/$^{\dagger}$default).}{tab:external}
  \centering
  \benchfont\scriptsize
  \definecolor{HeadGray}{HTML}{4B5563}
  \setlength{\tabcolsep}{1.5pt}
  \renewcommand{\arraystretch}{0.95}
  \newcommand{\benchhead}[1]{\tabhead{#1}}
  \newcommand{\subhead}[2]{\begin{tabular}[c]{@{}c@{}}\benchhead{#1}\\[-1pt]\benchhead{#2}\end{tabular}}
  \newcommand{\benchgroup}[2]{%
    \multicolumn{#1}{@{}l@{}}{\fontsize{6.65}{8}\selectfont\tabgroup{#2}}}
  \begin{tabularx}{\linewidth}{@{}l*{4}{>{\centering\arraybackslash}X}@{}}
    \tabtop
    \benchhead{\ding{182} SIMPLE} & \subhead{XMove}{Pick} & \subhead{XMove}{BendPick} & \subhead{Bend}{Pick} & \subhead{Total}{(/90)} \\
    \tabmid
    \benchgroup{5}{Fine-Tuned on 100 Robot Demos / Task} \\
    Diffusion Policy~\cite{DiffusionPolicy25} & 8 & 0 & 24 & 32 \\
    Cosmos3~\cite{nvidia2026cosmos3} & 28 & 8 & 0 & 36 \\
    $\pi_{0.5}$~\cite{black2025pi05} & 13 & 0 & 28 & 41 \\
    GR00T N1.6~\cite{bjorck2025gr00t} & 27 & 9 & 20 & 56 \\
    DreamZero~\cite{ye2026dreamzero} & \textbf{30} & 1 & 26 & 57 \\
    ACT~\cite{zhao2023act} & 25 & \textbf{29} & 28 & 82 \\
    $\Psi_0$~\cite{wei2026psi0} & 26 & 28 & \textbf{30} & 84 \\
    \tabmid
    \benchgroup{5}{Agentic, 1 Human Video \& Online RL} \\
    ATLAS~\cite{ren2026atlas} & 29 & 28 & \textbf{30} & 87 \\
    \tabmid
    \benchgroup{5}{Agentic w/o Demo (Compiled, 4\,h/Task Exploration on Train-Split Scenes)} \\
    \oursrow \textbf{\mbox{SIMON-Gen}} & \textbf{30} & \textbf{29} & \textbf{30} & \textbf{89} \\
    \tabmid
    \benchgroup{5}{Agentic w/o Demo (Online, Cold Start)} \\
    \oursrow \textbf{SIMON} (Success@1) & 20 & 20 & 24 & 64 \\
    \oursrow \hspace{6pt}+ within 2 tries (Success@2) & \textbf{30} & 28 & 29 & 87 \\
    \oursrow \hspace{6pt}+ within 3 tries (Success@3) & \textbf{30} & \textbf{30} & \textbf{30} & \textbf{90} \\
  \end{tabularx}\\[-0.5pt]
  \begin{tabularx}{\linewidth}{@{}l*{5}{>{\centering\arraybackslash}X}@{}}
    \tabmid
    \benchhead{\ding{183} HumanoidDojo} & \benchhead{Apt.} & \benchhead{Office} & \benchhead{Retail} & \benchhead{Industry} & \benchhead{Avg.} \\
    \tabmid
    \benchgroup{6}{Learned Policies ($\sim$50 Demos / Task)} \\
    GR00T N1.7~\cite{bjorck2025gr00t} & 0.5/1.8 & 3.0/11.8 & 0.5/6.2 & 3.5/10.7 & 1.9/7.6 \\
    $\Psi_0$~\cite{wei2026psi0} & 17.0/24.9 & 8.0/20.1 & 14.0/22.2 & 9.0/24.7 & 12.0/23.0 \\
    XR-1~\cite{fan2026xr1} & 21.5/33.1 & 16.0/26.6 & 18.0/26.8 & 18.5/27.6 & 18.5/28.5 \\
    $\pi_{0.5}$~\cite{black2025pi05} & 29.0/39.8 & 17.5/31.7 & 19.5/31.7 & 20.0/40.6 & 21.5/36.0 \\
    Fast-WAM~\cite{yuan2026fastwam} & 34.5/41.9 & 22.5/33.8 & 22.5/29.7 & 28.5/47.2 & 27.0/38.1 \\
    Xiaomi-1~\cite{xiaomi2026robotics1} & 30.0/37.6 & 21.5/35.1 & \textbf{43.5}/\textbf{54.9} & 28.0/48.4 & 30.8/44.0 \\
    \tabmid
    \benchgroup{6}{Agentic, Online Demo Lessons \& Memory} \\
    GPT-6-Astra~\cite{openai2026gpt6astra,guo2026humanoiddojo}$^{\dagger}$ & 11.0/23.9 & 6.0/17.0 & 0.0/3.1 & 2.0/15.9 & 4.8/15.0 \\
    \tabmid
    \benchgroup{6}{Agentic w/o Demo (Compiled, 48\,h Exploration on Train-Split Scenes)} \\
    \oursrow \textbf{\mbox{SIMON-Gen}} & 16.0/36.2 & 27.5/36.1 & 3.5/15.5 & 9.5/20.3 & 14.1/26.8 \\
    \tabmid
    \benchgroup{6}{Agentic w/o Demo (Online, Success@1 after 24\,h Train-Split Exploration)} \\
    \oursrow \textbf{SIMON}\,(SONIC) & 31.5/43.1 & 23.0/34.9 & 13.0/16.7 & 10.0/20.2 & 19.4/28.6 \\
    \oursrow \textbf{SIMON} & 39.5/51.2 & 41.5/54.3 & 29.5/37.2 & 36.0/39.6 & 36.6/45.4 \\
    \tabmid
    \benchgroup{6}{Agentic w/o Demo (Online, Success@1 after 48\,h Train-Split Exploration)} \\
    \oursrow \textbf{SIMON} & \textbf{49.5}/\textbf{55.9} & \textbf{54.5}/\textbf{54.3} & 37.5/46.1 & \textbf{51.5}/\textbf{49.4} & \textbf{48.3}/\textbf{51.4} \\
    \oursrow \textbf{SIMON}$^{\dagger}$ & \textbf{57.5}/\textbf{60.1} & \textbf{52.5}/\textbf{48.3} & \textbf{39.0}/\textbf{37.3} & \textbf{46.0}/\textbf{43.5} & \textbf{48.8}/\textbf{47.0} \\
    \tabbottom
  \end{tabularx}
  \captionbelowtable
  \vspace{-7pt}
\end{table}

\subsection{Continual Self-Improvement, Scaling, and Transferring}
\label{sec:improvement}

\looseness=-1 To address \textbf{Q2} (\emph{Can language-only context $(E,S)$ transfer, scale, and run agent-free?}), we study how structured context generalizes across scenes, iterations, and parallel sessions without weight updates (Fig.~\ref{fig:ogp-transfer}).

\subsubsection{Scene and Object Transfer}
\looseness=-1 Starting a fresh session per manipulation scene with empty local logs $(L,F)$—retaining only $(E,S)$ and authored tools—raises first-attempt success (Trial~1, before scene feedback) from 34.7\% on scenes 1--5 to \textbf{77.3\%} on scenes 81--128, vs.\ 20.7\% for isolated sessions (Fig.~\ref{fig:ogp-transfer}(c)).
Transferring $(E,S)$ from 16 source objects (91.9\% coverage, $F$ cleared) to 64 unseen objects (2,560 scenes) solves 31.9\% within 5 iterations and \textbf{84.9\%} by iteration 704, learning faster than the initial 16-object run (Fig.~\ref{fig:ogp-transfer}(a)).

\subsubsection{Scaling with Iterations and Parallel Sessions}
\looseness=-1 Across frozen checkpoints from iteration 0 to 1,000 on 1,024 GRAIL pickup tasks~\cite{grail2026}, compiled success scales from 0.0\% to \textbf{44.8\%} at 1 trial and \textbf{75.5\%} at 10 trials (Fig.~\ref{fig:ogp-transfer}(b)), and extending to iteration 1,630 on \textbf{3,982 held-out pickups} (928 unseen-object scenes) reaches \textbf{78.7\%} (76.9\% on unseen objects) vs.\ 25.8\% for scripted IK.
Moreover, because $(E,S)$ and the scene queue live in files, scaling from 1 to 4 and 8 parallel SIMON sessions reaches $\ge$95\% completion $2.0\times$ faster (1.35 vs.\ 2.75\,h) and lifts 4\,h completion from 98.4\% to 99.5\% (\$711/run) and \textbf{100.0\%} (\$1,078/run; Fig.~\ref{fig:ogp-transfer}(d); Appendix~\ref{app:synthesis}).

\begin{figure}[t]
  \centering
  \input{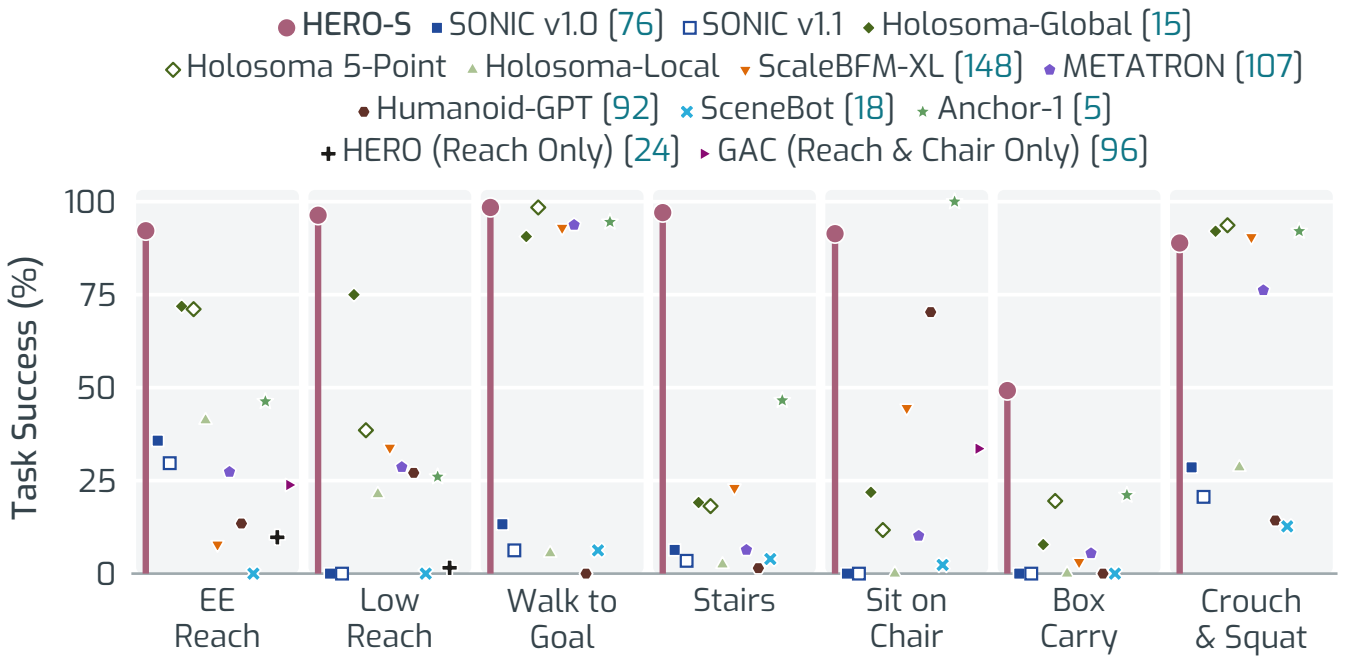}
  \vspace{-17pt}
  \caption{\textbf{Comparison of whole-body motion trackers across seven held-out suites.} All trackers receive ground-truth root state via their native interfaces (Holosoma 5-Point tracks torso, wrist, and ankle targets; SceneBot uses reference contact prompts per its release; HERO~\cite{dong2026hero} is evaluated on the two reaching suites and GAC~\cite{seo2026precise} on EE Reach and Sit on Chair only). Full scores, error CDFs, and protocols are in Appendix~\ref{app:heros55k} (Fig.~\ref{fig:tracker}, Table~\ref{tab:app-holosoma}).}
  \label{fig:tracker-all}
  \vspace{-7pt}
\end{figure}

\begin{figure*}[t]
  \centering
  \input{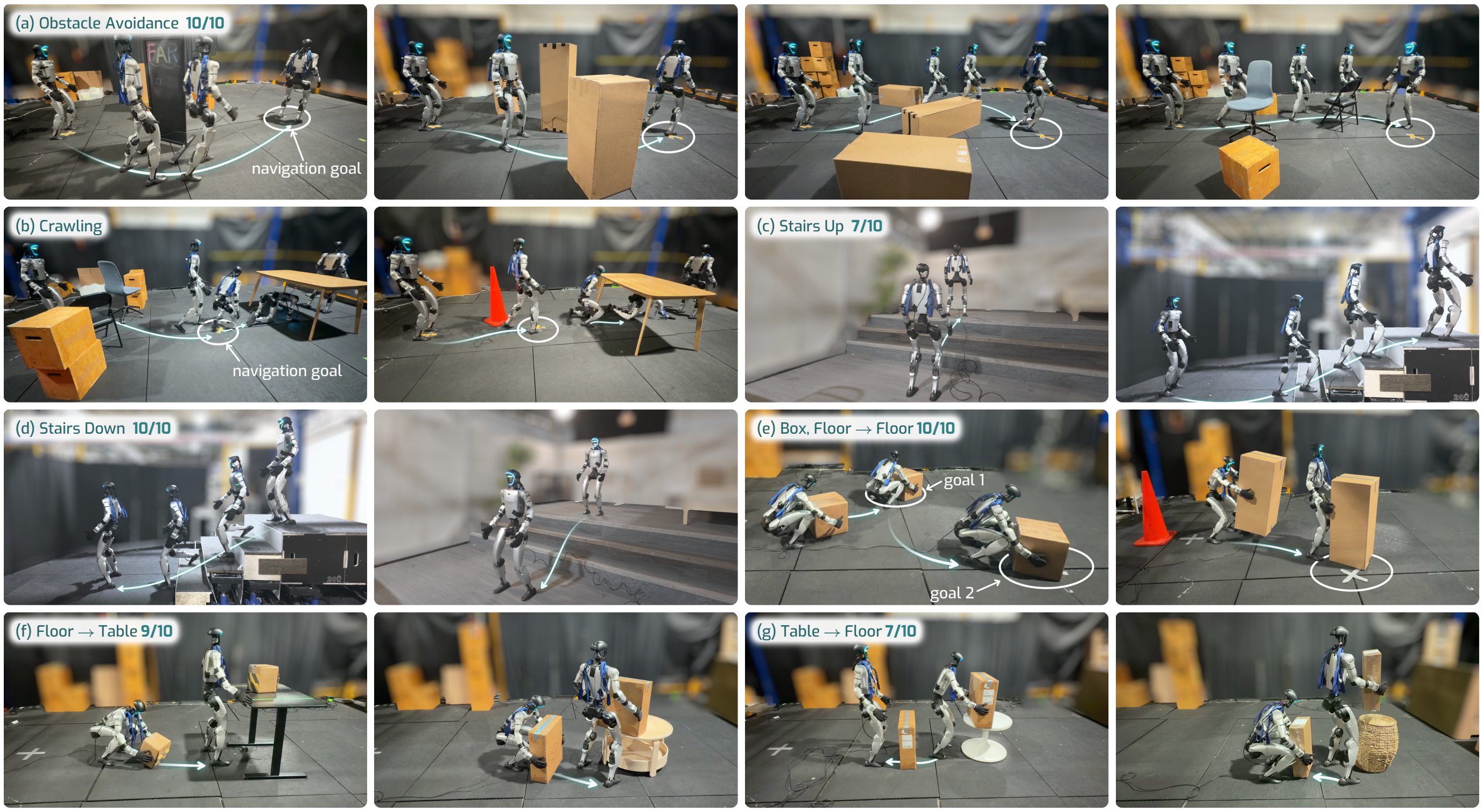}
  \par\vspace{-2pt}
  \caption{\textbf{Sim-to-real deployment on Unitree G1.}
    Time-lapse rollouts of \mbox{SIMON Planner} running autonomously from egocentric stereo depth (paths: base trajectory; rings: goal location): (a)~obstacle avoidance, (b)~low-clearance crawling, (c,d)~stair ascent/descent, and (e--g)~box transportation (Table~\ref{tab:real}, top).}
  \label{fig:s2r-real}
  \vspace{-4.5pt}
\end{figure*}

\subsubsection{Compilation into Agent-Free \mbox{SIMON-Gen}}
\looseness=-1 Compiled into a standalone Python generator $G^\star$, \mbox{SIMON-Gen} runs agent-free at test time (\$0 LLM) on unseen scenes, solving 91.6\%, 97.1\%, and \textbf{97.6\%} in 1, 5, and 10 trials—matching online SIMON at zero token cost and outperforming LLM-driven EmbodiedSWE-Gen~\cite{shen2026embodiedswe} (6.5\% at 1 trial; 18.3\% at 10 trials, \$443/run; Table~\ref{tab:synthesis}, middle; Appendix~\ref{app:simon-gen-compile}).

\begin{figure*}[!t]
  \centering
  \DeclareRobustCommand{\alswatch}[1]{\textcolor{#1}{\rule[-0.1ex]{1.1ex}{1.1ex}}}%
  \input{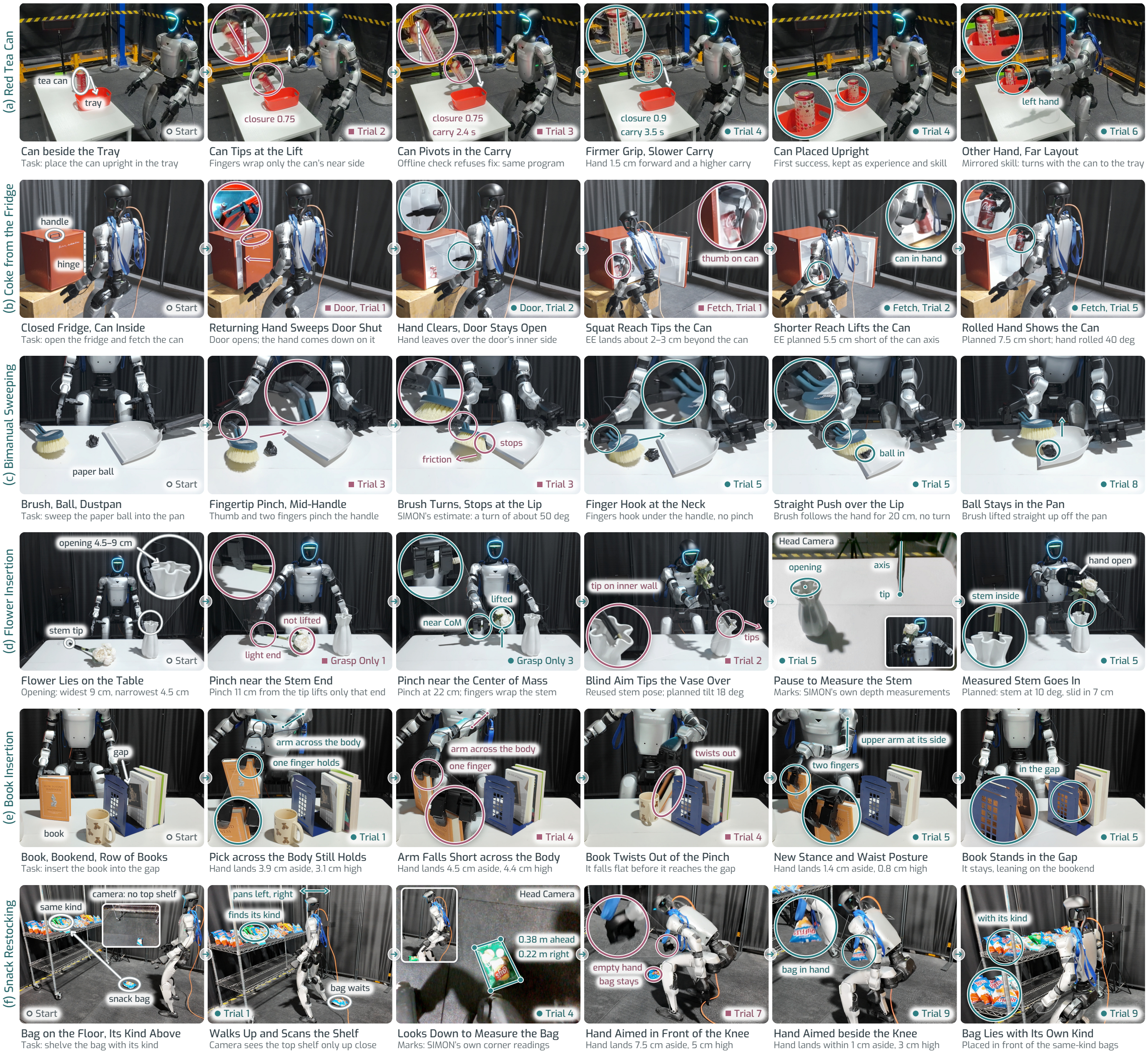}
  \par\vspace{-2pt}
  \caption{\textbf{Real-world test-time learning across all six tasks on Unitree G1.}
    Each row traces one task (Table~\ref{tab:real}, bottom) from early physical failures (rose~\alswatch{studyRose}) to SIMON's code revisions and successful executions (teal~\alswatch{studyTeal}), with circular insets magnifying contact and head-camera views.
    (a)~\emph{Red tea can} (from scratch, without simulation context): increasing pinch preload and slowing transport eliminates tipping during lift by Trial~4.
    (b)~\emph{Mini-fridge}: chaining a two-pull $95^\circ$ door-opening arc with foot-locked squat IK and reach-offset compensation retrieves the low-shelf can.
    (c)~\emph{Bimanual sweeping}: after a mid-handle pinch twists $\sim 50^\circ$ at the lip (dispatch~3, full Trial~2), hooking the brush neck sweeps straight in (dispatch~5, Trial~4) with vertical lift (dispatch~8, Trial~7).
    (d)~\emph{Flower insertion}: SIMON pauses mid-trial in front of the head camera (Trial~5, fifth frame) to measure stem tip, stem axis, and vase rim in 3D depth before inserting.
    (e)~\emph{Book shelving}: joint logs on Trial~4 reveal cross-body shoulder roll stalling at $9^\circ$ vs.\ $31^\circ$ commanded, prompting SIMON to shift stance and restore upright waist posture (Trial~5).
    (f)~\emph{Snack restocking}: SIMON walks forward and pans its waist to scan the occluded top shelf (Trial~1), adds a pre-pick look-down depth check to cancel odometry drift (Trial~4), and routes the wrist outboard of the knee (from Trial~8; sideways bag shown on Trial~9).}
  \label{fig:al-process}
  \vspace{-8pt}
\end{figure*}

\subsection{World-Frame vs.\ Local Motion Tracking}
\label{sec:tracking}
\vspace{-2pt}
\looseness=-1 To address \textbf{Q3} (\emph{Does world-frame tracking matter for contextual humanoid control?}), we compare \mbox{HERO-S} against local SONIC~\cite{luo2025sonic} across motion synthesis (Fig.~\ref{fig:agentic}) and held-out tracking suites (Figs.~\ref{fig:tracker-all},~\ref{fig:tracker}).
Because open-loop pelvis drift accumulates across approach and contact, replacing \mbox{HERO-S} with local SONIC drops SIMON by \textbf{41.8 points} ($98.4\%\to 56.6\%$, $2.8\times$ cost) and Kinematic Planner from $21.6\%$ to $3.4\%$ (Table~\ref{tab:synthesis}).

\looseness=-1 Held-out suites under matched ground-truth root input (Fig.~\ref{fig:tracker-all}; Appendix Fig.~\ref{fig:tracker}) explain why: scene-grounded programs specify footsteps and grasps in world coordinates, requiring global base and EE placement rather than local joint angles.
With 0.4\,s base lookahead $\dBase$ and EE history $\dEE$, \mbox{HERO-S} lifts EE reach ($\le 3$\,cm, 3\,s hold) from 35.7\% to \textbf{92.2\%}, low/floor reach from 0.0\% to \textbf{96.4\%}, chair sitting from 0.0\% to \textbf{91.4\%}, stair traversal from 6.4\% to \textbf{97.1\%}, box carrying from 0.0\% to \textbf{49.2\%}, goal walking ($\le 10$\,cm) from 13.3\% to \textbf{98.4\%}, and crouch/squat ($\le 10$\,cm) from 28.6\% to \textbf{88.9\%}, shifting all six CDFs sharply left (Fig.~\ref{fig:tracker}(b)).
Across nine external trackers (12 primary configurations in Fig.~\ref{fig:tracker-all}; 14 in Table~\ref{tab:app-holosoma}; HERO~\cite{dong2026hero} on the two reaching suites and GAC~\cite{seo2026precise} on EE reach and chair sitting only), \mbox{HERO-S} leads on reaching, stairs, and box carrying by 20.3--50.5 points, trails only Anchor-1~\cite{archon2026anchor1} on chair sitting (91.4\% vs.\ 100\%), with no significant gap to the top tracker on walking and crouch/squat (paired sign tests; Appendix~\ref{app:heros55k}).
Replacing ground-truth root with SuperOdometry and 20\,ms delay shifts \mbox{HERO-S} reach by $\le 7.9$ points, while local $\dEE$ alone leaves world error at 19.6\,cm vs.\ \textbf{11.2\,cm} with $\dBase+\dEE$ (Table~\ref{tab:app-tracker-obs}; Appendix~\ref{app:tracker}).

\section{Evaluating Downstream Applications}
\label{sec:downstream}
\begin{table}[t]
  \tablecaption{\textbf{Real-world results.}
    Top: sim-to-real deployment of \mbox{SIMON Planner} over \mbox{HERO-S} from egocentric depth and language.
    Bottom: simulation-free test-time learning from egocentric RGB-D (10 scored slots/task; Fetch Can from open door, Sweep scores ball entry; ledger in Appendix~\ref{app:hardware}).}{tab:real}
  \centering
  \benchfont\footnotesize
  \definecolor{HeadGray}{HTML}{4B5563}
  \setlength{\tabcolsep}{4pt}
  \renewcommand{\arraystretch}{1.08}
  \newcommand{\benchhead}[1]{\tabhead{#1}}
  \begin{tabularx}{\linewidth}{X c >{\hspace{6pt}}X c}
    \tabtop
    \multicolumn{4}{c}{\benchhead{\textsc{Agentic Sim-to-Real Results}}} \\
    \benchhead{Navigation} & \benchhead{27/30}
      & \benchhead{Box Transportation} & \benchhead{26/30} \\
    \tabmid
    Obstacle Avoidance & 10/10 & Floor$\,\to\,$Floor & 10/10 \\
    Stairs Up & 7/10 & Floor$\,\to\,$Table & 9/10 \\
    Stairs Down & 10/10 & Table$\,\to\,$Floor & 7/10 \\
    \tabbottom
  \end{tabularx}\par\vspace{3pt}
  {\setlength{\tabcolsep}{3.2pt}%
  \begin{tabularx}{\linewidth}{X l c l c c}
    \tabtop
    \multicolumn{6}{c}{\benchhead{\textsc{Real-World Test-Time Agentic Learning Results}}} \\
    \benchhead{Task} & \multicolumn{2}{l}{\benchhead{Stage I}} & \multicolumn{2}{l}{\benchhead{Stage II}} & \benchhead{Time} \\
    \tabmid
    Red Tea Can & Grasp & 6/10 & Place in Tray & 5/10 & 25\,min \\
    \hspace{6pt}+ Sim.\ Context & & 9/10 & & 9/10 & 28\,min \\
    Mini-Fridge & Open Door & 9/10 & Fetch Can & 4/10 & 92\,min \\
    Paper Ball & Hold Tools & 9/10 & Sweep into Pan & 5/10 & 89\,min \\
    Flower & Grasp & 9/10 & Insert in Vase & 5/10 & 132\,min \\
    Book & Grasp & 9/10 & Insert in Row & 4/10 & 93\,min \\
    Snack Bag & Grasp & 9/10 & Place on Shelf & 9/10 & 118\,min \\
    \tabbottom
  \end{tabularx}}
  \captionbelowtable
  \vspace{-8pt}
\end{table}

We next evaluate how SIMON powers downstream visuomotor policy learning, simulation-free real-world skill discovery, and motion retargeting across three questions:
{\setlength{\leftmargini}{13pt}%
\begin{itemize}\setlength{\itemsep}{1.5pt}
  \item \textbf{Q4:} Does SIMON's synthetic data transfer sim-to-real?
  \item \textbf{Q5:} Can SIMON learn directly on a real-world robot?
  \item \textbf{Q6:} Can rollout revision resolve dynamic retargeting gaps?
\end{itemize}}

\subsection{Agentic Sim-to-Real Vision-Language Control}
\label{sec:data}

\looseness=-1 To address \textbf{Q4} (\emph{Does SIMON's synthetic data transfer sim-to-real?}), we train a generalist \mbox{SIMON Planner} (Fig.~\ref{fig:planner}) via flow-matching IL on $\sim$600K \mbox{SIMON-Gen} episodes (Table~\ref{tab:main}).
Running closed-loop from language $\ell$, depth, proprioception, and odometry (no privileged state), \mbox{SIMON Planner} reaches $59.2\pm 1.1$\% family-macro success across 1,856 scenes.
Hierarchical reference tracking is essential: End-to-End Visual IL on the \emph{same} rollouts predicting 50\,Hz PD targets drops to $4.4\pm 0.4$\%, while privileged-state End-to-End RL (7.3\%) and Hierarchical RL over \mbox{HERO-S}~\cite{he2026viral} (6.8\%) learn stairs (42.4--46.9\%) but average $\le 5.3$\% across manipulation families.

\looseness=-1 Across all three task families, \mbox{SIMON Planner} also substantially outperforms prior humanoid planners FIBER~\cite{lin2026fiber} (7.7\% privileged-waypoint navigation, 12.5\% depth table pick, and 2.7\% box transportation) and GRAIL~\cite{grail2026} (2.5\% state-based grasp-and-place; Appendix~\ref{app:policy-baselines}).
Performance is strongest on box transportation ($88.1\pm 2.1$\%) and obstacle, stair, and low-clearance navigation (64.8--77.3\%), whereas narrow gaps (24.7\%) and dexterous grasp-and-place (30.3\% mean) remain bounded by head-camera FoV clipping during $90^\circ$ side-steps and close-range stereo occlusion.

\looseness=-1 \textbf{Sim-to-real deployment.}
On a real-world Unitree G1—using 15\,Hz Fast-FoundationStereo~\cite{wen2026fastfoundationstereo} depth from head stereo-IR pairs and SuperOdometry~\cite{zhao2025resilient} without mocap or fine-tuning—\mbox{SIMON Planner} succeeds in \textbf{53 of 60} trials on FoV-covered navigation and box tasks (88.3\%; Table~\ref{tab:real}, top: 27/30, 26/30; Fig.~\ref{fig:s2r-real}) and runs continuous apartment sequences across obstacles, crawling, placement, and stairs (Fig.~\ref{fig:hardware}(a--d)).

\begin{figure}[!t]
  \centering
  \pgfplotsset{
    altime panel/.style={
      results axis, set layers=standard,
      y axis line style={draw=none}, ytick style={draw=none},
      yticklabel style={inner sep=.75pt},
      axis line style={plotAxis, line width=.45pt},
      tick style={plotAxis, line width=.45pt}, major tick length=1.6pt,
      clip marker paths=false, clip=false,
      label style={font=\plotfont\fontsize{7.2}{8.1}\selectfont\plotmediumseries, inner sep=1.2pt},
    },
    altime mini/.style={
      altime panel, width=.2745\linewidth, height=30pt,
      ybar stacked, bar shift=0pt,
      xmin=.25, xtick={1,5,10},
      ymin=0, ymax=25, ytick={0,10,20},
      tick label style={font=\plotfont\fontsize{6.1}{6.7}\selectfont, inner sep=1.0pt},
      xticklabel style={yshift=-5.6pt},
      major tick length=1.1pt,
    },
    outcome mark/.style={stack plots=false, forget plot, sharp plot, only marks, mark=*},
  }
  \tikzset{
    curve label/.style={font=\plotfont\fontsize{6.6}{7.3}\selectfont, inner sep=0pt},
    panel name/.style={font=\normalfont\rmfamily\fontsize{7.5}{8.5}\selectfont,
      text=black, anchor=north, align=center, inner sep=0pt},
    mean guide/.style={draw=plotInk!75, line width=.62pt, densely dashed},
    mini name/.style={font=\plotfont\fontsize{6.2}{6.8}\selectfont\plotmediumseries, text=plotInk,
      anchor=north east, inner sep=0pt, xshift=-.5pt, yshift=1.2pt},
    mini sub/.style={font=\plotfont\fontsize{5.5}{6.1}\selectfont, text=plotInk!72,
      anchor=north east, inner sep=0pt, xshift=-.5pt, yshift=-5.6pt},
    key text/.style={font=\plotfont\fontsize{6.0}{6.7}\selectfont, text=plotInk, anchor=base west, inner sep=0pt, yshift=-2.1pt},
    leg text/.style={font=\plotfont\fontsize{6.0}{6.7}\selectfont, text=plotInk, anchor=base east, inner sep=0pt},
  }
  \def\band#1#2{\addplot[draw=none, fill=plotInk!11, sharp plot, stack plots=false, forget plot, on layer=axis background]
    coordinates {(#1,0) (#1,25) (#2,25) (#2,0)} -- cycle;}
  \def\altimems{1.2pt}
  \def\altimemini#1#2#3#4#5#6{%
    \begin{axis}[altime mini, name=#1, #2, #6]
      \altimebands
      \addplot[fill=studyTeal, draw=white, line width=.3pt] table[x=k, y=plan]{figs/src/al_time_#3.dat};
      \addplot[fill=studyRose, draw=white, line width=.3pt] table[x=k, y=judge]{figs/src/al_time_#3.dat};
      \draw[plotAxis, line width=.45pt] (rel axis cs:0,0) -- (rel axis cs:1,0);
      \addplot[outcome mark, mark size=\altimems, mark options={solid, fill=plotInk, draw=plotInk, line width=.3pt}]
        table[x=k, y expr=-3.8, restrict expr to domain={\thisrow{mark}}{2:2}]{figs/src/al_time_#3.dat};
      \addplot[outcome mark, mark size=\altimems-.15pt, mark options={solid, fill=white, draw=plotInk, line width=.5pt}]
        table[x=k, y expr=-3.8, restrict expr to domain={\thisrow{mark}}{1:1}]{figs/src/al_time_#3.dat};
      \addplot[outcome mark, mark size=.75pt, mark options={solid, fill=plotInk!55, draw=plotInk!55, line width=.3pt}]
        table[x=k, y expr=-3.8, restrict expr to domain={\thisrow{mark}}{0:0}]{figs/src/al_time_#3.dat};
      \node[mini name] at (rel axis cs:1,1) {#4};
      \node[mini sub] at (rel axis cs:1,1) {#5};
    \end{axis}%
  }
  \begin{simonplot}%
  \begin{tikzpicture}
    \begin{axis}[
      altime panel, name=meanaxis, width=.9067\linewidth, height=50pt,
      xmin=.5, xmax=10.5, xtick={1,5,10},
      ymin=0, ymax=26, ytick={0,10,20},
      xlabel={Trial}, xlabel style={name=meanX},
      ylabel={Time (min)}, ylabel style={yshift=-1pt},
    ]
      \pgfplotsinvokeforeach{teacan,fridge,sweep,flower,book,snack}{
        \addplot[plotAxis, line width=.4pt, line join=round, forget plot] table[x=k, y=#1]{figs/src/al_time_mean.dat};
      }
      \addplot[mean guide, forget plot] coordinates {(0.62,8.91) (5.38,8.91)};
      \addplot[mean guide, forget plot] coordinates {(5.62,4.93) (10.38,4.93)};
      \addplot[studyTeal, line width=1.45pt, line join=round, mark=*, mark size=1.45pt,
        mark options={solid, fill=studyTeal, draw=white, line width=.35pt}]
        table[x=k, y=mean]{figs/src/al_time_mean.dat};
      \draw[plotAxis, line width=.45pt] (rel axis cs:0,0) -- (rel axis cs:1,0);
      \draw[plotInk!75, line width=.55pt, -stealth, shorten >=.8pt]
        (axis cs:5.5,8.91) -- (axis cs:5.5,5.27);
      \node[leg text] (legB) at ([yshift=-5.6pt]rel axis cs:1,1) {Each Task};
      \draw[plotAxis, line width=.5pt] ([xshift=-12.5pt,yshift=2.1pt]legB.base west) -- ([xshift=-2pt,yshift=2.1pt]legB.base west);
      \node[leg text] (legA) at ([xshift=-17pt]legB.base west) {Mean of Six Tasks};
      \draw[studyTeal, line width=1.45pt] ([xshift=-14.5pt,yshift=2.1pt]legA.base west) -- ([xshift=-2pt,yshift=2.1pt]legA.base west);
      \fill[studyTeal, draw=white, line width=.35pt] ([xshift=-8.25pt,yshift=2.1pt]legA.base west) circle[radius=1.45pt];
      \node[leg text] (legC) at ([yshift=-15.8pt]rel axis cs:1,1)
        {Means of Trials 1\textendash 5, 6\textendash 10: \textbf{8.9}, \textbf{4.9}\,min (1.8$\times$)};
      \draw[mean guide] ([xshift=-14.5pt,yshift=2.1pt]legC.base west) -- ([xshift=-2pt,yshift=2.1pt]legC.base west);
    \end{axis}
    \node[panel name, yshift=-3.2pt] (nameA) at (meanX.south) {(a) Agent Time / Trial, Mean of Six Tasks};

    \def\altimebands{\band{2.5}{3.5}\band{4.5}{8.5}}%
    \altimemini{m1}{at={(0pt,-83.5pt)}, anchor=south west}{teacan}{Red Tea Can}{1.5\,$\to$\,2.5\,min}{xmax=10.75, bar width=3.9pt, ylabel={Time (min)}, ylabel style={yshift=-1pt}}
    \def\altimebands{}%
    \altimemini{m2}{at={(.3161\linewidth,-83.5pt)}, anchor=south west}{fridge}{Mini-Fridge}{10.3\,$\to$\,3.0\,min}{xmax=10.75, bar width=3.9pt, yticklabels={}}
    \def\altimebands{\band{9.5}{11.5}}%
    \altimemini{m3}{at={(.6322\linewidth,-83.5pt)}, anchor=south west}{sweep}{Paper Ball}{10.8\,$\to$\,4.7\,min}{xmax=11.75, bar width=3.55pt, yticklabels={}}
    \def\altimebands{\band{14.5}{16.5}}\def\altimems{.95pt}%
    \altimemini{m4}{at={(0pt,-135pt)}, anchor=south west}{flower}{Flower}{10.5\,$\to$\,6.2\,min}{xmax=18.75, xtick={1,5,10,15}, bar width=2.25pt, ylabel={Time (min)}, ylabel style={yshift=-1pt}}
    \def\altimems{1.2pt}%
    \def\altimebands{\band{7.5}{10.5}}%
    \altimemini{m5}{at={(.3161\linewidth,-135pt)}, anchor=south west}{book}{Book}{9.0\,$\to$\,6.0\,min}{xmax=10.75, bar width=3.9pt, yticklabels={}, xlabel={Trial}, xlabel style={name=miniX, yshift=-4.6pt}}
    \def\altimebands{\band{5.5}{8.5}\band{9.5}{11.5}}%
    \altimemini{m6}{at={(.6322\linewidth,-135pt)}, anchor=south west}{snack}{Snack Bag}{11.5\,$\to$\,7.2\,min}{xmax=11.75, bar width=3.55pt, yticklabels={}}
    \node[panel name, yshift=-3.2pt] at (miniX.south) {(b) Agent Time / Trial, Each Task};

    \begin{scope}[shift={(0pt,-38pt)}]
      \fill[studyTeal] (0pt,-1.9pt) rectangle (3.8pt,1.8pt);
      \node[key text] at (5.3pt,0pt) {Programming};
      \fill[studyRose] (64pt,-1.9pt) rectangle (67.8pt,1.8pt);
      \node[key text] at (69.3pt,0pt) {Verification};
      \fill[plotInk!11] (128pt,-2.6pt) rectangle (134.5pt,2.5pt);
      \node[key text] at (136.2pt,0pt) {Harder Layout};
    \end{scope}
    \begin{scope}[shift={(0pt,-46pt)}]
      \fill[plotInk] (1.9pt,0pt) circle[radius=1.2pt];
      \node[key text] at (5.3pt,0pt) {Task Done};
      \draw[plotInk, line width=.5pt, fill=white] (65.9pt,0pt) circle[radius=1.05pt];
      \node[key text] at (69.3pt,0pt) {Not Done};
      \fill[plotInk!55] (131.2pt,0pt) circle[radius=.75pt];
      \node[key text] at (136.2pt,0pt) {First Stage Only};
    \end{scope}
  \end{tikzpicture}\par\vspace{-2pt}
  \end{simonplot}
  \caption{\textbf{Agent deliberation time per trial during real-world learning.}
    (a)~Averaged across all six tasks (Table~\ref{tab:real}, bottom), coding plus verification drops from 17.4\,min on Trial~1 to 4.9\,min over chronological Trials~6--10 ($1.8\times$ vs.\ 8.9\,min on Trials~1--5; $6.7{\to}5.0$\,min on two-stage trials alone).
    (b)~Chronological dispatches per task (gray dots: Stage-I warm-ups excluded from Table~\ref{tab:real}'s two-stage counts, except Book's 1 warm-up + 9 full = 4/10; Red Tea Can: sim context; Mini-Fridge: fetch slots); shading marks harder layouts.
    Spans layout capture to pre-next-trial updates, minus motion (last Fridge/Snack: no post-verdict updates; Flower: 16 filmed + 1 warm-up + 1 untimed).}
  \label{fig:al-time}
\end{figure}

\subsection{Real-World Agentic Learning at Test Time}
\label{sec:hardware}

\looseness=-1 To address \textbf{Q5} (\emph{Can SIMON learn directly on a real-world robot?}), we run SIMON online on G1 (with Dex3 hands) without simulation using \emph{only head egocentric RGB-D} (Fig.~\ref{fig:hardware}(e--g); Appendix~\ref{app:hardware}).
With weights frozen, each trial estimates 3D geometry $s_0$ from head RGB-D, runs offline kinematic/collision checks, executes $r$ via \mbox{HERO-S}, and updates $(L,F,E,S)$ from post-trial RGB-D and SuperOdometry.
Across all six tasks (Claude Opus~5.5 low-effort on tea-can/mini-fridge; Fable~5.2 high-effort elsewhere; no fast mode), mean deliberation per chronological trial (coding plus verification) drops from 17.4\,min on Trial~1 to 4.9\,min over Trials~6--10, $1.8\times$ faster than Trials~1--5 ($6.7{\to}5.0$\,min on two-stage trials alone; Fig.~\ref{fig:al-time}).

\looseness=-1 \textbf{Context transfer and unseen tasks.}
On red-tea-can placement (after a 27\,min soda-can warm-up), seeding with simulation $(E,S)$ solves \textbf{9/10} layouts in 28\,min (0.57M input tokens/solved layout) vs.\ \textbf{5/10} from an empty context in 25\,min (1.04M), where early lifts tip the can until SIMON raises grip preload and slows transport by Trial~4.
With general simulation $(E,S)$ packs but zero task-specific priors, simulation, or demos across five unseen multi-stage tasks (Fig.~\ref{fig:al-process}; Appendix~\ref{app:rw-al-cases}), SIMON:
(i)~opens a mini-fridge via a two-pull hinge arc (\textbf{9/10}) and retrieves a low-shelf can from the open door via foot-locked squat IK (\textbf{4/10}, cutting agent time \textbf{3.4$\times$}; Fig.~\ref{fig:artifacts});
(ii)~bimanually sweeps a paper ball into a handheld dustpan (\textbf{5/10}) after replacing a slipping fingertip pinch with a neck-hooked brush grip;
(iii)~inserts a flower into a narrow 4.5--9\,cm vase (\textbf{5/10}) by pausing mid-trial to fit stem axis and rim pose in depth;
(iv)~shelves a book beside a bookend (\textbf{4/10}) after diagnosing from joint logs cross-body shoulder roll stalling at $9^\circ$ vs.\ $31^\circ$ planned; and
(v)~restocks floor snack bags onto an occluded top shelf by category (\textbf{9/10}), adding a waist-pan shelf scan and pre-pick look-down depth check to cancel 6--7\,cm of drift—averaging \textbf{60.0\%} online full-task success under harder layouts (36/60; 54.0\% unseen, 53.3\% with empty-context tea-can; Table~\ref{tab:real}).

\begin{figure}[t]
  \centering
  \colorlet{stageTeal}{studyTeal}
  \colorlet{stageOneFill}{stageTeal!17}
  \colorlet{stageTwoFill}{stageTeal!33}
  \tikzset{
    stage tag/.style={font=\plotfont\fontsize{6.3}{7.2}\selectfont,
      inner xsep=2.3pt, inner ysep=1.25pt, rounded corners=1.7pt,
      line width=.5pt},
    stage 0/.style={draw=plotAxis, text=plotInk},
    stage 1/.style={draw=stageTeal!70, text=stageTeal!78!black, fill=stageOneFill},
    stage 2/.style={draw=stageTeal, text=stageTeal!78!black, fill=stageTwoFill},
  }
  \newcommand{\stageTag}[2]{%
    \tikz[baseline=(tag.base)]\node[stage tag, stage #1](tag){#2};}
  \newsavebox{\trackingPlot}
  \sbox{\trackingPlot}{%
    \begin{minipage}[b]{.462\linewidth}
      \raggedright
      \input{figs/src/retargeting_curve}\par\vspace{-12pt}
    \end{minipage}}
  \noindent\usebox{\trackingPlot}\hfill
  \begin{minipage}[b][\dimexpr\ht\trackingPlot+\dp\trackingPlot\relax][s]{.525\linewidth}
    \centering\plotfont\fontsize{6.4}{7.1}\selectfont
    \newcommand{\stageName}[1]{\makebox[.323\linewidth]{#1}}
    \newcommand{\exampleTile}[3][]{%
      \begin{minipage}[t]{.323\linewidth}
        \centering
        \includegraphics[width=\linewidth,#1]{#2}\par
        \vspace{1pt}{\plotfont\fontsize{6.7}{7.1}\selectfont #3\,cm\par}
      \end{minipage}}
    \newcommand{\footTile}[2]{%
      \exampleTile[viewport=50bp 37bp 670bp 627bp,clip]{figs/src/retarget_foot/#1.jpg}{#2}}
    \newcommand{\boxTile}[2]{%
      \exampleTile{figs/src/retarget_box_offset/#1.jpg}{#2}}

    \vspace*{0pt}
    \stageName{\stageTag{0}{Initial}}\hfill\stageName{\stageTag{1}{Iter 1}}\hfill
    \stageName{\stageTag{2}{Iter 2}}\par
    \vspace{3.5pt plus 1fill}
    Right Foot Sliding\par\vspace{2.5pt}
    \footTile{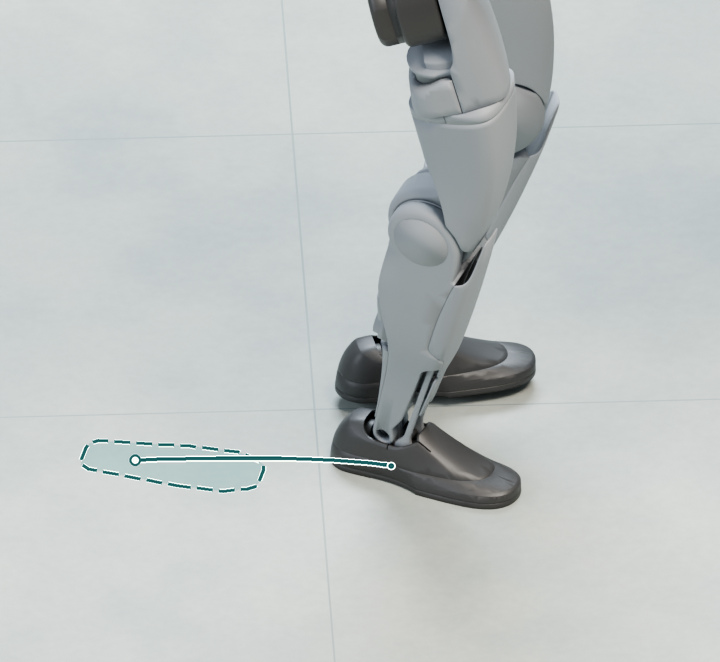}{26.1}\hfill\footTile{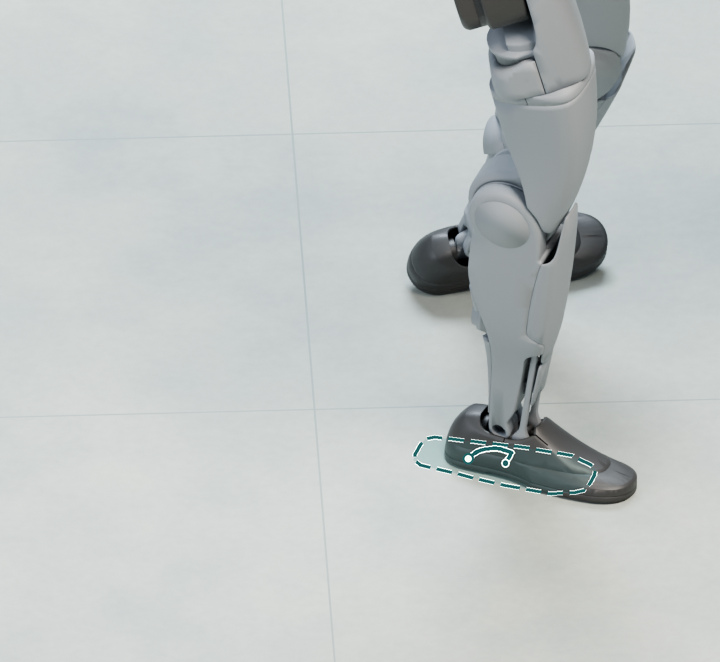}{3.9}\hfill\footTile{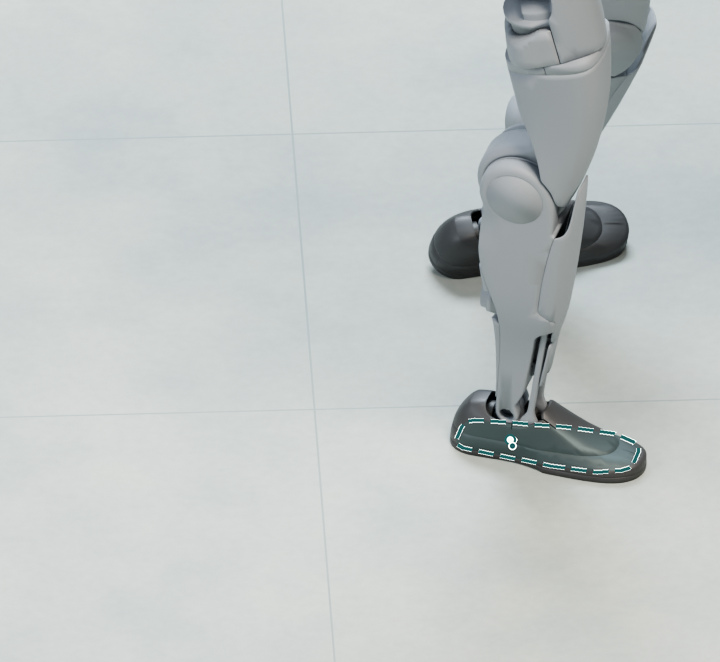}{1.1}\par
    \vspace{5.5pt plus 1fill}
    Base-to-Box Distance\par\vspace{2.5pt}
    \boxTile{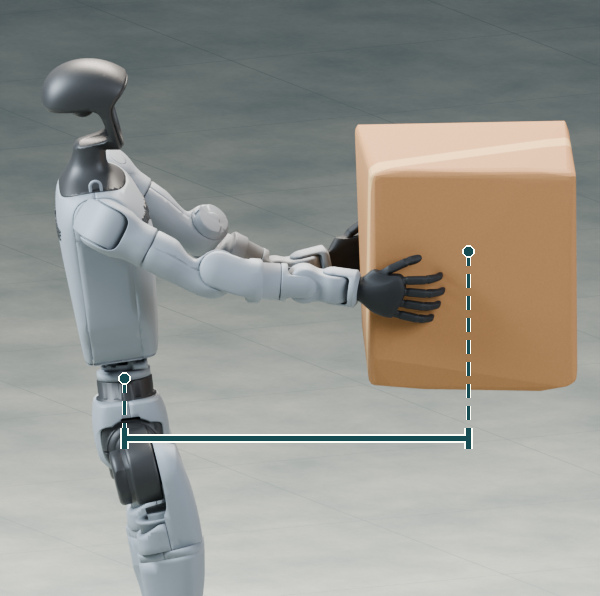}{54.3}\hfill\boxTile{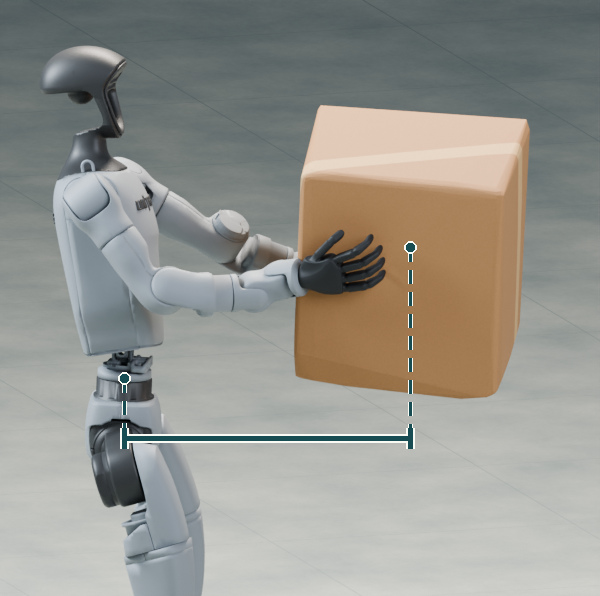}{45.2}\hfill\boxTile{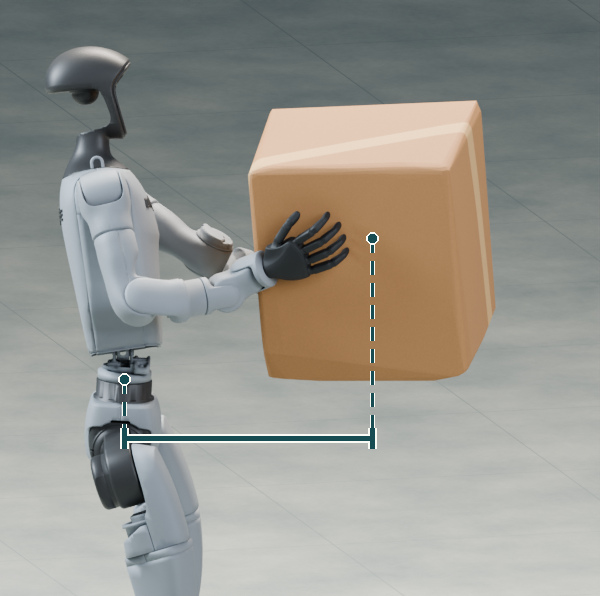}{39.1}\par
    \vspace{2pt}
  \end{minipage}\par
  \vspace{0pt}
  {\normalfont\rmfamily\fontsize{7.5}{8.5}\selectfont
    \noindent\makebox[.462\linewidth]{(a) RL Tracking Results}\hfill
    \makebox[.525\linewidth]{(b) Self-Improving Examples}\par}
  \caption{\textbf{Agentic motion retargeting from execution rollouts.}
    (a)~Across 53 OMOMO clips (3 seeds $\pm$ SD), SIMON's initial references (75.0\%) outperform GMR and UMR, and rollout updates at 6K/9K RL steps raise success to 90.8\% (SIMON) and 93.4\% (OmniRetarget), $+2.1$ to $+4.8$ points over training for the same steps on fixed references (dashed).
    (b)~In two representative clips, updates cut foot slip (26.1 to 1.1\,cm) and pull the box closer (54.3 to 39.1\,cm).}
  \label{fig:retarget}
\end{figure}

\subsection{Agentic Motion Retargeting}
\label{sec:retarget}

\looseness=-1 To address \textbf{Q6} (\emph{Can rollout revision resolve dynamic retargeting gaps?}), we evaluate per-clip RL tracking~\cite{liao2026supermimic} across all 53 OMOMO~\cite{li2023omomo} large-box clips under unscaled ($1.0\times$) box geometry ($3\text{ seeds}\times 512$ randomized episodes/clip; Fig.~\ref{fig:retarget}, Appendix~\ref{app:retarget}).
Because framewise kinematic retargeters map SMPL-X poses without contact dynamics—leaving foot slip, missed contacts, or center-of-mass overhang—SIMON refines a retargeting program $\prog$ from kinematic diagnostics whose initial references $r^{(0)}$ reach \textbf{75.0\%} at 6K RL steps, outperforming GMR~\cite{araujo2025gmr} (63.6\%) and original-box UMR~\cite{cao2026umr} (55.0\%).

\looseness=-1 Updates ($r^{(1)}$ at 6K, $r^{(2)}$ at 9K; +3K steps) average $\le 16$ medoid-nearest successes from 128 rollouts (4\,Hz filtered) and warm-start RL, cutting foot slip ($26.1\to 1.1$\,cm) and overhang ($54.3\to 39.1$\,cm; Fig.~\ref{fig:retarget}(b)), speeding 9K convergence (+4.0/+3.0 pts, 95\% CIs $>0$), and reaching \textbf{90.8\%} (SIMON) and \textbf{93.4\%} (OmniRetarget~\cite{OmniRetarget25}) at 12K (+4.8/+2.1 pts vs.\ 86.0\%/91.4\%, CIs crossing zero; Appendix~\ref{app:retarget}).

\section{Discussion and Conclusion}
\label{sec:conclusion}

\looseness=-1 \noindent\textbf{Limitations and future work.}
First, \mbox{SIMON Planner} uses only head depth, where $90^\circ$ side-step FoV clipping and close stereo occlusion precluded hardware planner deployment on narrow gaps and small picks (with small-object tasks handled via RGB-D learning in Sec.~\ref{sec:hardware}); active gaze, wrist cameras, and RGB-D encoders are natural extensions.
Second, agile maneuvers like parkour (\eg, PHP~\cite{wu2026php}) exceed our frozen tracker's envelope, motivating synthesis--tracker co-evolution.
Third, hardware learning incurs multi-minute API deliberation across 10 online trials; faster serving and slow--fast reasoning~\cite{muennighoff2025s1,zhang2025alphaone} will enable larger frozen-skill OOD evaluations.
Finally, while zero-LLM \mbox{SIMON-Gen} matches online synthesis under scene geometry or single-task vision, open-world visual diversity (HumanoidDojo) favors distilling \mbox{SIMON-Gen} rollouts into neural policies and world models—motivating a bidirectional flywheel where code synthesis curates verified data for stronger trackers and policies that expand what the agent can synthesize.

\looseness=-1 \noindent\textbf{Conclusion.}
We present SIMON, an agentic humanoid framework built on \emph{code as self-improving motion synthesis}.
Authoring 50\,Hz whole-body programs and tools as code, diagnosing physical mismatches via \mbox{HERO-S}, and distilling context $(E,S)$ via language-only RSI, SIMON solves 98.4\% of 1,856 scenes in one session (100.0\% across eight) without weight updates, unifying sim-to-real, real-world learning, and retargeting on G1.

\section*{Acknowledgements}
We thank Nikhil Sobanbabu, Shibo Zhao, Ruocheng Wang, Kaizhe Hu, Sihang Li, Marius Memmel, and Guanya Shi for insightful discussions on online adaptation, humanoid odometry, and whole-body control imitation learning.
We also thank Rocky Duan, Youjian Huang, Arnold Ong, and Tien Phan for support with the experimental hardware and resources.

\bibliographystyle{plainnat}
\bibliography{main}

\clearpage
\appendices
\renewcommand{\thesubsection}{\mbox{\thesection-\Roman{subsection}}}
\renewcommand{\thesubsectiondis}{\Roman{subsection}.}
\raggedbottom
\setcounter{topnumber}{2}%
\appendixcontents%
\widowpenalty=10000
\clubpenalty=10000
\makeatletter\@clubpenalty=10000\makeatother

\section{Simulation Benchmark and Verification Protocol}
\label{app:benchmark}

This appendix specifies the task structure, privilege levels, simulation dynamics, and binary verification rules for all 1,856 benchmark scenes summarized in Sec.~\ref{sec:setup} and Table~\ref{tab:app-tasks}.

\begin{table*}[t]
  \tablecaption{\textbf{Task, scene, and goal-predicate specifications across the 1,856-scene simulation benchmark.}
    All rollouts execute at 50\,Hz control (500\,Hz physics): deterministically in online synthesis and data generation (Tables~\ref{tab:synthesis},~\ref{tab:app-online}), and across three seeds with 0--20\,ms randomized actuator delay in closed-loop policy evaluation (Table~\ref{tab:main}).
    In column~4, \emph{Policy} indicates whether \mbox{SIMON Planner} receives an active yaw-frame 2D goal $g_{\mathrm{xy}}$ or infers the target purely from egocentric depth and instruction $\ell$ ($g_{\mathrm{xy}}{=}\mathbf{0}$).}{tab:app-tasks}
  \centering
  \benchfont\scriptsize
  \definecolor{HeadGray}{HTML}{4B5563}
  \setlength{\tabcolsep}{3.0pt}
  \renewcommand{\arraystretch}{1.12}
  \newcommand{\benchhead}[1]{\tabhead{#1}}
  \newcommand{\benchgroup}[1]{%
    \multicolumn{5}{@{}l@{}}{\tabgroup{#1}}}
  \begin{tabularx}{\linewidth}{@{}l c c l X@{}}
    \tabtop
    \benchhead{Benchmark Subtask} & \benchhead{Scenes} & \benchhead{Timeout}
      & \benchhead{Goal ($s_0$ / Policy)} & \benchhead{Binary Success Predicate $y=g(\tau)\in\{0,1\}$ and Contact Rules} \\
    \tabmid
    \benchgroup{Family 1: Contextual Navigation (704 Scenes; Non-Foot Obstacle Contact $>20$\,N Fails in Synthesis, $>50$\,N in Policy Eval.)} \\
    Obstacle Avoidance & 320 & 60\,s
      & 2D goal / $g_{\mathrm{xy}}$ (multi-goal)
      & \emph{Single obstacle} (64): corridor pass rule (pelvis crosses obstacles' far side $+0.30$\,m, capped at $L{-}0.30$\,m, no fall; online trigger: $\le 0.30$\,m, $<0.05$\,m/s for 0.5\,s). \emph{Curbs \& platforms} (128): step onto raised top (soles $\le 0.02$\,m) and descend past finish line. \emph{Multi-goal} (128): 1--3 sequential waypoints ($\le 0.50$\,m at $<0.15$\,m/s for 0.5\,s; final $\le 0.30$\,m) + 3\,s hold. \\
    Stairs Up / Down & 128 & 60\,s
      & Landing / $g_{\mathrm{xy}}{=}\mathbf{0}$
      & \emph{Ascent} (64): both soles supported on top landing within $0.02$\,m, settled $<0.05$\,m/s for 0.5\,s. \emph{Descent} (64): both soles on ground floor with pelvis past target line, settled for 0.5\,s. \\
    Low Clearance & 128 & 60\,s
      & 2D / edge; $g_{\mathrm{xy}}{=}\mathbf{0}$
      & \emph{Overhead bar/desk} (64): pass rule ($\le 20$\,N body contact in synth; online trigger $\le 0.30$\,m, settled 0.5\,s). \emph{Table crawl} (64): crawl past far edge by $\ge 0.35$\,m, then stand (pelvis $\ge 0.62$\,m above lower sole, tilt $\le 15^\circ$). \\
    Narrow Gap & 128 & 60\,s
      & 2D goal / $g_{\mathrm{xy}}{=}\mathbf{0}$
      & Traverse 0.44--0.52\,m doorway (64) or panel gap (64) by pass rule (no fall, $\le 20$\,N non-foot contact in synth, $\le 50$\,N in policy; online trigger: $\le 0.30$\,m, settled 0.5\,s + 3\,s hold). \\
    \tabmid
    \benchgroup{Family 2: Object Grasp and Place (576 Scenes; 144 Held-Out Unseen Objects; 2$\times$7-DoF Dex3 Hands)} \\
    Table Pick & 128 & 45\,s
      & Object / $g_{\mathrm{xy}}{=}\mathbf{0}$
      & Grasp object from tabletop, lift clear of surface, and hold stably in hand while returning to upright standing until episode end without falling. \\
    Floor Pick & 128 & 45\,s
      & Object / $g_{\mathrm{xy}}{=}\mathbf{0}$
      & Squat or kneel to grasp object from floor, lift clear, and hold stably in upright standing posture until episode end without falling. \\
    Floor$\,\to\,$Table & 64 & 45\,s
      & 2D pt.\ / $g_{\mathrm{xy}}{=}\mathbf{0}$
      & Pick from floor and place on tabletop (hull inside table, support $\ge 0.8mg$, bottom $\le 1$\,cm, release $<0.5$\,N for 0.5\,s); 3\,s later drift $\le 10$\,cm and tilt $\le 30^\circ$ (no separate drop-height cap in T2 eval). \\
    Table$\,\to\,$Bin & 128 & 45\,s
      & Bin / $g_{\mathrm{xy}}{=}\mathbf{0}$
      & Pick object from table, release into tabletop bin so object remains contained at episode end, and retract to upright standing. \\
    Floor$\,\to\,$Bin & 128 & 45\,s
      & Bin / $g_{\mathrm{xy}}{=}\mathbf{0}$
      & Pick object from floor and deposit into floor bin with both feet planted (kneeling during release prohibited), ending contained inside bin in upright stance. \\
    \tabmid
    \benchgroup{Family 3: Box Transportation (576 Scenes; Bimanual Manipulation Across Variable Box Sizes \& Masses)} \\
    Floor$\,\to\,$Table & 256 & 120\,s
      & Surface / $g_{\mathrm{xy}}{=}\mathbf{0}$
      & Lift box from floor, walk-carry (128) or step-place (128) to table/bench/sofa, and set down gently: base $\le 1.5$\,cm above surface, speed $<2$\,cm/s, hand contact $\le 1$\,N for 0.5\,s, release height $\le 10$\,cm; 3\,s later within $10$\,cm and $30^\circ$, final tilt $\le 20^\circ$. \\
    Floor$\,\to\,$Floor & 128 & 120\,s
      & 2D goal / $g_{\mathrm{xy}}$
      & Lift box from floor, carry to floor destination ($\le 0.50$\,m), and satisfy the same 0.5\,s gentle set-down, $\le 10$\,cm release height, 3\,s post-release stability, and $\le 20^\circ$ uprightness criteria. \\
    Table$\,\to\,$Floor & 128 & 120\,s
      & Floor / $g_{\mathrm{xy}}{=}\mathbf{0}$
      & Lift box from table, carry, and set down gently onto floor (boxes left on or knocked off table fail), satisfying all release, 3\,s stability, and $\le 20^\circ$ uprightness criteria. \\
    Pick \& Hold & 64 & 120\,s
      & Box / $g_{\mathrm{xy}}{=}\mathbf{0}$
      & Data gen.: lift and hold 3\,s (base $\ge 5$\,cm, support $\le 1$\,N, each EE $>1$\,N, speed $<5$\,cm/s, tilt $\le 45^\circ$). Closed-loop eval (Table~\ref{tab:main}): last 50 frames (1\,s) $>h_0{+}0.10$\,m (frames 25--49 mean), no fall. \\
    \tabbottom
  \end{tabularx}
  \captionbelowtable
\end{table*}

\subsection{Task Families and Physical Simulation}
\label{app:bench-composition}

\noindent\textbf{Three whole-body families with disjoint held-out splits.}
The 1,856 benchmark scenes span 16 task groups aggregated into 13 evaluation subtasks across three families (Table~\ref{tab:app-tasks}): \emph{Contextual Navigation} (704 scenes, 60\,s timeout), \emph{Object Grasp and Place} (576 scenes, 45\,s timeout), and \emph{Box Transportation} (576 scenes, 120\,s timeout).
All layout seeds, episode IDs, and object meshes are strictly disjoint from skill-discovery and planner-training splits; in particular, all 576 grasp-and-place episodes sample exclusively from 144 held-out household rigid-body meshes unseen during development or imitation learning.

\looseness=-1 \smallskip\noindent\textbf{Physics engine and deterministic vs.\ stochastic evaluation.}
All methods run in MuJoCo (500\,Hz physics integration, 50\,Hz control) on the 29-DoF Unitree G1 humanoid, fitted with 7-DoF Dex3 hands for dexterous grasp-and-place and calibrated rubber-paddle hands for crawling and box carrying.
Online agentic synthesis and motion generators (Tables~\ref{tab:synthesis} and~\ref{tab:app-online}) execute deterministically so identical references yield bit-exact rollouts, whereas closed-loop policies (Table~\ref{tab:main}) are evaluated across three seeds under randomized 0--20\,ms per-episode actuator delays.

\subsection{Synthesis vs.\ Deployment Privilege Levels}
\label{app:scene-schema}

\suppressfloats[t]
\begin{figure}[t]
\noindent\begingroup
\definecolor{ssInk}{HTML}{35434A}%
\definecolor{ssKey}{HTML}{276B6E}%
\definecolor{ssTeal}{HTML}{266669}%
\definecolor{ssTint}{HTML}{E2EDEE}%
\definecolor{ssRim}{HTML}{A8C9CB}%
\definecolor{ssBg}{HTML}{FAFCFC}%
\definecolor{ssSub}{HTML}{7A8388}%
\definecolor{ssPill}{HTML}{DAE8E9}%
\definecolor{ssPillEdge}{HTML}{9FC4C6}%
\ifcsname simonmonoMapped\endcsname\else\pdfmapline{+ubuntumono-regular <figs/src/fonts/ubuntumono-code.enc <figs/src/fonts/UbuntuMono-Regular.ttf}\expandafter\gdef\csname simonmonoMapped\endcsname{}\fi
\DeclareFontFamily{T1}{simonmono}{\hyphenchar\font=-1}%
\DeclareFontShape{T1}{simonmono}{m}{n}{<->figs/src/fonts/ubuntumono-regular}{}%
\newcommand{\ssCode}{\fontencoding{T1}\fontfamily{simonmono}\fontseries{m}\fontshape{n}\fontsize{5.7}{7.05}\selectfont\color{ssInk}}%
\newcommand{\ssLab}{\plotfont\fontsize{5.6}{6.4}\selectfont\plotmediumseries\color{ssTeal}}%
\newcommand{\ssMath}[1]{\scalebox{0.64}{\normalfont\normalsize\color{ssInk}$#1$}}%
\begin{tikzpicture}[x=1pt, y=1pt, every node/.style={inner sep=0pt, outer sep=0pt}]
\path[fill=ssBg, draw=ssRim, line width=.5pt, rounded corners=3pt] (0,0) rectangle (\dimexpr\linewidth-.5pt\relax,140.75);
\begin{scope}\clip[rounded corners=3pt] (0,0) rectangle (\dimexpr\linewidth-.5pt\relax,140.75);\fill[ssTint] (0,129.35) rectangle (\linewidth,140.75);\end{scope}
\draw[ssRim, line width=.4pt] (0,129.35) -- (\dimexpr\linewidth-.5pt\relax,129.35);
\path[draw=ssRim, line width=.5pt, rounded corners=3pt] (0,0) rectangle (\dimexpr\linewidth-.5pt\relax,140.75);
\node[anchor=base west] at (6.00,132.95) {\plotfont\fontsize{6.6}{7.4}\selectfont\plotmediumseries\color{ssTeal}Example Scene and Goal Specification};
\node[anchor=base east, fill=ssPill, draw=ssPillEdge, line width=.35pt, rounded corners=2pt, inner xsep=3pt, inner ysep=1.5pt] at (\dimexpr\linewidth-6.50pt\relax,133.10) {\plotfont\fontsize{5.2}{6}\selectfont\plotmediumseries\color{ssTeal}Grasp \& Place: Floor $\to$ Table};
\node[anchor=base west] at (6.00,119.05) {\ssLab Synthesis Scene Descriptor \ssMath{x}};
\node[anchor=base west] at (6.00,112.00) {\ssCode \char123{}\ {\color{ssKey}\char34{}task\char34{}}:\ \char34{}floor\char95{}to\char95{}table\char34{},};
\node[anchor=base west] at (6.00,104.95) {\ssCode \ \ {\color{ssKey}\char34{}timing\char34{}}:\ \char123{}{\color{ssKey}\char34{}task\char95{}start\char95{}s\char34{}}:\ 0.5,\ {\color{ssKey}\char34{}timeout\char95{}s\char34{}}:\ 45.0\char125{},};
\node[anchor=base west] at (6.00,97.90) {\ssCode \ \ {\color{ssKey}\char34{}prompt\char34{}}:\ \char34{}pick\ the\ object\ up\ from\ the\ floor\ and\ place\ it\ on\ the\ table\char34{},};
\node[anchor=base west] at (6.00,90.85) {\ssCode \ \ {\color{ssKey}\char34{}scene\char34{}}:\ \char123{}};
\node[anchor=base west] at (6.00,83.80) {\ssCode \ \ \ \ {\color{ssKey}\char34{}robot\char95{}start\char34{}}:\ [x0,\ y0,\ z0,\ yaw0],};
\node[anchor=base west] at (6.00,76.75) {\ssCode \ \ \ \ {\color{ssKey}\char34{}object\char34{}}:\ \char123{}{\color{ssKey}\char34{}pose6d\char34{}}:\ [...],\ {\color{ssKey}\char34{}bbox\char95{}m\char34{}}:\ [0.07,\ 0.07,\ 0.19],};
\node[anchor=base west] at (6.00,69.70) {\ssCode \ \ \ \ \ \ \ \ \ \ \ \ \ \ \ {\color{ssKey}\char34{}mass\char95{}kg\char34{}}:\ 0.42,\ {\color{ssKey}\char34{}has\char95{}upright\char95{}axis\char34{}}:\ true\char125{},};
\node[anchor=base west] at (6.00,62.65) {\ssCode \ \ \ \ {\color{ssKey}\char34{}table\char34{}}:\ \char123{}{\color{ssKey}\char34{}center\char34{}}:\ [xt,\ yt,\ 0.74],\ {\color{ssKey}\char34{}size\char34{}}:\ [0.80,\ 1.20,\ 0.74]\char125{}\ \char125{},};
\node[anchor=base west] at (6.00,55.60) {\ssCode \ \ {\color{ssKey}\char34{}goal\char34{}}:\ \char123{}{\color{ssKey}\char34{}target\char95{}xy\char34{}}:\ [gx,\ gy],\ {\color{ssKey}\char34{}surface\char95{}z\char34{}}:\ 0.74,};
\node[anchor=base west] at (6.00,48.55) {\ssCode \ \ \ \ \ \ \ \ \ \ \ {\color{ssKey}\char34{}tol\char95{}m\char34{}}:\ 0.10,\ {\color{ssKey}\char34{}tilt\char95{}deg\char34{}}:\ 30\char125{}\ \char125{}};
\draw[ssRim, line width=.35pt] (6.00,44.35) -- (\dimexpr\linewidth-6.50pt\relax,44.35);
\node[anchor=base west] at (6.00,34.90) {\ssLab Planner Input \color{ssSub}\plotfont\fontseries{m}\fontsize{5.6}{6.4}\selectfont(5\,Hz, without \ssMath{s_0})};
\node[anchor=base west] at (6.00,25.10) {\ssCode{\color{ssKey}prompt}};
\node[anchor=base west] at (41.62,25.10) {\ssMath{\ell}};
\node[anchor=base west] at (152.00,25.10) {\ssCode{\color{ssKey}depth}};
\node[anchor=base west] at (179.07,25.10) {\ssMath{I^{\mathrm{ego}}_{t-0.6\mathrm{s}:t}}};
\node[anchor=base west] at (6.00,15.70) {\ssCode{\color{ssKey}goal\char95{}xy}};
\node[anchor=base west] at (41.62,15.70) {\ssMath{\mathbf{0}\ \text{(masked; localized in depth)}}};
\node[anchor=base west] at (152.00,15.70) {\ssCode{\color{ssKey}memory}};
\node[anchor=base west] at (179.07,15.70) {\ssMath{M^{\mathrm{posed}}_{t-15\mathrm{s}:t}}};
\node[anchor=base west] at (6.00,6.30) {\ssCode{\color{ssKey}goal\char95{}valid}};
\node[anchor=base west] at (41.62,6.30) {\ssMath{0}};
\node[anchor=base west] at (152.00,6.30) {\ssCode{\color{ssKey}proprio}};
\node[anchor=base west] at (179.07,6.30) {\ssMath{o_{t-5\mathrm{s}:t}}};
\end{tikzpicture}\endgroup
\end{figure}

Scenes and goals are exposed at two distinct privilege levels matching the synthesis and deployment regimes of Tables~\ref{tab:synthesis} and~\ref{tab:main} (see the schematic specification card in this subsection):

\smallskip\noindent\textbf{Privileged synthesis interface ($s_0, g$).}
During online synthesis and data generation, each scene $x=(\ell,s_0,g)$ provides:
(1)~the natural-language instruction $\ell$ (\eg, \emph{``pass the door''} or \emph{``pick the object up from the floor and place it on the table''});
(2)~the initial world-frame robot standing pose;
(3)~full scene geometry $s_0$—3D bounding boxes, 6D poses, support heights, doorway widths/orientations, stair dimensions, and object or box geometries and masses—with no precomputed routes or keyframes; and
(4)~the goal specification $g$, timeout, and plain-language verification rule (Table~\ref{tab:app-tasks}).
In multi-goal room navigation, waypoints are revealed sequentially—each next goal unlocks only after the active waypoint is held ($\le 0.50$\,m at $<0.15$\,m/s for 0.5\,s)—preventing offline path shortcutting.

\smallskip\noindent\textbf{Zero-cost offline screening vs.\ metered physics trials.}
Offline forward/inverse kinematics, trajectory construction, signed-clearance checks, and cached trajectory replays consume \emph{zero} trial budget.
Only distinct trajectories rolled out in MuJoCo count against the 10-trial per-scene budget, returning the binary verdict $y\in\{0,1\}$, predicate breakdown, first violated condition, 50\,Hz state/contact traces, and multi-view keyframe renders.

\smallskip\noindent\textbf{Onboard-only deployment interface (\mbox{SIMON Planner}).}
At policy deployment (Table~\ref{tab:main}), both $s_0$ and rollout diagnostics $d$ are withheld.
Every 0.2\,s (5\,Hz), \mbox{SIMON Planner} receives only the language command $\ell$, a yaw-frame 2D goal vector $g_{\mathrm{xy}}\in\mathbb{R}^2$ gated by a binary validity mask (active only for goal-directed navigation and floor-to-floor box delivery in Table~\ref{tab:app-commands}, and zeroed whenever the target is visually identifiable in depth), egocentric head-camera depth, and proprioception with SuperOdometry~\cite{zhao2025resilient}.
Obstacle geometry, gap orientation, stair risers, support heights, and object poses must therefore be inferred purely from egocentric depth and posed-depth memory.

\subsection{Success Predicates, Safety Caps, and Quality Gates}
\label{app:goal-rules}

\noindent\textbf{Fall termination and non-foot contact limits.}
Table~\ref{tab:app-tasks} specifies the binary verifier $g(\tau)$ for all 13 subtasks.
Any episode terminates immediately upon a \emph{fall}: pelvis height $<0.15$\,m, pelvis/torso/head floor contact $>5$\,N, or pelvis tilt $>80^\circ$ from vertical (exempting pelvis tilt during hands-and-knees table crawling).
To rule out physically destructive shortcuts, navigation synthesis caps non-foot body--environment contact at 20\,N (excluding walked-on treads, curbs, and platforms) and appends a 3\,s post-goal standing hold.

\smallskip\noindent\textbf{Controlled placement vs.\ dropping.}
Box placement subtasks enforce four criteria: low release height ($\le 10$\,cm above final rest), clean hand release ($\le 1$\,N contact), 3\,s post-release stability ($\le 10$\,cm drift, $\le 30^\circ$ rotation), and final uprightness ($\le 20^\circ$); object Floor$\,\to\,$Table enforces tabletop containment, support $\ge 0.8mg$, bottom clearance $\le 1$\,cm, release $<0.5$\,N, and 3\,s stability ($\le 10$\,cm drift, $\le 30^\circ$ tilt).

{\tolerance=2500\emergencystretch=1.5em\looseness=-1
\smallskip\noindent\textbf{Post-hoc motion-quality gate.}
Beyond primary task completion (Tables~\ref{tab:synthesis}--\ref{tab:main}), a strict post-hoc \emph{motion-quality gate} filters out rollouts with excessive joint velocities, extreme waist twist, or unnatural non-working arm postures; single-session SIMON retains 92.1\% quality-gated completion vs.\ 69.1\% for ASPIRE~\cite{lu2026aspire}.\par}

\section{Evaluation Protocols on Public Benchmarks}
\label{app:public-bench}

\subsection{SIMPLE Zero-Demonstration Protocol}

\looseness=-1 \noindent\textbf{Observation interface and zero-LLM deployment.}
On SIMPLE~\cite{wei2026simple}, we run eight Claude Code sessions per task (Claude Fable~5.2 at maximum effort, rather than Claude Opus~5.5 in Table~\ref{tab:synthesis}) sharing an initially empty file-based context $(E,S)$ to author Python policies that stream 50\,Hz whole-body references and hand targets to \mbox{HERO-S}.
At test time, the compiled program observes only the task instruction, 43 joint angles, and the left head-camera RGB frame, with zero LLM calls.
Sessions receive no demonstrations (including human videos), learned policies, recorded walking clips, web access, or per-layout branches, and instead synthesize locomotion directly in code.
\mbox{HERO-S} replaces SIMPLE's stock whole-body controllers and PD gains and receives simulator pelvis pose internally (withheld from the control program); BendPick uses the \texttt{BendPickMP-v0} environment.

\looseness=-1 \smallskip\noindent\textbf{Offline split isolation and validation selection.}
Before each campaign, we fix three disjoint layout splits per task: 10 practice layouts (exposing simulator ground truth), 30 validation layouts drawn via SIMPLE's built-in reset and level loader (returning only binary outcomes, stdout, and RGB frames without ground truth), and 30 held-out test layouts (10 each for Levels~0--2).
Test layouts remain sealed throughout offline development, and exploration runs to a fixed 4\,h wall-clock budget rather than stopping early once validation passes.
At the 4\,h mark, each session's final candidate program runs once per validation layout with zero LLM calls, and we select the top-scoring validation candidate under a deterministic tie-breaker.
Table~\ref{tab:external}(a, \mbox{SIMON-Gen}) reports one agent-free rollout (Success@1) of that program per unseen test layout (0\,s test-time deliberation, \$0 test-time LLM); resuming those sessions afterward for online adaptation directly on the test layouts (observing only outcomes and RGB frames across up to 10 tries per layout) reaches 30/30 per task (90/90 total) within 3 tries.

\looseness=-1 \smallskip\noindent\textbf{Cold-start online learning and diagnostic checks.}
Table~\ref{tab:external}(a, \mbox{SIMON}) separately evaluates \emph{cold-start online learning from scratch} directly on the 30 test layouts: eight fresh Claude Fable~5.2 sessions per task (high reasoning effort, without fast mode) start with empty $(E,S)$, no practice or validation splits, and no simulator ground truth or camera intrinsics, adapting online from binary outcomes, stdout, and head-camera RGB across up to 10 tries per layout.
At Success@1/2/3, online \mbox{SIMON} reaches 20/30/30 on XMovePick (50.9\,min wall-clock, 40 tries), 20/28/30 on XMoveBendPick (36.5\,min, 42 tries), and 24/29/30 on BendPick (40.2\,min, 37 tries).
Overall, SIMON solves \textbf{64/87/90} of the 90 layouts in 119 total tries—averaging just 1.32 tries and 1.4\,min wall-clock time per layout (42.5\,min per task across eight parallel sessions, or 11.3 session-min per layout including simulator execution).
For XMovePick and BendPick, we evaluate on the 30 official \texttt{SIMPLE-eval} layouts; because no static evaluation split is publicly released for XMoveBendPick (so prior evaluations such as ATLAS~\cite{ren2026atlas} likewise draw from environment resets), we sample its 30 test layouts once via SIMPLE's built-in reset and level loader before evaluation.
In agent-free diagnostic ablations (one rollout per test layout), replacing head-camera frames with a constant blank image drops \mbox{SIMON-Gen} to 0/30 on all three tasks—confirming genuine visual grounding—whereas replacing simulator pelvis pose in \mbox{HERO-S} with simulated SuperOdometry on XMoveBendPick preserves 30/30 success across all three noise seeds.
By contrast, replaying a single recorded practice trajectory open-loop solves all 10 practice layouts per task, underscoring why held-out visual validation beyond the practice split is essential.
Because synthesized SIMPLE policies process head-camera RGB directly in Python with zero in-rollout VLM queries (\$0/rollout), API cost comes solely from the outer Claude Fable~5.2 coding sessions: at API list price, the 4\,h/task offline exploration producing \mbox{SIMON-Gen} totals \$2,357 across all three tasks (\$786/task; 1.43B total tokens—11.9M output, 1.38B cached input, and 30.3M cache-write tokens over 7,053 turns: \$799 on XMovePick, \$851 on XMoveBendPick, and \$707 on BendPick) and runs at \textbf{\$0.00} at test time, whereas cold-start online \mbox{SIMON} solves all 90 test layouts (119 tries) using 365.7M total tokens (3.16M output: 148.1M on XMovePick, 108.5M on XMoveBendPick, and 109.1M on BendPick), or $\sim$\$625--\$750 in total ($\sim$\$210--\$250/task, $\sim$\$7--\$8 per solved layout).
Representative diagnostic loops are traced in Appendix~\ref{app:public-cases} (Fig.~\ref{fig:app-public-cases}); evaluator and split details accompany our code release.

\subsection{HumanoidDojo Zero-Demonstration Protocol}
\label{app:dojo-protocol}

\begin{figure*}[t]
  \centering
  \definecolor{dojoHero}{HTML}{10424F}
  \definecolor{dojoTeal}{HTML}{2F7F83}
  \definecolor{dojoRose}{HTML}{A94C62}
  \definecolor{dojoSand}{HTML}{BA8248}
  \definecolor{dojoVal}{HTML}{88A3AA}
  \definecolor{dojoWash}{HTML}{E6F0F1}
  \definecolor{dojoRef}{HTML}{8A969C}
  \pgfplotsset{
    dojo panel/.style={
      results axis, scale only axis,
      width=.422\linewidth, height=116pt,
      xmin=0, ymin=0, ymax=64,
      xtick={0,8,16,24,32,40,48},
      ytick={0,15,30,45,60},
      y axis line style={draw=none}, ytick style={draw=none},
      yticklabel style={inner sep=1.2pt},
      xticklabel style={inner sep=1.5pt},
      scaled x ticks=false, clip marker paths=false,
      label style={font=\plotfont\fontsize{7.8}{8.8}\selectfont\plotmediumseries},
      legend cell align=left,
      legend style={
        font=\plotfont\fontsize{6.35}{7.3}\selectfont,
        text=plotInk, fill=none, draw=none, inner sep=0pt,
        nodes={inner xsep=1.6pt, inner ysep=0.5pt}},
      legend image code/.code={%
        \draw[##1] (0pt,0pt) -- (10pt,0pt);},
    },
  }
  \tikzset{
    dojo val/.style={font=\resultlabelfont, inner sep=1pt},
    dojo ref/.style={font=\plotfont\fontsize{5.95}{6.7}\selectfont, text=plotInk!68, inner sep=1pt},
    dojo tag/.style={font=\plotfont\fontsize{5.9}{6.6}\selectfont\itshape, text=dojoHero!62, inner sep=1pt},
    dojo title/.style={font=\normalfont\rmfamily\fontsize{8.0}{9.0}\selectfont\bfseries,
      text=black, anchor=north, align=center, inner sep=0pt, yshift=-4.5pt},
  }
  \begin{simonplot}
  \begin{tikzpicture}
    \begin{axis}[
      dojo panel, name=overall,
      xmax=52.2,
      xlabel={Offline Exploration Time (h)}, xlabel style={name=overallX},
      ylabel={Success Rate (\%)},
      legend pos=north west,
      legend style={yshift=-2pt, xshift=1pt},
    ]
      \draw[densely dotted, dojoRef!85, line width=.58pt] (axis cs:0,30.8) -- (axis cs:50.2,30.8);
      \node[dojo ref, anchor=south east] at (axis cs:50.0,31.1) {Xiaomi-1 (30.8\%)};
      \draw[densely dotted, dojoRef!70, line width=.48pt] (axis cs:0,27.0) -- (axis cs:50.2,27.0);
      \node[dojo ref, anchor=north east] at (axis cs:50.0,26.6) {Fast-WAM (27.0\%)};
      \draw[densely dotted, dojoRef!70, line width=.48pt] (axis cs:0,4.8) -- (axis cs:50.2,4.8);
      \node[dojo ref, anchor=south east] at (axis cs:50.0,5.0) {GPT-6-Astra (Default: 4.8\%)};

      \addplot[draw=none, forget plot, name path=zeroA] coordinates {(0,0) (48,0)};
      \addplot[draw=none, forget plot, name path=heroAll]
        coordinates {
          (0,0) (4,8.7) (8,13.6) (12,17.0) (16,30.4) (20,36.8) (24,37.1)
          (28,36.5) (32,39.3) (36,41.8) (40,44.9) (44,47.4) (48,48.8)
        };
      \addplot[draw=none, fill=dojoTeal, fill opacity=.085, forget plot]
        fill between[of=heroAll and zeroA];

      \addplot[dojoHero, solid, line width=1.9pt, line join=round,
        mark=*, mark size=2.0pt, mark options={fill=dojoHero, draw=white, line width=.5pt}]
        coordinates {
          (0,0) (4,8.7) (8,13.6) (12,17.0) (16,30.4) (20,36.8) (24,37.1)
          (28,36.5) (32,39.3) (36,41.8) (40,44.9) (44,47.4) (48,48.8)
        };
      \addlegendentry{Test, Default starts (800 rollouts)}

      \addplot[only marks, forget plot, dojoHero,
        mark=*, mark size=2.45pt, mark options={fill=dojoHero, draw=white, line width=.65pt}]
        coordinates {(48,48.8)};

      \addplot[only marks, dojoRose,
        mark=diamond*, mark size=2.8pt, mark options={fill=dojoRose, draw=white, line width=.55pt},
        legend image code/.code={%
          \draw[dojoRose, fill=dojoRose, draw=white, line width=.4pt]
            plot[mark=diamond*, mark size=2.6pt] coordinates {(5pt,0pt)};}]
        coordinates {(24,36.6) (48,48.3)};
      \addlegendentry{Test, Rand.\ starts (800 rollouts)}

      \node[dojo val, anchor=south west, text=dojoHero, xshift=2.2pt, yshift=3.2pt] at (axis cs:24,37.1) {37.1\%};
      \node[dojo val, anchor=north west, text=dojoRose, xshift=2.2pt, yshift=-1.6pt] at (axis cs:24,36.6) {36.6\%};
      \node[dojo val, anchor=south, text=dojoHero, xshift=-2pt, yshift=3.8pt] at (axis cs:48,48.8) {\textbf{48.8\%}};
      \node[dojo val, anchor=north, text=dojoRose, xshift=1.5pt, yshift=-4.0pt] at (axis cs:48,48.3) {\textbf{48.3\%}};
    \end{axis}

    \coordinate (pScene) at ([xshift=34pt]overall.south east);
    \begin{axis}[
      dojo panel, name=scenes, at={(pScene)}, anchor=south west,
      xmax=56.2,
      xlabel={Offline Exploration Time (h)}, xlabel style={name=scenesX},
      ylabel={Per-Scene Success (\%)},
      legend columns=2,
      legend pos=south east,
      legend style={yshift=3.5pt, xshift=-3pt, /tikz/every even column/.append style={column sep=6pt}},
    ]
      \addplot[dojoHero, solid, line width=1.6pt, line join=round,
        mark=*, mark size=1.78pt, mark options={fill=dojoHero, draw=white, line width=.45pt}]
        coordinates {(0,0) (4,21.5) (8,18.5) (12,16.0) (16,31.5) (20,36.5) (24,38.5) (28,34.5) (32,38.0) (36,44.5) (40,51.5) (44,54.0) (48,57.5)};
      \addlegendentry{Apartment}
      \node[dojo val, anchor=west, text=dojoHero, xshift=3pt] at (axis cs:48,57.5) {\textbf{57.5\%}};

      \addplot[dojoTeal, solid, line width=1.55pt, line join=round,
        mark=square*, mark size=1.62pt, mark options={fill=dojoTeal, draw=white, line width=.45pt}]
        coordinates {(0,0) (4,2.3) (8,16.5) (12,31.0) (16,32.0) (20,38.0) (24,42.0) (28,42.5) (32,45.5) (36,46.0) (40,52.0) (44,53.0) (48,52.5)};
      \addlegendentry{Office}
      \node[dojo val, anchor=west, text=dojoTeal, xshift=3pt] at (axis cs:48,52.5) {\textbf{52.5\%}};

      \addplot[dojoRose, solid, line width=1.5pt, line join=round,
        mark=diamond*, mark size=2.12pt, mark options={fill=dojoRose, draw=white, line width=.45pt}]
        coordinates {(0,0) (4,10.0) (8,11.0) (12,11.5) (16,24.0) (20,36.5) (24,35.0) (28,37.0) (32,39.0) (36,40.5) (40,40.5) (44,47.1) (48,46.0)};
      \addlegendentry{Industry}
      \node[dojo val, anchor=west, text=dojoRose, xshift=3pt] at (axis cs:48,46.0) {\textbf{46.0\%}};

      \addplot[dojoSand, solid, line width=1.5pt, line join=round,
        mark=triangle*, mark size=2.08pt, mark options={fill=dojoSand, draw=white, line width=.45pt}]
        coordinates {(0,0) (4,1.0) (8,8.5) (12,9.6) (16,34.0) (20,36.0) (24,33.0) (28,32.0) (32,34.5) (36,36.0) (40,35.5) (44,35.5) (48,39.0)};
      \addlegendentry{Retail}
      \node[dojo val, anchor=west, text=dojoSand, xshift=3pt] at (axis cs:48,39.0) {\textbf{39.0\%}};
    \end{axis}

    \node[dojo title] at (overallX.south) {(a) Overall Scaling on HumanoidDojo-Main (0--48\,h)};
    \node[dojo title] at (scenesX.south) {(b) Per-Scene Test Success (Default Starts, 0--48\,h)};
  \end{tikzpicture}
  \end{simonplot}
  \vspace{-3pt}
  \caption{\textbf{Exploration-time scaling of SIMON on HumanoidDojo-Main (40 tasks, zero demos, frozen weights).}
    (a)~Starting from 0\% pre-exploration, sealed test success (800 rollouts/checkpoint, Default starts, excluding init faults) climbs steadily across the 48\,h exploration campaign: $8.7\%$ (4\,h), $13.6\%$ (8\,h), $17.0\%$ (12\,h), $30.4\%$ (16\,h), $36.8\%$ (20\,h), $37.1\%$ (24\,h; Random $36.6\%$), $36.5\%$ (28\,h), $39.3\%$ (32\,h), $41.8\%$ (36\,h), $44.9\%$ (40\,h), $47.4\%$ (44\,h), and \textbf{48.8\%} at 48\,h (47.0 progress), with \textbf{48.3\%} (\textbf{51.4} progress) on Random starts—surpassing GPT-6-Astra (4.8\%) and all $\sim$50-demo policies (Fast-WAM 27.0\%, Xiaomi-1 30.8\% SR / 44.0 progress).
    (b)~Sealed Default-start success improves across all four furnished rooms over the 48\,h campaign (Apartment $21.5\to \mathbf{57.5\%}$, Office $2.3\to \mathbf{52.5\%}$, Industry $10.0\to \mathbf{46.0\%}$, Retail $1.0\to \mathbf{39.0\%}$ from 4\,h to 48\,h).}
  \label{fig:dojo-scaling}
  \vspace{-8pt}
\end{figure*}

\looseness=-1 \noindent\textbf{Offline exploration and sealed-test isolation.}
On HumanoidDojo-Main~\cite{guo2026humanoiddojo} (40 tasks spanning four furnished 10-task rooms), eight cooperating Claude Fable~5.2 sessions (high reasoning effort, shared file context) explore for a 48\,h offline budget to develop one unified 40-task Python control program (\mbox{SIMON}).
No demonstrations, teleoperated trajectories, or human videos are provided at any stage.
During exploration, sessions practice on disjoint training starts ($k\in\{0,\dots,999\}$) across 39 of the 40 task scenes (with one retail task withheld from training) using binary verdicts, stage timelines, and RGB frame summaries, alongside neutral flat-floor practice scenes; candidate revisions are promoted only when they outperform the incumbent on a paired 78-episode validation check (2 unseen training starts per task, 180\,s horizon).
All 20 sealed test starts per task remain strictly isolated (SHA-256 verified) throughout development, and every evaluated snapshot passed automated pre-evaluation checks confirming zero test-split access and zero hardcoded or recorded trajectories.
For agent-free deployment (\$0 test-time LLM), \mbox{SIMON-Gen} (Table~\ref{tab:external}(b)) is compiled from the 48\,h checkpoint over a 2\,h offline pass with LLM queries disabled (withholding all test-split outcomes) and verified at evaluation to make zero runtime model calls.

\looseness=-1 \smallskip\noindent\textbf{Start protocols, runtime VLM budget, and scoring.}
Every checkpoint evaluation runs 800 rollouts (40 tasks $\times$ 20 rollouts of 180\,s after the 2.0\,s standing settle) under unmodified scenes, physics, actuator limits, and rubrics: \emph{Random} evaluates the 20 sealed randomized starts/task (official learned-policy protocol), whereas \emph{Default} ($^{\dagger}$ in Table~\ref{tab:external}(b)) runs 20 fresh rollouts from each task's default start (Agent Track protocol).
Online \mbox{SIMON} queries Claude Fable~5.2 ($\le 8{,}192$ output tokens, $\le 16$ images) at most 250 times/rollout (the Agent Track cap, physics paused); unlike GPT-6-Astra~\cite{openai2026gpt6astra,guo2026humanoiddojo}, which uses online demo lessons and cross-episode memory, our frozen program uses no test demos, code edits, or cross-episode memory.
Only fully completed tasks count toward headline success (failed, timed-out, or unverified rollouts—including the withheld retail task—count as failures; simulator-init faults are excluded, and API-interrupted episodes retry at most twice), while progress averages stage scores across the 39 stage-scored tasks (9 in Apartment on Default starts, 9 in Office on Random starts, 10 elsewhere; four-room means for \mbox{SONIC} and \mbox{SIMON-Gen}: 28.7 and 27.0).
On 48\,h Random starts (386/800), \mbox{SIMON} reaches 49.5\% / 55.9 (Apartment), 54.5\% / 54.3 (Office), 37.5\% / 46.1 (Retail), and 51.5\% / 49.4 (Industry), averaging \textbf{48.3\%} / \textbf{51.4}—beating Xiaomi-1 (30.8\% / 44.0) by +17.5\% / +7.4 and improving over 24\,h \mbox{SIMON} (36.6\% / 45.4: 39.5\% / 51.2, 41.5\% / 54.3, 29.5\% / 37.2, 36.0\% / 39.6); on 48\,h Default starts (390/800), it scores 57.5\% / 60.1, 52.5\% / 48.3, 39.0\% / 37.3, and 46.0\% / 43.5 (\textbf{48.8\%} / \textbf{47.0}).
Pairing 24\,h \mbox{SIMON} with unmodified GEAR-SONIC~\cite{luo2025sonic} (\textbf{\mbox{SIMON}\,(SONIC, 24\,h)}; zero simulator pose anywhere) scores 31.5\% / 43.1, 23.0\% / 34.9, 13.0\% / 16.7, and 10.0\% / 20.2 on Random starts (\textbf{19.4\%} / \textbf{28.6}; 27.6 VLM calls/rollout, \$505.88 test API)—beating GR00T N1.7, $\Psi_0$, XR-1, and GPT-6-Astra without privileged root pose while trailing 24\,h \mbox{HERO-S} by $17.2\%$ (using 6--10 training nodes sharing the 750\,calls/min gateway vs.\ 18 for \mbox{HERO-S}, reflecting both global tracking and exploration throughput).
Agent-free 48\,h \mbox{SIMON-Gen} (\$0 LLM, Random) scores 16.0\% / 36.2, 27.5\% / 36.1, 3.5\% / 15.5, and 9.5\% / 20.3 (\textbf{14.1\%} / \textbf{26.8}; four-room 27.0 vs.\ 13.3\% / 26.9 at 24\,h), surpassing GR00T N1.7, $\Psi_0$, and GPT-6-Astra while illustrating the boundary of hand-coded RGB rules across 40 tasks in four rooms without runtime VLM reasoning.

\looseness=-1 \smallskip\noindent\textbf{How capability scales over 48\,h of exploration.}
Archiving the best validated program every 4\,h across the 48\,h campaign and evaluating each snapshot on 800 sealed Default-start rollouts reveals how generalizable humanoid skills emerge over time without demonstrations or weight updates (Fig.~\ref{fig:dojo-scaling}).
In the first 4--12\,h, sessions focus on basic visual grounding, safe locomotion, and early room interactions, lifting test success from \textbf{8.7\%} / 20.7 at 4\,h (Apartment 21.5\%, Office 2.3\%, Retail 1.0\%, Industry 10.0\%) to \textbf{13.6\%} / 26.5 at 8\,h and \textbf{17.0\%} / 31.9 at 12\,h (16.0\%, 31.0\%, 9.6\%, 11.5\%).
Between 12\,h and 20\,h, once reusable navigation, depth-alignment, and grasp-and-place routines mature and propagate across cooperating sessions, test performance nearly doubles—jumping to \textbf{30.4\%} / 36.9 at 16\,h and \textbf{36.8\%} / 43.4 at 20\,h (36.5\%, 38.0\%, 36.0\%, 36.5\%), with Retail and Industry surging over $24\%$ as shared skills transfer across rooms.
From 24\,h onward, continual refinement of contact-rich manipulation, articulated-object handling, and failure recovery drives steady gains across every room—rising from \textbf{37.1\%} / 42.9 at 24\,h (38.5\%, 42.0\%, 33.0\%, 35.0\%; Random starts: 36.6\% / 45.4) through \textbf{36.5\%} (28\,h), \textbf{39.3\%} (32\,h), \textbf{41.8\%} (36\,h), \textbf{44.9\%} (40\,h), and \textbf{47.4\%} / 50.3 (44\,h) to \textbf{48.8\%} / 47.0 at 48\,h (57.5\%, 52.5\%, 39.0\%, 46.0\%).
Notably, the curves in Fig.~\ref{fig:dojo-scaling} remain far from convergence at 48\,h: as remaining misses stem from unvisited task edge cases rather than tracker limits, continued exploration is projected to reach much higher success (very likely ${>}80\%$), though we stopped at 48\,h rather than spending excessive tokens on one benchmark.

\looseness=-1 \smallskip\noindent\textbf{API token and inference cost breakdown.}
At API list price, the 48\,h offline exploration campaign totals $\sim$\$24K--\$28K ($\sim$\$12K--\$14K per 24\,h) across two distinct components:
(i)~\emph{outer coding-agent sessions} ($\sim$\$9.0K--\$9.1K over 48\,h, or $\sim$\$190/h across all eight Claude Fable~5.2 sessions—\eg, \$4,564 over a 24\,h window spanning 14.2K API turns, 14.3M output tokens, and 3.04B cached input tokens) that write, diagnose, and refine the unified 40-task program; and
(ii)~\emph{in-rollout visual VLM inference} ($\sim$\$15K--\$19K, roughly two-thirds of exploration cost) across 30,904 training and 78-episode validation rollouts, where the executing policy queries Claude Fable~5.2 on egocentric RGB frames during 180\,s physical episodes.
By contrast, offline compilation of the frozen 48\,h program into agent-free \mbox{SIMON-Gen} disables in-episode VLM queries and runs for 2\,h at $\sim$\$300--\$380 (827 agent turns, 0.82M output and 175M cached input tokens, \$0 in-rollout cost).
At test time (800 rollouts = 40 tasks $\times$ 20 starts), online 48\,h \mbox{SIMON} costs \$646.12 on Random starts (20.9 VLM calls/rollout, \$0.81/rollout; 38.7M input and 8.4M output tokens) and \$657.98 on Default starts (21.4 calls/rollout, \$0.82/rollout), whereas \mbox{SIMON-Gen} runs at \textbf{\$0.00} (evaluating all 13 800-rollout checkpoints for Fig.~\ref{fig:dojo-scaling} additionally totaled \$8,833).
This breakdown also explains the cost difference relative to our 1,856-scene benchmark (Table~\ref{tab:synthesis}): there, synthesized motion programs execute in closed loop \emph{without} runtime VLM calls (\$0/rollout), so only outer coding-agent reasoning incurs API cost—requiring just \$278 to solve 98.4\% of scenes with one 4\,h session per group and \$1,078 for 100.0\% with eight cooperating sessions per group.

\looseness=-1 \smallskip\noindent\textbf{Sensory boundary and custom low-level tracker disclosure.}
We report local evaluations rather than official Agent Track leaderboard submissions because HumanoidDojo permits disclosed custom low-level controllers for learned policies, whereas the Agent Track fixes the controller interface to GR00T WBC or GEAR-SONIC.
Throughout evaluation, our high-level program strictly respects the onboard sensory boundary—observing only egocentric RGB, joint encoders, simulated IMU orientation, the task instruction, and proprioceptive \emph{leg odometry}, with zero access to ground-truth pelvis or object poses.
Because HumanoidDojo does not simulate LiDAR, this creates an asymmetric trade-off relative to our real Unitree G1 hardware: on the physical robot, both planning and \mbox{HERO-S} run on onboard LiDAR--inertial SuperOdometry without privileged state, whereas in HumanoidDojo the high-level program must localize over 180\,s horizons using noisier leg odometry that drifts under foot slip (median 2.3\,cm, 90th percentile 8.3\,cm, and up to 37.6\,cm terminal XY drift across 32 validation episodes).
In the absence of simulated LiDAR, our disclosed low-level tracker \mbox{HERO-S} reads simulator pelvis pose internally (never exposed to the high-level program); as shown in Table~\ref{tab:app-heros55k}, replacing true root pose with simulated SuperOdometry and 20\,ms delay changes \mbox{HERO-S} tracking success by at most $2.7\%$--$7.9\%$.
Evaluation scripts accompany our code release.

\section{HERO-S Formulation, Training, and Tracking Benchmarks}
\label{app:tracker}

\begin{figure*}[t]
  \centering
  \includegraphics[width=0.88\textwidth]{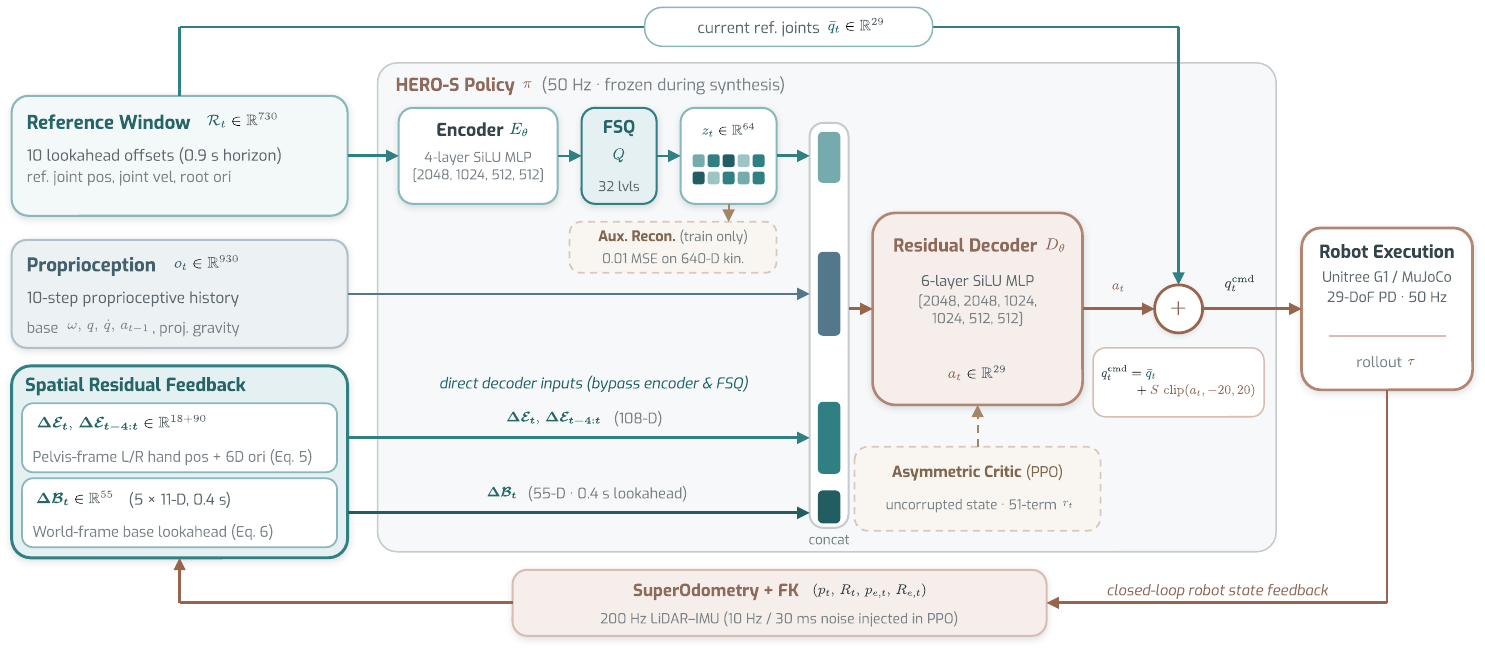}
  \vspace{-4pt}
  \caption{\textbf{\mbox{HERO-S} policy architecture and spatial residual feedback.}
    At 50\,Hz, encoder $E_\theta$ and FSQ $Q$ compress the 0.9\,s reference $\mathcal{R}_t$ into tokens $z_t\in\mathbb{R}^{64}$.
    Proprioception $o_t$ and SuperOdometry/FK residuals---pelvis-frame hand $(\textcolor{referenceTeal}{\boldsymbol{\Delta\mathcal{E}_t}}, \textcolor{referenceTeal}{\boldsymbol{\Delta\mathcal{E}_{t-4:t}}})$ (Eq.~\eqref{eq:app-heros-ee}) and world-frame base lookahead $\textcolor{referenceTeal}{\boldsymbol{\Delta\mathcal{B}_t}}$ (Eq.~\eqref{eq:app-heros-base})---bypass $E_\theta, Q$ directly into decoder $D_\theta$, whose actions $a_t$ add to $\bar{q}_t$ for PD targets $q_t^{\mathrm{cmd}}$ (Eq.~\eqref{eq:app-heros-action}); dashed blocks are training-only.}
  \label{fig:app-heros-arch}
  \vspace{-6pt}
\end{figure*}

\looseness=-1 This appendix presents the architecture (Fig.~\ref{fig:app-heros-arch}), training corpus (Table~\ref{tab:app-heros-data}), reward objective, domain randomization and three-stage curriculum (Table~\ref{tab:app-heros-dr}), and residual-feedback formulation of \mbox{HERO-S} (Sec.~\ref{sec:tracker}), followed by controlled residual ablations (Table~\ref{tab:app-tracker-obs}) and held-out evaluations against open-source trackers (Tables~\ref{tab:app-heros55k}--\ref{tab:app-holosoma}).

\subsection{Architecture, Training Corpus, and Reward Formulation}
\label{app:heros-arch}

\noindent\textbf{Tokenized reference encoder and residual decoder.}
\mbox{HERO-S} builds on SONIC's~\cite{luo2025sonic} quantized motion-token architecture while extending HERO's~\cite{dong2026hero} closed-loop residual feedback to full 29-DoF whole-body tracking.
At each 50\,Hz step $t$, reference window $\mathcal{R}_t\in\mathbb{R}^{730}$ stacks 10 frames $k\in\{0,5,\dots,45\}$ (0.9\,s): 29-D joint positions/velocities and 6-D pelvis-frame root orientation (640-D body slice) plus a 9-D box pose (90-D, zeroed when blind).
An MLP encoder $E_\theta$ with SiLU~\cite{elfwing2018sigmoid} activations and hidden widths $(2048,1024,512,512)$ maps $\mathcal{R}_t$ to a finite scalar quantizer (FSQ)~\cite{mentzer2024finite} $Q$, yielding two 32-D tokens $z_t = Q(E_\theta(\mathcal{R}_t))\in\mathbb{R}^{64}$ (32 levels per scalar).
Proprioception $o_t\in\mathbb{R}^{930}$ stacks a 10-step history of base angular velocity, joint positions (relative to default stance), joint velocities, previous actions $a_{t-1}$, and projected gravity.
Conditioned on $(z_t, o_t)$ and the spatial residuals $(\dEE, \dBase)$—which bypass $E_\theta$ and $Q$ directly into the decoder (Fig.~\ref{fig:app-heros-arch}; Appendix~\ref{app:heros-residuals})—a six-layer SiLU MLP decoder $D_\theta$ with widths $(2048,2048,1024,1024,512,512)$ predicts normalized residual actions $a_t\in\mathbb{R}^{29}$ (Eq.~\eqref{eq:tracker}), producing joint PD position targets
\begin{equation}
  q_t^{\mathrm{cmd}} = \bar{q}_t + S\,\operatorname{clip}(a_t,-20,20)\in\mathbb{R}^{29},
  \label{eq:app-heros-action}
\end{equation}
where $\bar{q}_t\in\mathbb{R}^{29}$ is the reference joint configuration and $S=\operatorname{diag}(s_1,\dots,s_{29})$ holds per-joint action scales.

\smallskip\noindent\textbf{Composite reward formulation.}
At each 50\,Hz control step ($\Delta t = 0.02$\,s), the per-step reward combines the 51 tracking, task, and regularization terms $\{(\phi_{i,t}, w_i)\}_{i=1}^{51}$ in Table~\ref{tab:app-heros-rewards}:
\begin{equation}
  r_t = \Delta t \sum_{i=1}^{51} w_i\,\phi_{i,t}, \qquad
  \mathcal{K}(e,\sigma) = \exp\!\left(-\frac{e}{\sigma^2}\right).
  \label{eq:app-heros-reward}
\end{equation}
Positive tracking terms map squared errors $e\ge 0$ into $(0,1]$ via the Gaussian kernel $\mathcal{K}(e,\sigma)$ (widening $\sigma$ by $1.5\times$ during box carrying where marked $^\dagger$), whereas negative weights $w_i<0$ scale non-negative hinge ($[x]_+=\max(x,0)$) or norm costs:
\begin{itemize}
  \item \textbf{Kinematics and frames:} Bars ($\bar{\cdot}$) denote reference quantities from $r$ and plain symbols denote executed robot quantities. Link world poses and velocities $(p_b, R_b, v_b, \omega_b)$ (pelvis when $b$ is omitted) are compared in the world frame, the 6-DoF pelvis frame $(p_b^{\mathrm{pel}}, R_b^{\mathrm{pel}})$ (Eq.~\eqref{eq:app-heros-ee}), or the heading-aligned anchor frame $(\tilde{p}_b, \tilde{R}_b)$, with geodesic rotation angle $\theta(R_1, R_2)=\|\log(R_1^\top R_2)\|_2$.
  \item \textbf{Joints, actions, and contacts:} Joint positions, velocities, accelerations, torques, and raw actions are $(q,\dot{q},\ddot{q},\tau,a_t)$, with second difference $\Delta^2 a_t = a_t - 2a_{t-1} + a_{t-2}$ and 95\% soft range bounds $[q_j^{\min}, q_j^{\max}]$. Net contact forces $F_b$ define foot contact $c_f = \mathbb{I}[\|F_f\|_2 > 1\,\text{N}]$ and reference/robot touchdown events $(\bar{\iota}_f, \iota_f)$; sums over $b$ or $j$ span the subset named by each term (\eg, 14 tracked links $\mathcal{B}$, end-effectors $e$, feet $f$, or $\mathcal{J}_{\cdot}$).
  \item \textbf{Task and posture gates:} Binary gates $g_{\mathrm{up}}$, $g_{\mathrm{obj}}$, $g_{\mathrm{carry}}$, $g_{\mathrm{hold}}$, $g_{\mathrm{st}}$, $g_{\mathrm{cr}}$, and $g_{\mathrm{kn}}\in\{0,1\}$ ($\bar{g}_{\mathrm{kn}}=1-g_{\mathrm{kn}}$) activate specialized terms only on matching postures or terrains—evaluating rigid-box surface distance $d_{\mathrm{box}}$ and point velocity $v_{\mathrm{box}}$ during carrying, floor-proximity weights $(\pi_e, \pi_e')$ and EE-normal error $\theta_{n,e}$ during crawling, and positive leg/ankle power $(P_f^{\mathrm{ka}}, P_f^{\mathrm{ank}})$ on support ($\mathcal{F}_{\mathrm{sup}}$) vs.\ trailing ($\mathcal{F}_{\mathrm{trl}}$) kneeling feet.
\end{itemize}

\smallskip\noindent\textbf{Asymmetric-critic PPO.}
\mbox{HERO-S} trains $(E_\theta, D_\theta)$ with asymmetric-critic PPO~\cite{schulman2017proximal} (adaptive KL schedule, AdamW), jointly with an auxiliary MSE loss (weight $0.01$) that reconstructs the 640-D body-kinematics slice of $\mathcal{R}_t$ from the quantized tokens $z_t$: the actor observes corrupted proprioception, EE residuals, and odometry-drifted base lookahead, while the critic observes uncorrupted state, object trajectories, and local terrain heights (Appendix~\ref{app:heros-dr}).

\smallskip\noindent\textbf{Training motion corpus and procedural generation.}
\mbox{HERO-S} is trained from scratch on a 46,037-clip, 130.0\,h whole-body corpus (Table~\ref{tab:app-heros-data}) combining 27,593 self-generated procedural motions (80.6\,h, 62.0\% of total duration) with 18,444 public mocap and video-reconstructed clips (49.4\,h, 38.0\%) from BONES-SEED~\cite{bones2026seed}, GRAIL~\cite{grail2026}, OMOMO~\cite{li2023omomo} (retargeted via OmniRetarget~\cite{OmniRetarget25}), and OmniContact~\cite{yu2026omnicontact}.
Following HERO~\cite{dong2026hero}, whole-body reaching and tabletop or floor pickup motions are synthesized via whole-body inverse kinematics across randomized workspace targets, object heights, and stance postures (including standing bends, deep squats, and bimanual pickups).
Stair ascents and descents (variable step counts and risers), chair sit-hold and sit-stand transitions (variable seat heights), and bimanual box lifting and carrying are synthesized via analytical foothold and contact-phase generators over randomized terrain and box geometries.

\begin{table}[t]
  \tablecaption{\textbf{\mbox{HERO-S} training motion corpus.}
    Composition of the 46,037-clip (130.0\,h) corpus combining procedural motions (62.0\% of duration) with retargeted mocap and video-reconstructed motions (38.0\%).}{tab:app-heros-data}
  \centering
  \benchfont\scriptsize
  \setlength{\tabcolsep}{4pt}
  \renewcommand{\arraystretch}{1.10}
  \begin{tabularx}{\linewidth}{@{}l X r r@{}}
    \tabtop
    \tabhead{Source}
      & \tabhead{Motion Type}
      & \tabhead{Clips}
      & \tabhead{Hours (\%)} \\
    \tabmid
    Procedural (ours) & IK reach/pick~\cite{dong2026hero}, stairs, chair, box & 27,593 & 80.6 (62.0) \\
    BONES-SEED~\cite{bones2026seed} & Mocap & 15,802 & 39.5 (30.4) \\
    GRAIL~\cite{grail2026} & Synthetic-video reconstructions & 1,996 & 7.8 (6.0) \\
    OMOMO~\cite{li2023omomo,OmniRetarget25} & Human--object mocap & 330 & 0.6 (0.5) \\
    OmniContact~\cite{yu2026omnicontact} & Human--object mocap & 316 & 1.5 (1.2) \\
    \tabmid
    \oursrow
    \textbf{Total} & \textbf{5 sources (procedural + public)} & \textbf{46,037} & \textbf{130.0 (100)} \\
    \tabbottom
  \end{tabularx}
  \captionbelowtable
  \vspace{-4pt}
\end{table}

\begin{table*}[t]
  \tablecaption{\textbf{Mathematical specification of all 51 reward terms for final \mbox{HERO-S} training.}
    Step reward $r_t = \Delta t\sum_{i=1}^{51} w_i\,\phi_{i,t}$ with kernel $\mathcal{K}(e,\sigma)=\exp(-e/\sigma^2)$ (Appendix~\ref{app:heros-arch}, Eq.~\eqref{eq:app-heros-reward}).
    Scales $\sigma$ use SI units ($\mathrm{m}$, $\mathrm{rad}$, $\mathrm{m/s}$, $\mathrm{rad/s}$); $^\dagger$ widens $\sigma$ by $1.5\times$ during box carrying.
    In foot/stair/crawl terms, $\Delta p_f = p_f - \bar{p}_f$ is sole error, $\vartheta_f=|\text{roll}_f|{+}|\text{pitch}_f|$ is sole tilt ($\bar{c}_f^{\mathrm{flat}}=\mathbb{I}[\bar{c}_f\land\bar{\vartheta}_f{<}3^\circ]$, $\alpha_{\mathrm{st}}{=}1$ on stairs, $0.2$ on flat ground), $\mathbb{I}[\mathrm{tread}_f]$ checks all three sole markers on one tread ($\ge 2$\,cm from edges, $\le 3$\,cm in $z$), $c_{\mathrm{clr},f}$ is min.\ swing-foot ($\mathcal{F}_{\mathrm{sw}}$) clearance above padded treads, and $\pi_e=\mathcal{K}([h_e{-}0.02]_+^2,0.03)$, $\pi_e'=\mathcal{K}([h_e{-}0.015]_+^2,0.01)$ are EE floor kernels ($h_e, h_f$: EE/foot clearance; $\mathcal{F}_{\mathrm{trl}}^\ast$: trailing feet).}{tab:app-heros-rewards}
  \centering
  \benchfont\scriptsize
  \setlength{\tabcolsep}{1.5pt}
  \renewcommand{\arraystretch}{1.0}
  \newcommand{\rstrut}{\rule[-3.4pt]{0pt}{10.2pt}}
  \newcommand{\tabmidL}{\specialrule{0.4pt}{2.35pt}{2.35pt}}
  \newcommand{\tabmidR}{\specialrule{0.4pt}{1.5pt}{1.5pt}}
  \newcommand{\benchhead}[1]{\tabhead{#1}}
  \newcommand{\benchgroup}[1]{\multicolumn{3}{@{}l@{}}{\rstrut\tabgroup{#1}}}
  \begin{minipage}[t]{0.490\linewidth}
  \begin{tabular*}{\linewidth}[t]{@{\extracolsep{\fill}}l l r@{}}
    \tabtop
    \rstrut\benchhead{Reward Term} & \benchhead{Expression $\phi_i$} & \benchhead{$w_i$} \\
    \tabmid
    \benchgroup{Global Tracking (World Frame)} \\
    \rstrut Pelvis position & $\mathcal{K}\bigl(\|p - \bar{p}\|_2^2,\,0.2\bigr)$ & $1.5$ \\
    \rstrut Pelvis orientation & $\mathcal{K}\bigl(\theta(R, \bar{R})^2,\,0.3\bigr)$ & $1.0$ \\
    \rstrut EE positions & $\mathcal{K}\bigl(\tfrac{1}{2}\!\sum_{e}\|p_e - \bar{p}_e\|_2^2,\,0.15^\dagger\bigr)$ & $3.0$ \\
    \rstrut Link linear velocities & $\mathcal{K}\bigl(\tfrac{1}{|\mathcal{B}|}\!\sum_{b\in\mathcal{B}}\|v_b - \bar{v}_b\|_2^2,\,1.0\bigr)$ & $1.0$ \\
    \rstrut Link angular velocities & $\mathcal{K}\bigl(\tfrac{1}{|\mathcal{B}|}\!\sum_{b\in\mathcal{B}}\|\omega_b - \bar{\omega}_b\|_2^2,\,3.14\bigr)$ & $1.0$ \\
    \tabmidL
    \benchgroup{Local Tracking (Pelvis \& Heading Frame)} \\
    \rstrut Link pos.\ (heading) & $\mathcal{K}\bigl(\tfrac{1}{|\mathcal{B}|}\!\sum_{b\in\mathcal{B}}\|\tilde{p}_b - \bar{\tilde{p}}_b\|_2^2,\,0.3\bigr)$ & $1.0$ \\
    \rstrut Link ori.\ (heading) & $\mathcal{K}\bigl(\tfrac{1}{|\mathcal{B}|}\!\sum_{b\in\mathcal{B}}\theta(\tilde{R}_b, \bar{\tilde{R}}_b)^2,\,0.4\bigr)$ & $1.0$ \\
    \rstrut Head \& wrist keypoints & $\mathcal{K}\bigl(\tfrac{1}{|\mathcal{K}|}\!\sum_{k\in\mathcal{K}}\|p_k^{\mathrm{pel}} - \bar{p}_k^{\mathrm{pel}}\|_2^2,\,0.1^\dagger\bigr)$ & $2.0$ \\
    \rstrut Head 6D pose & $\mathcal{K}(\|p_{\mathrm{hd}}^{\mathrm{pel}}{-}\bar{p}_{\mathrm{hd}}^{\mathrm{pel}}\|_2^2,0.1)\,\mathcal{K}(\theta_{\mathrm{hd}}^{\mathrm{pel}\,2},0.2)$ & $0.5$ \\
    \rstrut EE ori.\ (pelvis, $\Delta\mathcal{E}$) & $\mathcal{K}\bigl(\tfrac{1}{2}\!\sum_{e}\theta(R_e^{\mathrm{pel}}, \bar{R}_e^{\mathrm{pel}})^2,\,0.2^\dagger\bigr)$ & $0.6$ \\
    \rstrut EE ori.\ (heading) & $\tfrac{1}{2}\!\sum_{e}\mathcal{K}\bigl(\theta(\tilde{R}_e, \bar{\tilde{R}}_e)^2,\,0.7^\dagger\bigr)$ & $1.0$ \\
    \tabmidL
    \benchgroup{Action, Joint \& Contact Regularization} \\
    \rstrut Action rate & $\|a_t - a_{t-1}\|_2^2$ & $-0.1$ \\
    \rstrut Action accel.\ (all) & $\|\Delta^2 a_t\|_2^2$ & $-0.01$ \\
    \rstrut Action accel.\ (arms) & $\sum_{j\in\mathcal{J}_{\mathrm{arm}}}(\Delta^2 a_{j,t})^2$ & $-0.05$ \\
    \rstrut Waist action rate & $\sum_{j\in\mathcal{J}_{\mathrm{wry}}}(a_{j,t} - a_{j,t-1})^2$ & $-0.1$ \\
    \rstrut Waist roll/yaw velocity & $\sum_{j\in\mathcal{J}_{\mathrm{wry}}}\dot{q}_j^2$ & $-0.01$ \\
    \rstrut Waist-roll deadband & $[|q_{\mathrm{wr}} - \bar{q}_{\mathrm{wr}}| - 0.05]_+^2$ & $-1.0$ \\
    \rstrut Upper-body velocity & $\sum_{j\in\mathcal{J}_{\mathrm{up}}}\dot{q}_j^2$ & $-10^{-3}$ \\
    \rstrut Upper-body accel. & $\sum_{j\in\mathcal{J}_{\mathrm{up}}}\ddot{q}_j^2$ & $-2.5{\times}10^{-7}$ \\
    \rstrut Ankle joint accel. & $g_{\mathrm{up}}\!\sum_{j\in\mathcal{J}_{\mathrm{ank}}}\ddot{q}_j^2$ & $-2.5{\times}10^{-6}$ \\
    \rstrut Upper-body torque & $\sum_{j\in\mathcal{J}_{\mathrm{up}}}\tau_j^2$ & $-10^{-5}$ \\
    \rstrut Mechanical power & $g_{\mathrm{up}}\!\sum_{j=1}^{29}|\tau_j\dot{q}_j|$ & $-10^{-4}$ \\
    \rstrut Soft joint-range limit & $\sum_{j=1}^{29}([q_j^{\min}{-}q_j]_+ + [q_j{-}q_j^{\max}]_+)$ & $-10.0$ \\
    \rstrut Wrist \& torso spin & $\sum_{b\in\mathcal{B}_{\mathrm{ws}}}[\|\omega_b\|_2 - 1.5]_+^2$ & $-0.005$ \\
    \rstrut Foot slip in contact & $g_{\mathrm{up}}\!\sum_{f} c_f\,\|v_{f,xy}\|_2^2$ & $-0.05$ \\
    \rstrut Undesired body contact & $\sum_{b\in\mathcal{B}_{\mathrm{nc}}}\mathbb{I}[\|F_b\|_2 > 1]$ & $-0.1$ \\
    \tabbottom
  \end{tabular*}
  \end{minipage}\hfill
  \begin{minipage}[t]{0.490\linewidth}
  \begin{tabular*}{\linewidth}[t]{@{\extracolsep{\fill}}l l r@{}}
    \tabtop
    \rstrut\benchhead{Reward Term} & \benchhead{Expression $\phi_i$} & \benchhead{$w_i$} \\
    \tabmid
    \benchgroup{Object Manipulation \& Carrying} \\
    \rstrut Object position & $g_{\mathrm{obj}}\,\mathcal{K}\bigl(\|p_{\mathrm{obj}} - \bar{p}_{\mathrm{obj}}\|_2^2,\,0.3\bigr)$ & $1.0$ \\
    \rstrut Object orientation & $g_{\mathrm{obj}}\,\mathcal{K}\bigl(\theta(R_{\mathrm{obj}}, \bar{R}_{\mathrm{obj}})^2,\,0.4\bigr)$ & $0.5$ \\
    \rstrut Object carry height & $g_{\mathrm{carry}}\,\mathcal{K}\bigl((z_{\mathrm{obj}} - \bar{z}_{\mathrm{obj}})^2,\,0.1\bigr)$ & $0.5$ \\
    \rstrut Box EE proximity & $g_{\mathrm{carry}}\,\mathcal{K}\bigl(\sum_{e} d_{\mathrm{box}}(p_e)^2,\,0.05\bigr)$ & $0.3$ \\
    \rstrut Box EE no-slip & $g_{\mathrm{carry}}\,\mathcal{K}\bigl(\tfrac{1}{2}\!\sum_{e}\|v_e - v_{\mathrm{box}}(p_e)\|_2^2,\,0.3\bigr)$ & $0.3$ \\
    \tabmidR
    \benchgroup{Footstep, Stance \& Stair Locomotion} \\
    \rstrut Static-ref.\ foothold & $g_{\mathrm{hold}}\,\mathcal{K}\bigl(\tfrac{1}{6}\!\sum_{f,m}\|p_{f,m}{-}p_{f,m}^{\mathrm{cap}}\|_2^2,\,0.03\bigr)$ & $0.5$ \\
    \rstrut Static pelvis hold & $\mathbb{I}[\|\bar{v}\|_2 < 0.05]\,\|v\|_2$ & $-1.0$ \\
    \rstrut Footstep touchdown & $\bar{g}_{\mathrm{kn}}\!\sum_{f}\bar{\iota}_f\,\mathcal{K}(\|\Delta p_{f,xy}\|_2^2,0.05)\mathcal{K}(\Delta z_f^2,0.03)$ & $1.0$ \\
    \rstrut Foot contact match & $\bar{g}_{\mathrm{kn}}\,\tfrac{1}{2}\!\sum_{f}\mathbb{I}[c_f = \bar{c}_f]$ & $0.5$ \\
    \rstrut Stance-foot sole tilt & $\alpha_{\mathrm{st}}\!\sum_{f}\bar{c}_f^{\mathrm{flat}}\,[\vartheta_f - 3^\circ]_+$ & $-0.5$ \\
    \rstrut Stair tread foothold & $g_{\mathrm{st}}\!\sum_{f}\bar{\iota}_f\,\mathbb{I}[\mathrm{tread}_f]$ & $0.5$ \\
    \rstrut Stair edge clearance & $g_{\mathrm{st}}\!\sum_{f\in\mathcal{F}_{\mathrm{sw}}}[0.05 - c_{\mathrm{clr},f}]_+ / 0.05$ & $-0.5$ \\
    \rstrut Stair landing speed & $g_{\mathrm{st}}\!\sum_{f}\iota_f\,[v_f^{\downarrow} - 0.3]_+^2$ & $-0.5$ \\
    \rstrut Stair vertical impact & $g_{\mathrm{st}}\!\sum_{f}[F_f^z / (mg) - 1.2]_+$ & $-0.2$ \\
    \rstrut Stair body contact & $g_{\mathrm{st}}\!\sum_{b\in\mathcal{B}_{\mathrm{nc}}}\mathbb{I}[\|F_b\|_2 > 1]$ & $-0.4$ \\
    \tabmidR
    \benchgroup{Crawling \& Hand-Support Contact} \\
    \rstrut Crawl knee/ankle & $g_{\mathrm{cr}}\,\mathcal{K}\bigl(\tfrac{1}{|\mathcal{J}_{\mathrm{ka}}|}\!\sum_{j\in\mathcal{J}_{\mathrm{ka}}}(q_j - \bar{q}_j)^2,\,0.2\bigr)$ & $0.5$ \\
    \rstrut Crawl foot heights & $g_{\mathrm{cr}}\,\mathcal{K}\bigl(\tfrac{1}{2}\!\sum_{f}(h_f - \bar{h}_f)^2,\,0.05\bigr)$ & $0.5$ \\
    \rstrut Support EE align & $\tfrac{1}{4}\!\sum_{e} g_e^{\mathrm{sup}}\pi_e\!\bigl[\cos^2\tfrac{\theta_{n,e}}{2}{+}\mathcal{K}([\theta_{n,e}{-}10^\circ]_+^2,0.35)\bigr]$ & $2.0$ \\
    \rstrut Crawl hand phase & $\tfrac{1}{|\mathcal{E}_{\mathrm{act}}|}\!\sum_{e\in\mathcal{E}_{\mathrm{act}}}\bigl(1 - |\pi_e' - g_e^{\mathrm{sup}}|\bigr)$ & $1.0$ \\
    \rstrut Crawl planted slip & $g_{\mathrm{cr}}\!\sum_{e} g_e^{\mathrm{sup}}\pi_e'\,\min(\|v_{e,xy}\|_2,\,0.5)$ & $-0.5$ \\
    \tabmidR
    \benchgroup{Kneeling Foot-Role Constraints} \\
    \rstrut Support-foot slip & $g_{\mathrm{kn}}\!\sum_{f\in\mathcal{F}_{\mathrm{sup}}}\mathbb{I}[\|F_f\|_2{>}5][\|v_{f,xy}\|_2{-}0.05]_+^2$ & $-1.0$ \\
    \rstrut Support-leg power & $g_{\mathrm{kn}}\!\sum_{f\in\mathcal{F}_{\mathrm{sup}}}[P_f^{\mathrm{ka}} - 10]_+$ & $-0.002$ \\
    \rstrut Trailing-foot load & $g_{\mathrm{kn}}\!\sum_{f\in\mathcal{F}_{\mathrm{trl}}^\ast}\min\bigl(([F_f^z{-}25]_+/0.1mg)^2,4\bigr)$ & $-0.25$ \\
    \rstrut Trailing planar GRF & $g_{\mathrm{kn}}\!\sum_{f\in\mathcal{F}_{\mathrm{trl}}}\min\bigl(([\|F_{f,xy}\|_2{-}5]_+/0.1mg)^2,4\bigr)$ & $-0.25$ \\
    \rstrut Trailing-ankle power & $g_{\mathrm{kn}}\!\sum_{f\in\mathcal{F}_{\mathrm{trl}}} P_f^{\mathrm{ank}}$ & $-0.002$ \\
    \tabbottom
  \end{tabular*}
  \end{minipage}
  \captionbelowtable
  \vspace{-5pt}
\end{table*}

\subsection{Domain Randomization, Curriculum, and Compute}
\label{app:heros-dr}

\begin{table*}[t]
  \tablecaption{\textbf{\mbox{HERO-S} domain randomization, multi-hand mixture, and sensor-noise parameters.}
    Following HERO~\cite{dong2026hero} for end-effector mass randomization, all physical, hand, object, terrain, and sensor perturbations are applied simultaneously during training so one frozen \mbox{HERO-S} policy transfers across hand hardware (Dex3, rubber-paddle, bare-wrist), payloads, rough terrains, and onboard SuperOdometry.}{tab:app-heros-dr}
  \centering
  \benchfont\scriptsize
  \setlength{\tabcolsep}{4pt}
  \renewcommand{\arraystretch}{1.04}
  \begin{tabularx}{\linewidth}{@{}l l X@{}}
    \tabtop
    \tabhead{Randomization Term} & \tabhead{Range / Distribution} & \tabhead{Scope and Coupling Details} \\
    \tabmid
    \multicolumn{3}{@{}l@{}}{\tabgroup{Multi-Hand Configuration \& End-Effector Mass (Per-Episode Reset)}} \\
    Dex3 dexterous hands (50\%) & $0.70$\,kg nom., mass/inertia $\times[0.7,1.5]$ & Payload $\le 1.5$\,kg ($p{=}0.5$), CoM jitter $\pm 2$\,cm ($x,y,z$); dexterous grasp clips \\
    Rubber-paddle hands (25\%) & $0.17$\,kg nom., mass/inertia $\times[0.7,1.5]$ & Payload $\le 1.0$\,kg ($p{=}0.3$), wrist CoM shift $2$--$4$\,cm; floor-contact/crawl clips \\
    Bare wrist / handless (25\%) & $0.02$\,kg nom., inertia $\times[0.7,1.5]$ & Payload $\le 0.5$\,kg ($p{=}0.2$), CoM at wrist origin; floor-contact/crawl clips \\
    Startup palm \& forearm mass & Palm $\times[0.5,3.0]{+}[0,1.5]$\,kg; forearm $\times[0.9,1.1]$ & Applied across left/right palms, elbows, and wrist roll/pitch links (min.\ palm mass $0.01$\,kg) \\
    \tabmid
    \multicolumn{3}{@{}l@{}}{\tabgroup{Whole-Body Dynamics, Actuators \& Delays}} \\
    Body link mass \& base CoM & Link mass $\times[0.8,2.5]$; CoM $\pm(2.5,5,5)$\,cm & Randomized at startup across body links and pelvis CoM $(x,y,z)$ \\
    PD gains \& encoder bias & $k_p, k_d \times[0.85,1.15]$; joint bias $\pm 0.01$\,rad & Global 29-DoF actuator gain scaling and per-joint encoder zero-offset perturbation \\
    Waist \& wrist actuator DR & Waist $k_p,k_d\times[0.7,1.3]$, Coulomb $\le 1.0$\,N$\cdot$m & 10\,Hz waist-roll filter, $0$--$2$ waist latency substeps; wrist pitch/yaw torque cap $[8,10]$\,N$\cdot$m \\
    Control \& command latency & $0$--$20$\,ms action + $0$--$15$\,ms substep delay & Control delay $[0,1]$ step (50\,Hz), $0$--$3$ physics substeps (200\,Hz), command delay $\le 20$\,ms \\
    \tabmid
    \multicolumn{3}{@{}l@{}}{\tabgroup{Contact, Terrain, Carried Objects \& External Perturbations}} \\
    Robot contact material & $\mu_s\in[0.3,1.6]$, $\mu_d\in[0.3,1.2]$, $e\in[0,0.5]$ & Per-environment rigid-body static/dynamic friction and restitution \\
    External velocity pushes & Every $4$--$6$\,s; $\le(0.5,0.5,0.2)$\,m/s & Plus angular impulses $\le(0.52,0.52,0.78)$\,rad/s (roll, pitch, yaw) \\
    Initial-pose perturbation & $q\pm 0.1$\,rad; root $\pm(5,5,1)$\,cm, $\pm(0.1,0.1,0.2)$\,rad & Applied at episode reset alongside initial base linear/angular velocity jitter \\
    Carried-box geometry \& mass & 22 box shapes ($20$--$75$\,cm); mass $0.1$--$4.0$\,kg & Piecewise mass mix (45\% $0.5$--$1.5$, 30\% $1.5$--$2.5$, 10\% $0.1$--$0.5$, 10\% $2.5$--$3.5$, 5\% $3.5$--$4.0$\,kg); inertia $\times[0.8,1.2]$; $\mu\in[0.7,1.2]$ \\
    Terrain \& scene props & 50\% flat, 30\% rough, 10\% obst., 10\% slope & Slopes $\le 10^\circ$, amp.\ $1$--$5$\,cm; stair/chair prop jitter $\pm 1.5$\,cm XY, $\pm 1.0^\circ$ yaw \\
    \tabmid
    \multicolumn{3}{@{}l@{}}{\tabgroup{Observation \& Odometry Sensor Noise (Actor Only; Critic Uncorrupted)}} \\
    Proprioception \& reference & $\omega\pm 0.2$\,rad/s, $q\pm 0.01$\,rad, $\dot{q}\pm 0.5$\,rad/s & Gravity $\pm 0.05$; future reference joint/orientation noise $\pm 0.05$ \\
    EE \& object residuals & Position $\pm 2$\,cm; 6D orientation $\pm 0.1$ & Uniform half-width noise on pelvis-frame $\dEE$ and carried-object state \\
    Simulated SuperOdom.\ ($\dBase$) & Bias $\sigma{=}(2,2,1)$\,cm, $1^\circ$ yaw, $0.5^\circ$ r/p & Enabled by default: Wiener walk $(5,5,2)$\,mm$/\sqrt{\text{s}}$, $0.2^\circ/\sqrt{\text{s}}$ yaw, $0$--$20$\,ms ref.\ delay \\
    \tabbottom
  \end{tabularx}
  \captionbelowtable
  \vspace{-6pt}
\end{table*}

\noindent\textbf{Multi-hand configuration mix and end-effector mass randomization.}
Real-world deployment and downstream benchmarks use distinct end-effector hardware—7-DoF Dex3 dexterous hands for manipulation versus lightweight rubber-paddle hands for floor crawling and box carrying—as well as varying grasped payloads.
To enable a single frozen \mbox{HERO-S} checkpoint to transfer seamlessly across hand hardware and object loads without retraining, following HERO~\cite{dong2026hero} every episode reset samples one of three end-effector configurations (Table~\ref{tab:app-heros-dr}): \textbf{50\% Dex3 hands} ($0.70$\,kg nominal palm mass, mass and inertia scaled by $[0.7,1.5]$, extra payload up to $1.5$\,kg with $p{=}0.5$, $\pm 2$\,cm CoM jitter), \textbf{25\% rubber-paddle hands} ($0.17$\,kg nominal, $[0.7,1.5]$ scaling, payload up to $1.0$\,kg with $p{=}0.3$, $2$--$4$\,cm wrist CoM shift), and \textbf{25\% bare-wrist / handless} ($0.02$\,kg nominal, payload up to $0.5$\,kg with $p{=}0.2$, CoM at wrist origin), paired with clip-eligibility rules that assign dexterous grasping clips to Dex3 and hands-and-knees floor-contact clips to rubber-paddle or bare-wrist configurations, plus startup forearm mass scaling ($[0.9,1.1]$).

\smallskip\noindent\textbf{Whole-body physics, actuator, terrain, and sensor randomization.}
Beyond end-effectors, Table~\ref{tab:app-heros-dr} summarizes the full physical and sensory randomization suite applied during training: body-link mass and pelvis CoM offsets, global PD gain scaling ($[0.85,1.15]$) with wider waist roll/pitch actuator DR ($[0.7,1.3]$, Coulomb friction $\le 1.0$\,N$\cdot$m, 10\,Hz waist-roll filtering) and wrist torque caps ($[8,10]$\,N$\cdot$m), multi-stage control/physics/command latencies (up to 20\,ms), contact friction/restitution, periodic velocity pushes every $4$--$6$\,s, initial-pose noise, 22 carried-box geometries with piecewise mass randomization ($0.1$--$4.0$\,kg), multi-class terrain (50\% flat, 30\% rough, 10\% low obstacles, 10\% slopes) with stair/chair prop jitter, and proprioception/EE-residual noise.

\smallskip\noindent\textbf{Simulated SuperOdometry noise model.}
Crucially, \mbox{HERO-S} trains by default with simulated SuperOdometry noise enabled on every actor rollout rather than clean ground-truth pelvis pose (while the asymmetric critic observes the uncorrupted root).
Specifically, the pelvis pose $(\hat{p}_t, \hat{R}_t)$ feeding the actor's base-lookahead residual $\dBase$ is perturbed by a per-episode Gaussian static bias (redrawn at every reset: $\sigma_{xy}{=}2$\,cm, $\sigma_z{=}1$\,cm, world-frame yaw $\sigma_{\psi}{=}1.0^\circ$, body-frame roll/pitch $\sigma_{\mathrm{rp}}{=}0.5^\circ$), a continuous 50\,Hz Wiener random walk integrated each step by $\mathcal{N}(0,w^2\Delta t)$ ($w_{xy}{=}5$\,mm$/\sqrt{\text{s}}$, $w_z{=}2$\,mm$/\sqrt{\text{s}}$, $w_{\psi}{=}0.2^\circ/\sqrt{\text{s}}$; zeroed at reset, with bias only on roll/pitch), and a per-episode reference/command read delay of $0$--$1$ step ($\le 20$\,ms).
For sim-to-real odometry evaluation in Table~\ref{tab:app-heros55k} (Appendix~\ref{app:heros55k}) and Appendix~\ref{app:public-bench}, we further test the frozen policy under a structured LiDAR--inertial SuperOdometry error simulator: 10\,Hz LiDAR corrections with 30\,ms processing latency and 20\,ms output delay, initial bias ($\sigma_{xy}{=}1$\,cm, $\sigma_z{=}0.5$\,cm), distance-proportional planar drift ($0.3\%$ of planar travel), yaw/height Wiener walks ($0.05^\circ/\sqrt{\text{s}}$, $2$\,mm$/\sqrt{\text{s}}$), and inter-scan IMU propagation with per-correction velocity error ($\sigma_v{=}0.02$\,m/s) plus yaw gyro bias ($0.01^\circ/\text{s}$) and white noise ($0.05^\circ/\text{s}$; IMU-true roll/pitch).

\smallskip\noindent\textbf{Three-stage curriculum and training compute.}
Rather than exposing the policy to the hardest contact-rich tasks from iteration zero, \mbox{HERO-S} is trained from scratch through a progressive \textbf{three-stage curriculum}:
\begin{enumerate}\setlength{\itemsep}{0.5pt}
  \item \textbf{Stage~1 (Foundational whole-body tracking):} Establishes stable balance, reference-token encoding, and global base anchoring across broad locomotion and whole-body motions using adaptive per-clip failure-weighted sampling (30\% uniform mix) and a gradual penalty-scale ramp.
  \item \textbf{Stage~2 (Terrain, contact, and multi-hand expansion):} Introduces rough terrain, stair/chair/floor contacts, multi-hand mass and CoM randomization (50\% Dex3, 25\% rubber, 25\% bare wrist), and full actuator/odometry noise.
  \item \textbf{Stage~3 (Loco-manipulation upsampling and fine-tuning):} Substantially increases the sampling share of challenging loco-manipulation motions—deep-squat reaching and grasping, bimanual box carrying across randomized box geometries and loads, low-posture crawling/kneeling, and stair/chair transitions—enforcing per-source failure floors and tightened waist/wrist actuator randomization to produce the final frozen \mbox{HERO-S} policy.
\end{enumerate}
Notably, all three training stages run end-to-end on only \textbf{4 NVIDIA L40S GPUs} in approximately \textbf{two weeks}.

\subsection{Mathematical Formulation of Spatial Residual Feedback}
\label{app:heros-residuals}

\noindent\textbf{6D rotation encoding.}
Following the pose notation of Appendix~\ref{app:heros-arch}—with executed pelvis pose $(p_t, R_t)\in\mathbb{R}^3\times SO(3)$ (from SuperOdometry), reference pelvis pose $(\bar{p}_t, \bar{R}_t)$, and world-frame end-effector poses $(p_{e,t}, R_{e,t})$ for $e\in\{L,R\}$—let $\phi_{6\mathrm{D}}^{\mathrm{row}}(R),\phi_{6\mathrm{D}}^{\mathrm{col}}(R)\in\mathbb{R}^6$ flatten the first two columns $R_{:,1:2}\in\mathbb{R}^{3\times 2}$ of any $R\in SO(3)$ row-major and column-major.

\smallskip\noindent\textbf{1) Pelvis-frame end-effector residuals ($\dEE$).}
Expressing each hand $e\in\{L,R\}$ in its respective pelvis frame decouples upper-body tracking error from global root drift:
\begin{equation}
  \begin{aligned}
    p_{e,t}^{\mathrm{pel}} &= R_t^\top(p_{e,t}-p_t), &
    R_{e,t}^{\mathrm{pel}} &= R_t^\top R_{e,t}, \\
    \delta p_{e,t} &= p_{e,t}^{\mathrm{pel}} - \bar{p}_{e,t}^{\mathrm{pel}}, &
    \delta r_{e,t} &= \phi_{6\mathrm{D}}^{\mathrm{row}}\bigl((R_{e,t}^{\mathrm{pel}})^\top \bar{R}_{e,t}^{\mathrm{pel}}\bigr),
  \end{aligned}
  \label{eq:app-heros-ee}
\end{equation}
where $\delta p_{e,t}\in\mathbb{R}^3$, $\delta r_{e,t}\in\mathbb{R}^6$, $\bar{p}_{e,t}^{\mathrm{pel}} = \bar{R}_t^\top(\bar{p}_{e,t}-\bar{p}_t)$, and $\bar{R}_{e,t}^{\mathrm{pel}} = \bar{R}_t^\top\bar{R}_{e,t}$.
Stacking both hands gives the instantaneous residual $\dEE[t]=[\delta p_{L,t};\,\delta p_{R,t};\,\delta r_{L,t};\,\delta r_{R,t}]\in\mathbb{R}^{18}$, paired with a 5-step history $\dEE[t-4:t]\in\mathbb{R}^{90}$ (zero-padded at reset).

\looseness=-1 \smallskip\noindent\textbf{2) World-frame base lookahead residuals ($\dBase$).}
Because $\dEE[t]$ vanishes whenever the pelvis and hands drift rigidly together, \mbox{HERO-S} anchors global tracking against five future reference offsets $f\in\mathcal{F}=\{0,5,10,15,20\}$ (a 0.4\,s lookahead, clamped at trajectory end).
Let $\psi_t$ be the yaw angle of $R_t$, $R_z(\psi_t)\in SO(3)$ the pure-yaw heading frame, and $\Delta\psi_{t,f}=\bar{\psi}_{t+f}-\psi_t$ the lookahead yaw error.
Transforming world translation error into the current heading frame via $\Delta p_{t,f} = R_z(\psi_t)^\top(\bar{p}_{t+f}-p_t)$ and forming relative 3D rotation $\Delta R_{t,f} = R_t^\top\bar{R}_{t+f}$, each offset $f\in\mathcal{F}$ contributes an 11-D residual tuple:
\begin{equation}
  \begin{aligned}
    \delta z_{t,f} &= \bar{p}_{t+f}^{z} - p_t^{z}\in\mathbb{R}, \quad
    \delta v_{t,f} = \phi_{6\mathrm{D}}^{\mathrm{col}}(\Delta R_{t,f})\in\mathbb{R}^6, \\
    \delta u_{t,f} &= \bigl[(\Delta p_{t,f})_{xy};\,\sin\Delta\psi_{t,f};\,\cos\Delta\psi_{t,f}\bigr]\in\mathbb{R}^4.
  \end{aligned}
  \label{eq:app-heros-base}
\end{equation}
Concatenating $(\delta z_{t,f}, \delta u_{t,f}, \delta v_{t,f})$ across all $|\mathcal{F}|=5$ offsets yields $\dBase[t]\in\mathbb{R}^{55}$ ($5\times 11 = 55$).

\subsection{Controlled Residual-Observation Ablation}
\label{app:obs-ablation}

\begin{table}[t]
  \tablecaption{\textbf{Controlled ablation of \mbox{HERO-S} spatial residual observations.}
    All four controlled variants branch from one shared 21.5K-iteration checkpoint and fine-tune for 20K PPO iterations (to 41.5K); bold marks the strongest controlled variant, and the bottom row reports the final \mbox{HERO-S} (v1.0) checkpoint as an upper reference.
    Metrics over 10\,s noisy-SuperOdometry rollouts: \emph{WB No-Fail} / \emph{Low Post.} = survival rate without fall or divergence; \emph{World KP} / \emph{MPJPE-L} = world vs.\ heading-aligned pelvis-local 14-link mean position error ($\Delta\mathcal{B}$: 0.4\,s base lookahead; $\Delta\mathcal{E}$: 5-step EE history).}{tab:app-tracker-obs}
  \centering
  \benchfont\scriptsize
  \definecolor{HeadGray}{HTML}{4B5563}
  \setlength{\tabcolsep}{4.5pt}
  \renewcommand{\arraystretch}{1.10}
  \newcommand{\benchhead}[1]{\tabhead{#1}}
  \newcommand{\subhead}[2]{\begin{tabular}[c]{@{}c@{}}\benchhead{#1}\\[-1pt]\benchhead{#2}\end{tabular}}
  \begin{tabularx}{\linewidth}{@{}X c c c c@{}}
    \tabtop
    \benchhead{Residual Inputs}
      & \subhead{WB No-Fail}{($/5{,}343$) $\uparrow$}
      & \subhead{World KP}{(cm) $\downarrow$}
      & \subhead{MPJPE-L}{(mm) $\downarrow$}
      & \subhead{Low Post.}{($/502$) $\uparrow$} \\
    \tabmid
    EE only ($\Delta\mathcal{E}$)~\cite{dong2026hero} & 64.7\% & 19.64 & 50.5 & 24.5\% \\
    Neither ($\varnothing$) & 65.4\% & 19.57 & 49.7 & 26.1\% \\
    Base only ($\Delta\mathcal{B}$) & 71.2\% & 12.03 & 48.1 & \textbf{40.0\%} \\
    \textbf{Base + EE ($\Delta\mathcal{B},\Delta\mathcal{E}$)} & \textbf{71.4\%} & \textbf{11.24} & \textbf{45.0} & 39.6\% \\
    \tabmid
    \oursrow
    \textbf{\mbox{HERO-S}} (v1.0) & 77.1\% & 11.36 & 40.4 & 58.4\% \\
    \tabbottom
  \end{tabularx}
  \captionbelowtable
  \vspace{-4pt}
\end{table}

\noindent\textbf{Matched fine-tuning protocol.}
To isolate the causal contribution of $\dBase$ and $\dEE$ under identical compute and initialization (Table~\ref{tab:app-tracker-obs}), four controlled variants branch from one shared 21.5K-iteration checkpoint—zeroing the first-layer input weights of both residual channels so all four variants start from the exact same policy function—and fine-tune for 20K PPO iterations (to 41.5K) across 4,096 environments on 40,161 clips.
Omitted residual channels are zero-masked.
The bottom row reports the fully trained \mbox{HERO-S} (v1.0) checkpoint on the identical evaluation harness as an upper reference.
Evaluating 10\,s rollouts under noisy SuperOdometry across 5,343 whole-body clips (Dex3 hands) and 502 low-posture clips (rubber-paddle hands) establishes three findings:
\begin{enumerate}
  \item \textbf{Local EE feedback alone ($\dEE$) cannot arrest global drift:} Without $\dBase$, adding $\dEE$ leaves world keypoint error unchanged ($19.64$ vs.\ $19.57$\,cm) and slightly reduces survival ($64.7\%$ vs.\ $65.4\%$), as wrist corrections fight unanchored pelvis drift.
  \item \textbf{Base lookahead ($\dBase$) anchors global survival:} Supplying 0.4\,s lookahead $\dBase$ cuts world error by $38.5\%$ (to $12.03$\,cm) and raises survival to $71.2\%$ on whole-body motions and $40.0\%$ on deep crouch/squat/kneel clips.
  \item \textbf{Synergy of $\dBase + \dEE$:} Combining both channels achieves the highest whole-body survival ($71.4\%$), lowest world error ($11.24$\,cm), and lowest local MPJPE-L ($45.0$\,mm) among all controlled variants.
\end{enumerate}

\begin{figure*}[t]
  \centering
  \input{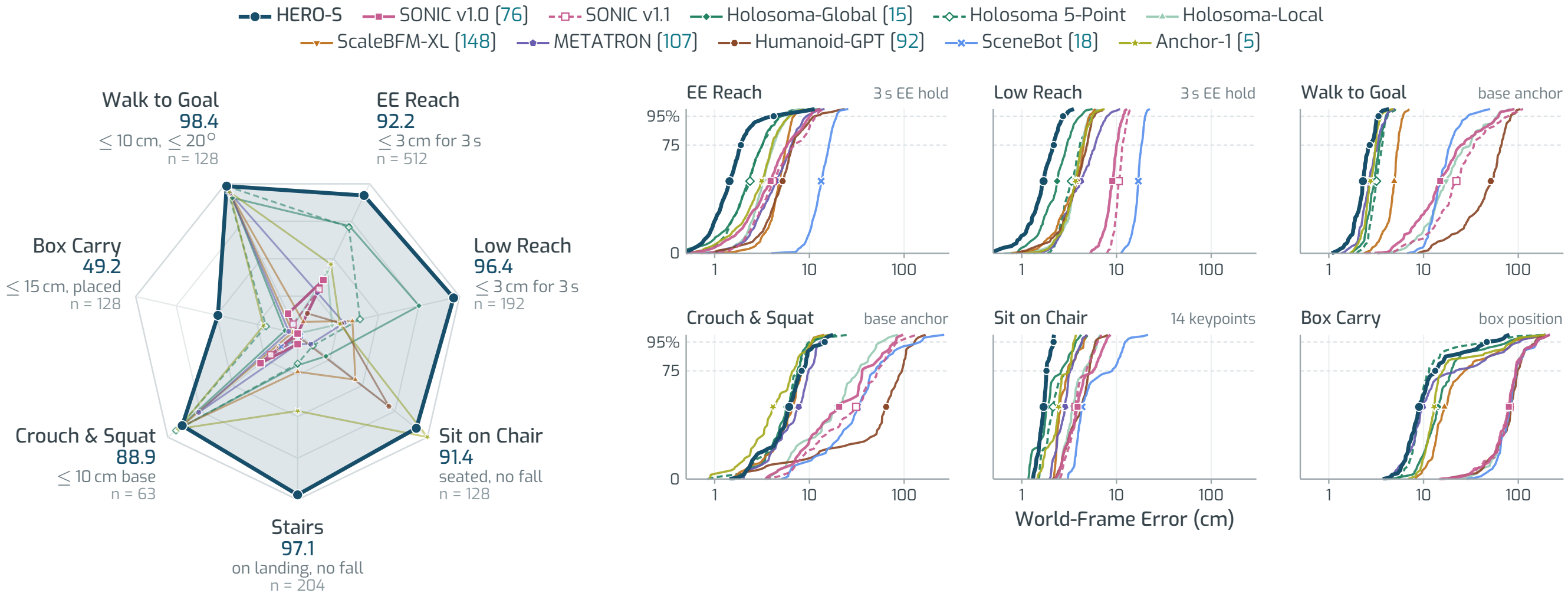}
  \vspace{-4pt}
  \caption{\textbf{Held-out whole-body tracking benchmark across \mbox{HERO-S} and every compared tracker} (full protocols and metrics in Appendix~\ref{app:heros55k}; HERO~\cite{dong2026hero} and GAC~\cite{seo2026precise}, compared on two suites each, are in Fig.~\ref{fig:tracker-all} and Table~\ref{tab:app-holosoma}).
    (a)~Task success across seven held-out suites under matched ground-truth root input (concentric rings: 25\% intervals; \mbox{HERO-S} in teal): \emph{EE Reach} and \emph{Low Reach} ($\le 0.40$\,m and floor targets) require $\le 3$\,cm mean world-frame EE error over the 3\,s post-reach hold window (\emph{3\,s EE hold}); \emph{Walk to Goal} requires terminal base error $<10$\,cm and $<20^\circ$; \emph{Stairs} (85 ascents, 119 descents) requires 1\,s dual-foot landing support without a fall; \emph{Sit on Chair} requires 5\,s seated support or 1\,s sit + 2\,s stand; \emph{Box Carry} requires $\le 15$\,cm box error for $\ge 80\%$ of carry and an upright, settled box at its target; and \emph{Crouch \& Squat} requires mean 3D base error $\le 10$\,cm.
    (b)~Empirical CDFs of continuous world-frame tracking errors across all episodes (markers: each tracker's median; dashed lines: 75th/95th percentiles, marked on \mbox{HERO-S}; Table~\ref{tab:app-holosoma}).}
  \label{fig:tracker}
  \vspace{-4pt}
\end{figure*}

\begin{table*}[t]
  \tablecaption{\textbf{Sim-to-real odometry/delay supplements, global-vs.-local median errors, and additional held-out pools complementing Fig.~\ref{fig:tracker}.}
    Top: \mbox{HERO-S} under estimated SuperOdometry alone and with 20\,ms action delay, plus median continuous tracking errors $p_{50}$ (\mbox{HERO-S} True Root / SONIC v1.0~\cite{luo2025sonic}; \emph{Active EE hold}: mean world EE error over the 3\,s hold window; \emph{Base anchor XY}: terminal planar pelvis error $[\text{IQR}]$; \emph{14-KP}: 14-link world/local error; \emph{3D base}: episode-mean 3D pelvis error), omitting primary True-Root success rates already plotted in Fig.~\ref{fig:tracker}(a).
    Bottom: additional floor-contact axes, full 1,298-clip EE pool, and low-reach sub-tiers (metric definitions in Appendix~\ref{app:heros55k}).}{tab:app-heros55k}
  \centering
  \benchfont\scriptsize
  \definecolor{HeadGray}{HTML}{4B5563}
  \definecolor{SubGroupBg}{HTML}{F8FAFC}
  \setlength{\tabcolsep}{4.5pt}
  \renewcommand{\arraystretch}{1.08}
  \newcommand{\benchhead}[1]{\tabhead{#1}}
  \newcommand{\subhead}[2]{\begin{tabular}[c]{@{}c@{}}\benchhead{#1}\\[-1pt]\benchhead{#2}\end{tabular}}
  \begin{tabularx}{\linewidth}{@{}l c c c X@{}}
    \tabtop
    \benchhead{Held-Out Suite (in Fig.~\ref{fig:tracker})} & \benchhead{$n$}
      & \subhead{HERO-S}{(SuperOdom.)} & \subhead{HERO-S}{(Odom.+20\,ms)}
      & \benchhead{Global vs.\ Local Median Error $p_{50}$ (HERO-S / SONIC~\cite{luo2025sonic})} \\
    \tabmid
    EE reach ($\le 3$\,cm for 3\,s) & 512 & 459 / 512 (89.6\%) & 458 / 512 (89.5\%)
      & Active EE hold (world): \textbf{1.43\,cm} / 3.89\,cm \\
    Low / floor EE reach ($\le 0.40$\,m) & 192 & 171 / 192 (89.1\%) & 170 / 192 (88.5\%)
      & Active EE hold (world): \textbf{1.70\,cm} / 9.03\,cm \\
    Walk to goal ($\le 20$\,cm, $20^\circ$ odom.) & 128 & 123 / 128 (96.1\%) & 120 / 128 (93.8\%)
      & Base anchor XY: \textbf{2.29\,cm} $[1.91,2.70]$ / 14.98\,cm $[9.30,24.78]$ ($\le 20$\,cm: \textbf{98.4\%} / 30.5\%) \\
    Sit on chair (hold \& stand) & 128 & 115 / 128 (89.8\%) & --
      & 14-KP world: \textbf{17.0\,mm} / 38.8\,mm (SONIC: 128/128 never seated) \\
    Low posture: crouch + squat (BONES-SEED, fail-free) & 63 & 60 / 63 (95.2\%) & 58 / 63 (92.1\%)
      & 3D base: \textbf{6.12} / 20.63\,cm; 14-KP world: \textbf{66.8} / 226.4\,mm \\
    \tabmid
    \multicolumn{5}{@{}l}{\tabgroup{Additional Floor-Contact Axes, Full EE Pool, and Low-Reach Sub-Tiers (Primary True Root: HERO-S vs.\ SONIC)}} \\
    Low posture: crawl (BONES-SEED) & 128 & 10 / 128 (7.8\%) & 10 / 128 (7.8\%)
      & Primary: 10/128 (7.8\%) vs.\ \textbf{85/128 (66.4\%)}; world 539.7 / \textbf{211.9\,mm}, local 158.2 / \textbf{72.2\,mm} \\
    Supine get-up (BONES-SEED) & 23 & 4 / 23 (17.4\%) & 5 / 23 (21.7\%)
      & Primary: 5/23 (21.7\%) vs.\ \textbf{10/23 (43.5\%)} (pelvis $\ge 0.55$\,m within 1\,s of ref.) \\
    EE reach, full held-out pool & 1,298 & 1,151 / 1,298 (88.7\%) & 1,149 / 1,298 (88.5\%)
      & Primary: \textbf{1,198/1,298 (92.3\%)} vs.\ 489/1,298 (37.7\%) \\
    Low reach sub-tiers (0.3--0.4\,m / 0.25\,m / floor) & 80 / 40 / 60 & 86.2\% / 90.0\% / 91.7\% & 85.0\% / 90.0\% / 91.7\%
      & Primary: \textbf{95.0\% / 97.5\% / 96.7\%} (plus 12/12 floor-recovery reaches) vs.\ 0.0\% across all tiers \\
    \tabbottom
  \end{tabularx}
  \captionbelowtable
  \vspace{-4pt}
\end{table*}

\begin{table*}[t]
  \tablecaption{\textbf{Comparison with whole-body trackers across the seven held-out suites of Fig.~\ref{fig:tracker} (task success, \%, matched ground-truth root input).}
    Each tracker executes through its native interface under identical robot dynamics and evaluation criteria (bold: highest per suite; under paired sign tests, only Anchor-1 outperforms \mbox{HERO-S} significantly, on Sit on Chair).
    Holosoma-Global (5-point) receives torso, wrist, and ankle targets matching its training interface; ScaleBFM-XL defaults to reference-root input unless localization (true root) is enabled; METATRON (paper prompt) extends goal lookahead from the released player's 0.32\,s to 0.9\,s; and SceneBot receives contact prompts derived from the reference following its official release. HERO~\cite{dong2026hero}, a reaching tracker, is compared on our EE Reach and Low Reach suites only; these two suites were built from the reaching benchmark released with HERO, whose generator also produced HERO's training targets. GAC~\cite{seo2026precise} is compared on EE Reach and Sit on Chair only, the suites its interface can at least partly express: its pelvis stays at or above 0.55\,m and its legs take velocity commands without terrain input, so every Low Reach target is out of its reach (0 of 192), while chair seats of about 40\,cm and higher are within it. $^{\ddagger}$Crouch \& Squat clips come from BONES-SEED~\cite{bones2026seed} and likely overlap Holosoma, Anchor-1, and SONIC training sets.}{tab:app-holosoma}
  \centering
  \benchfont\scriptsize
  \definecolor{HeadGray}{HTML}{4B5563}
  \setlength{\tabcolsep}{5pt}
  \renewcommand{\arraystretch}{1.08}
  \newcommand{\benchhead}[1]{\tabhead{#1}}
  \newcommand{\subhead}[2]{\begin{tabular}[c]{@{}c@{}}\benchhead{#1}\\[-1pt]\benchhead{#2}\end{tabular}}
  \begin{tabular}{@{}l c c c c c c c@{}}
    \tabtop
    \benchhead{Tracker (configuration)} & \subhead{EE Reach}{($n=512$)} & \subhead{Low Reach}{($n=192$)} & \subhead{Walk to Goal}{($n=128$)} & \subhead{Stairs}{($n=204$)}
      & \subhead{Sit on Chair}{($n=128$)} & \subhead{Box Carry}{($n=128$)} & \subhead{Crouch \& Squat}{($n=63$)} \\
    \tabmid
    SceneBot (release contact prompts)~\cite{chen2026scenebot} & 0.0 & 0.0 & 6.2 & 3.9 & 2.3 & 0.0 & 12.7 \\
    SONIC v1.1~\cite{luo2025sonic} & 29.7 & 0.0 & 6.2 & 3.4 & 0.0 & 0.0 & 20.6\rlap{$^{\ddagger}$} \\
    SONIC v1.0~\cite{luo2025sonic} & 35.7 & 0.0 & 13.3 & 6.4 & 0.0 & 0.0 & 28.6\rlap{$^{\ddagger}$} \\
    Humanoid-GPT (transformer)~\cite{qi2026humanoidgpt} & 13.5 & 27.1 & 0.0 & 1.5 & 70.3 & 0.0 & 14.3 \\
    ScaleBFM-XL (reference root, default)~\cite{zeng2026scalebfm} & 6.1 & 35.9 & 0.0 & 21.1 & 25.8 & 0.0 & 22.2 \\
    Holosoma-Local~\cite{holosoma2026} & 41.2 & 21.4 & 5.5 & 2.5 & 0.0 & 0.0 & 28.6\rlap{$^{\ddagger}$} \\
    METATRON v1 (released player)~\cite{tessler2026metatron} & 27.3 & 28.6 & 93.8 & 6.4 & 10.2 & 5.5 & 76.2 \\
    METATRON v1 (paper prompt) & 27.1 & 26.6 & 93.8 & 7.4 & 10.9 & 8.6 & 77.8 \\
    ScaleBFM-XL (true root)~\cite{zeng2026scalebfm} & 7.8 & 33.9 & 93.0 & 23.0 & 44.5 & 3.1 & 90.5 \\
    Holosoma-Global (5-point)~\cite{holosoma2026} & 71.1 & 38.5 & \textbf{98.4} & 18.1 & 11.7 & 19.5 & \textbf{93.7}\rlap{$^{\ddagger}$} \\
    Holosoma-Global (full body)~\cite{holosoma2026} & 71.9 & 75.0 & 90.6 & 19.1 & 21.9 & 7.8 & 92.1\rlap{$^{\ddagger}$} \\
    Anchor-1 (released configuration)~\cite{archon2026anchor1} & 46.3 & 26.0 & 94.5 & 46.6 & \textbf{100.0} & 21.1 & 92.1\rlap{$^{\ddagger}$} \\
    \tabmid
    HERO (released example)~\cite{dong2026hero} & 9.8 & 1.6 & -- & -- & -- & -- & -- \\
    GAC~\cite{seo2026precise} & 23.8 & -- & -- & -- & 33.6 & -- & -- \\
    \tabmid
    \oursrow \textbf{\mbox{HERO-S}} & \textbf{92.2} & \textbf{96.4} & \textbf{98.4} & \textbf{97.1} & 91.4 & \textbf{49.2} & 88.9 \\
    \tabbottom
  \end{tabular}
  \captionbelowtable
  \vspace{-4pt}
\end{table*}

\subsection{Held-Out Metrics, Odometry, and Open Trackers}
\label{app:heros55k}

\noindent\textbf{Held-out suite protocols and evaluation metrics.}
Across Figs.~\ref{fig:tracker-all} and~\ref{fig:tracker} and Tables~\ref{tab:app-heros55k}--\ref{tab:app-holosoma}, every clip is verified unseen via exact and prefix hash checks against \mbox{HERO-S}'s full training corpus (walk, stair, and chair test seeds are held out from \mbox{HERO-S}'s procedural generators, whereas BONES-SEED low-posture clips may overlap the training sets of SONIC, Holosoma and Anchor-1).
All trackers execute under identical MuJoCo dynamics and are scored on physical robot state and contact forces (any fall with pelvis tilt $\ge 1.2$\,rad vetoes success):
\begin{itemize}
  \item \looseness=-1 \textbf{EE Reach ($n{=}512$) and Low Reach ($n{=}192$, targets $\le 0.40$\,m and floor picks):} World-frame EE reaching: every tracker follows one reference per scenario, with no replanning and no goal adjustment. \emph{3\,s EE hold} (Fig.~\ref{fig:tracker}(b); \emph{Active EE hold} in Table~\ref{tab:app-heros55k}) averages the active EE's world Euclidean target error over the 3\,s post-reach hold window; success requires $\le 3$\,cm without falls or base-XY drift.
  \item \textbf{Walk to Goal ($n{=}128$):} Up to 20\,s path-following; succeeds if completed fail-free with terminal planar pelvis error (\emph{Base anchor XY}) $<10$\,cm ($<20$\,cm under noisy SuperOdometry in Table~\ref{tab:app-heros55k}) and yaw error $<20^\circ$. Fig.~\ref{fig:tracker}(b) plots mean 3D pelvis error (\emph{3D base}).
  \item \looseness=-1 \textbf{Stairs ($n{=}204$: 85 ascents, 119 descents across 3-, 4-, and 15-step flights):} Succeeds when both feet remain loaded ($>20$\,N each) on the target landing for $1$\,s while upright ($<0.7$\,rad) and settled ($<0.15$\,m/s), without a fall (upper-body contact $>20$\,N or pelvis drop $>0.30$\,m).
  \item \looseness=-1 \textbf{Sit on Chair ($n{=}128$: 64 sit-hold, 64 sit-stand across 22--48\,cm seat heights):} Succeeds when the seat carries $>15\%$ of body weight through the pelvis/thighs for $5$\,s (sit-hold), or $1$\,s seated followed by $2$\,s upright floor standing (sit-stand), with zero prohibited contacts; continuous tracking is measured by episode-mean 14-link world position error (\emph{14-KP world}).
  \item \textbf{Box Carry ($n{=}128$, $0.69$\,kg box, paddle hands):} Succeeds if the box is lifted $\ge 5$\,cm for $0.5$\,s, stays within $15$\,cm of the reference track for $\ge 80\%$ of the carry, and ends upright, still, and supported at its target (41 intersecting seed clips were cleaned prior to evaluation); Fig.~\ref{fig:tracker}(b) plots the mean 3D box error while lifted.
  \item \textbf{Crouch \& Squat ($n{=}63$, BONES-SEED, 10\,s):} Succeeds if episode-mean 3D pelvis error (\emph{3D base}) is $\le 10$\,cm without falling; Table~\ref{tab:app-heros55k} additionally reports fail-free survival alongside world and heading-aligned pelvis-local 14-link errors (\emph{14-KP world/local}).
\end{itemize}

\smallskip\noindent\textbf{Odometry and actuator-delay resilience.}
\looseness=-1 Replacing ground-truth pelvis state with our simulated LiDAR--inertial SuperOdometry model (Appendix~\ref{app:heros-dr}) and 20\,ms action delay (Table~\ref{tab:app-heros55k}, top) alters \mbox{HERO-S} EE reach by at most $2.7\%$ ($92.2\%\to 89.6\%\to 89.5\%$) and low/floor reach by $7.9\%$ ($96.4\%\to 89.1\%\to 88.5\%$), confirming strong sim-to-real robustness.

\smallskip\noindent\textbf{Agile floor-contact trade-offs vs.\ SONIC.}
On floor-heavy BONES-SEED motions (Table~\ref{tab:app-heros55k}, bottom), SONIC v1.0 retains higher survival on crawling ($66.4\%$ vs.\ $7.8\%$) and supine get-up ($43.5\%$ vs.\ $21.7\%$), yet scores $0.0\%$ across every low/floor reach tier ($0.3$--$0.4$\,m, $0.25$\,m, and floor picks), whereas \mbox{HERO-S} achieves $85.0\%$--$97.5\%$.

\smallskip\noindent\textbf{Benchmarking against open whole-body trackers.}
\looseness=-1 Table~\ref{tab:app-holosoma} evaluates fourteen configurations across nine trackers under matched ground-truth root input (expanding Fig.~\ref{fig:tracker-all}):
\begin{itemize}
  \item \looseness=-1 \textbf{Holosoma~\cite{holosoma2026}:} \emph{Holosoma-Global} (full-body) reaches $71.9\%$ EE reach, $75.0\%$ low reach, and $90.6\%$ goal walking, but drops to $7.8\%$--$21.9\%$ on stairs, chair sitting, and box carrying; its \emph{5-point} mode (torso, wrist, and ankle targets) matches \mbox{HERO-S} on goal walking ($98.4\%$), while both global modes slightly edge \mbox{HERO-S} on BONES-SEED crouch/squat ($92.1\%$--$93.7\%$ vs.\ $88.9\%$). Without root-position feedback, \emph{Holosoma-Local} drifts like SONIC ($5.5\%$ goal walking; note SONIC v1.1 also trails v1.0 across suites).
  \item \textbf{ScaleBFM-XL~\cite{zeng2026scalebfm}:} Supplying ground-truth root position achieves $93.0\%$ goal walking and $90.5\%$ crouching, but limited precision on EE reach ($7.8\%$), stairs ($23.0\%$), and box carrying ($3.1\%$); its default reference-root mode loses global anchoring ($0.0\%$ goal walking).
  \item \textbf{METATRON~\cite{tessler2026metatron} and Humanoid-GPT~\cite{qi2026humanoidgpt}:} METATRON (5-point keypoint goals) reaches $93.8\%$ on flat goal walking—unchanged under longer 0.9\,s goal horizons—but lacks terrain awareness on stairs ($6.4\%$) and exceeds pelvis-tilt bounds on most box carries. Humanoid-GPT excels on stationary chair sitting ($70.3\%$) but drifts off path during locomotion ($0.0\%$ goal walking).
  \item \textbf{SceneBot~\cite{chen2026scenebot}:} Using contact prompts derived from the reference (following its official release), SceneBot scores $0.0\%$ on both reaching suites and at most $12.7\%$ elsewhere ($\le 0.8\%$ on chair sitting even with oracle scene-contact labels).
  \item \looseness=-1 \textbf{Anchor-1~\cite{archon2026anchor1}:} Conditioned on five 60\,ms lookahead targets, Anchor-1 achieves $100.0\%$ on chair sitting (the only suite where it significantly outperforms \mbox{HERO-S}, $91.4\%$) and matches \mbox{HERO-S} on walking and crouching, but drops to $46.3\%$ on EE reach, $26.0\%$ on low reach, $46.6\%$ on stairs, and $21.1\%$ on box carrying.
  \item \looseness=-1 \textbf{HERO~\cite{dong2026hero}:} As a dedicated reaching tracker, HERO is evaluated on EE Reach and Low Reach—two suites derived from HERO's own reaching benchmark—achieving $9.8\%$ and $1.6\%$ under our open-loop 3\,s hold criterion. Notably, it finishes every episode without falling or drifting, settling just outside the strict 3\,cm hold radius (median error 5.3 and 5.5\,cm); enabling closed-loop IK replanning under HERO's native final-second criterion raises EE Reach to $53.9\%$, matching the $52.6$--$60.4\%$ reported in~\cite{dong2026hero}.
  \item \looseness=-1 \textbf{GAC~\cite{seo2026precise}:} Because ResGAC (geometric admittance EE control with a residual RL policy) commands velocity-driven walking at a $0.55$--$0.80$\,m pelvis height without terrain perception, we evaluate it on EE Reach ($23.8\%$) and Sit on Chair ($33.6\%$), where its interface applies. Within its reachable standing envelope (56 of 512 EE Reach targets and 40 chair seats $\ge 40$\,cm), GAC is remarkably reliable—solving 53/56 reaches without a single fall and 37/40 tall chairs—whereas targets requiring deep squats or low seats ($<35$\,cm) lie outside its commanded pelvis range.
\end{itemize}

\section{Agentic Synthesis Protocol and Subtask Breakdown}
\label{app:synthesis}

\begin{figure*}[t]
  \centering
  \newcommand{\casegDir}{figs/src/case_gallery}
  \newcommand{\casegFont}{\plotfont\fontsize{6.5}{7.2}\selectfont}
  \newcommand{\casegSmall}{\plotfont\fontsize{6.2}{7}\selectfont}
  \newcommand{\casegPow}[1]{10\ensuremath{^{\text{#1}}}}%
  \newcommand{\casegMinus}{\textendash}%
  \newcommand{\casegTimes}{\raisebox{.05ex}{\scalebox{.92}{$\pmb{\times}$}}}%
  \pgfplotsset{
    caseg axis/.style={
      results axis, anchor=south west,
      tick label style={font=\casegSmall, inner sep=1pt},
      label style={font=\casegFont, inner sep=1pt},
      every axis plot/.append style={line join=round},
      filter discard warning=false, unbounded coords=discard,
    },
    caseg last tick/.style={extra x tick style={grid=none, tick label style={anchor=north east, xshift=1pt}}},
  }
  \tikzset{
    caseg failed/.style={studyRose, mark=square*, mark size=1.3pt, mark options={solid, draw=white, line width=.22pt}},
    caseg kept/.style={studyTeal, mark=*, mark size=1.4pt, mark options={solid, draw=white, line width=.22pt}},
    caseg head/.style={font=\casegFont\plotmediumseries, anchor=base west, inner sep=0pt},
    caseg title/.style={font=\casegFont\plotmediumseries, anchor=base, inner sep=0pt, text=black},
    caseg time/.style={font=\casegFont, anchor=base, inner sep=0pt, text=black},
    caseg label/.style={font=\casegSmall, inner sep=0pt},
    caseg guide/.style={plotAxis, densely dotted, line width=.4pt},
    caseg panel/.style={font=\normalfont\rmfamily\fontsize{7.8}{8.8}\selectfont\bfseries,
      text=black, anchor=base, inner sep=0pt},
  }
  \newcommand{\casegStrip}[9]{%
    \begin{scope}[shift={(#1,#2)}]
      \draw[#3] plot[mark=#4, mark size=1.25pt] coordinates {(1.45,43.7)};
      \node[caseg head, text=#3] at (5.2,42) {#5};
      \foreach \casegI/\casegT in {0/#7,1/#8,2/#9} {
        \node[anchor=south west, inner sep=0pt, outer sep=0pt] at (54*\casegI,0)
          {\includegraphics[width=52pt,height=39pt,keepaspectratio]{\casegDir/#6_\the\numexpr\casegI+1\relax.jpg}};
        \node[caseg time] at (54*\casegI+26,-7.35) {\casegT\,s};
      }
    \end{scope}}
  \newcommand{\casegStripValue}[4]{%
    \node[caseg head, font=\casegFont, anchor=base east, text=#3] at (#1+160,#2+42) {#4};}
  \newcommand{\casegOnFrame}[4]{%
    \begin{scope}[shift={({#1+54*(#3-1)},#2)}, x=52pt, y=39pt] #4 \end{scope}}
  \newcommand{\casegContactRing}[2]{%
    \draw[studyRose, line width=.8pt, preaction={draw=white, line width=1.55pt}] (#1,#2) circle[radius=1.8pt];}
  \newcommand{\casegWallOutline}{%
    \draw[plotInk!62, line width=.3pt, dash pattern=on 1.1pt off .8pt, line join=round, line cap=butt]
      (0.1468,0.1063) -- (0.1802,0.0941) -- (0.3417,0.1853) -- (0.3417,0.6847) -- (0.3084,0.6969) -- (0.1468,0.6057) -- cycle
      (0.1802,0.5934) -- (0.1802,0.0941) (0.1802,0.5934) -- (0.3417,0.6847) (0.1802,0.5934) -- (0.1468,0.6057);}

  \newcommand{\casegWaistTwo}{\casegDir/crawl_waist_t2.dat}
  \newcommand{\casegWaistThree}{\casegDir/crawl_waist_t3.dat}
  \newcommand{\casegWaistReadTime}{16.04}
  \newcommand{\casegWaistReadTol}{0.011}
  \tikzset{
    caseg waist cmd label/.style={anchor=south east, xshift=-2.4pt, yshift=2pt},
    caseg waist exe label/.style={anchor=north west, xshift=-5pt, yshift=-3.4pt},
    caseg waist peak label/.style={anchor=south, yshift=3pt},
  }
  \newcommand{\casegCrawlWaistPlot}{%
    \pgfplotstableread{\casegWaistTwo}\casegTblTwo
    \pgfplotstableread{\casegWaistThree}\casegTblThree
    \gdef\casegPeakV{-1}\gdef\casegPeakRow{0}%
    \pgfplotstableforeachcolumnelement{[index]1}\of\casegTblThree\as\casegCell{%
      \pgfmathparse{\casegCell>\casegPeakV ? 1 : 0}%
      \ifdim\pgfmathresult pt=1pt \xdef\casegPeakV{\casegCell}\xdef\casegPeakRow{\pgfplotstablerow}\fi}%
    \pgfplotstablegetelem{\casegPeakRow}{[index]0}\of\casegTblThree \xdef\casegPeakT{\pgfplotsretval}%
    \pgfmathsetmacro{\casegReadLo}{\casegWaistReadTime-\casegWaistReadTol}%
    \pgfmathsetmacro{\casegReadHi}{\casegWaistReadTime+\casegWaistReadTol}%
    \node[caseg title] at (210,256.2) {Waist Pitch (rad)};
    \begin{axis}[
      caseg axis, caseg last tick, at={(184.5pt,153.6pt)}, width=66.5pt, height=96.2pt,
      xmin=0, xmax=40, ymin=-.04, ymax=.70,
      xtick={0,20}, minor xtick={10,30}, minor tick length=1pt, extra x ticks={40}, extra x tick labels={40\,s},
      ytick={0,.25,.5}, yticklabels={0,0.25,0.5},
      clip mode=individual,
    ]
      \fill[studyRose!16] (axis cs:23.34,0) rectangle (axis cs:24.58,.56);
      \node[caseg label, text=studyRose, anchor=west] at ([xshift=2.2pt]axis cs:24.58,.435) {Contact};
      \draw[caseg guide] (axis cs:\casegWaistReadTime,.1024) -- (axis cs:\casegWaistReadTime,.51);
      \addplot[studyTeal, densely dashed, line width=.95pt] table[x index=0, y index=1]{\casegTblThree};
      \addplot[studyRose, densely dashed, line width=.95pt] table[x index=0, y index=1]{\casegTblTwo};
      \addplot[studyRose, line width=1pt] table[x index=0, y index=2]{\casegTblTwo};
      \addplot[only marks, caseg failed, restrict x to domain=\casegReadLo:\casegReadHi]
        table[x index=0, y index=1]{\casegTblTwo};
      \addplot[only marks, caseg failed, restrict x to domain=\casegReadLo:\casegReadHi]
        table[x index=0, y index=2]{\casegTblTwo};
      \addplot[only marks, caseg kept] coordinates {(\casegPeakT,\casegPeakV)};
      \draw[plotInk, densely dashed, line width=.95pt] ([xshift=2pt,yshift=-4.6pt]rel axis cs:0,1) -- ++(8.5pt,0pt)
        node[caseg label, text=plotInk, anchor=west, xshift=2.5pt] {Commanded};
      \draw[plotInk, line width=1pt] ([xshift=2pt,yshift=-12.4pt]rel axis cs:0,1) -- ++(8.5pt,0pt)
        node[caseg label, text=plotInk, anchor=west, xshift=2.5pt] {Executed};
      \node[caseg label, text=studyRose, caseg waist cmd label] at (axis cs:\casegWaistReadTime,.51) {0.51};
      \node[caseg label, text=studyRose, caseg waist exe label] at (axis cs:\casegWaistReadTime,.10) {0.10};
      \node[caseg label, text=studyTeal, caseg waist peak label] at (axis cs:\casegPeakT,\casegPeakV) {0.24};
    \end{axis}}
  \newcommand{\casegSearchBlock}[1]{%
    \node[caseg title] at (126,119.4) {Scenes Solved (of 128)};
    \begin{axis}[
      caseg axis, at={(12.6pt,21pt)}, width=238.4pt, height=92pt,
      xmin=0, xmax=850, ymin=-4, ymax=142,
      xtick={0,200,400,600}, extra x ticks={800}, extra x tick labels={800 trials},
      ytick={0,64,128},
      clip=false,
    ]
      \addplot[plotBlue, densely dashed, line width=1pt]
        table[x=trial, y=solved]{\casegDir/crawl_search_prior.dat};
      \addplot[studyTeal, line width=1.1pt]
        table[x=trial, y=solved]{\casegDir/crawl_search_empty.dat};
      \addplot[only marks, plotBlue, mark=*, mark size=1.4pt, mark options={solid, draw=white, line width=.22pt}]
        coordinates {(811,128)};
      \addplot[only marks, studyTeal, mark=*, mark size=1.4pt, mark options={solid, draw=white, line width=.22pt}]
        coordinates {(478,128)};
      \node[caseg label, text=studyTeal, anchor=south] at ([yshift=2.6pt]axis cs:478,128) {\textbf{478}};
      \node[caseg label, text=plotBlue, anchor=south] at ([yshift=2.6pt]axis cs:811,128) {\textbf{811}};
      \draw[studyTeal, line width=1.1pt] ([yshift=-4.4pt]rel axis cs:.018,1) -- ++(9pt,0pt)
        node[caseg label, text=plotInk, anchor=west, xshift=2.5pt] {Empty Context};
      \draw[plotBlue, densely dashed, line width=1pt] ([yshift=-13.4pt]rel axis cs:.018,1) -- ++(9pt,0pt)
        node[caseg label, text=plotInk, anchor=west, xshift=2.5pt] {Prior Lessons, No Crawl Skill};
      \draw[plotBlue, line width=.4pt]
        ([yshift=3pt]axis cs:291,50) -- (axis cs:291,50) -- (axis cs:712,50) -- ([yshift=3pt]axis cs:712,50);
      \node[caseg label, text=plotBlue, anchor=north] at ([yshift=-2.4pt]axis cs:501.5,50) {+16 Scenes in 421 Trials};
      \node[caseg label, text=plotBlue, anchor=east] at ([xshift=-4pt]axis cs:760,103) {Knee-Drag Crawl: +46};
    \end{axis}
    \node[caseg panel] at (126,2.2) {(#1) Crawling Without a Procedure};}
  \newcommand{\casegSolverBlock}[1]{%
    \node[caseg title] at (54,119.4)
      {\textcolor{studyRose}{Linearized Norm} vs.\ \textcolor{studyTeal}{Norm Ball}};
    \begin{scope}[shift={(.45,0)}]
      \shade[left color=studyRose!16, right color=white] (0,18) rectangle (24,112);
      \fill[white] (28,52) circle[radius=28];
      \fill[studyTeal!11] (28,52) circle[radius=28];
      \draw[studyTeal, line width=.8pt] (28,52) circle[radius=28];
      \draw[studyRose, line width=.9pt] (0,18) -- (0,112);
      \draw[caseg guide] (0,52) -- (28,52);
      \draw[plotInk, line width=.4pt] (26.6,52) -- (29.4,52) (28,50.6) -- (28,53.4);
      \draw[studyRose, line width=1pt, line cap=round] (19,52) -- (24,100);
      \draw[studyTeal, line width=1pt, line cap=round] (19,52) -- (42,44);
      \fill[plotInk] (19,52) circle[radius=1.15];
      \draw[caseg failed] plot coordinates {(24,100)};
      \draw[caseg kept] plot coordinates {(42,44)};
      \node[caseg label, text=studyRose, anchor=west, align=left] at (29.5,100)
        {Feasible for the QP,\\Outside the Bound};
      \node[caseg label, text=studyTeal, anchor=west] at (60.5,44) {Cone Constraint};
    \end{scope}
    \node[caseg title] at (190,119.4) {Max.\ Constraint Violation};
    \begin{axis}[
      caseg axis, caseg last tick, at={(145pt,21pt)}, width=106pt, height=92pt,
      ymode=log, xmin=-.5, xmax=10.6, ymin=1e-9, ymax=1e3,
      xtick={0,5}, extra x ticks={10}, extra x tick labels={10 steps},
      ytick={1e-9,1e-6,1e-3,1,1e3},
      yticklabels={\casegPow{\casegMinus9},\casegPow{\casegMinus6},\casegPow{\casegMinus3},1,\casegPow{3}},
      clip=false,
    ]
      \draw[caseg guide] (axis cs:-.5,1e-7) -- (axis cs:10.6,1e-7);
      \node[caseg label, text=plotInk, anchor=south west] at ([xshift=1.5pt,yshift=1.3pt]axis cs:-.5,1e-7)
        {Tolerance \casegPow{\casegMinus7}};
      \addplot[plotViolet, densely dashed, line width=.85pt]
        table[x=step, y=violation, restrict expr to domain={\coordindex}{0:8}]{\casegDir/solver_violation.dat};
      \addplot[caseg failed, line width=1pt, mark indices={2}]
        table[x expr=8+\thisrow{step}, y=violation, restrict expr to domain={\coordindex}{9:10}]
        {\casegDir/solver_violation.dat};
      \addplot[caseg kept, line width=1pt, mark indices={2,3}]
        table[x expr=8+\thisrow{step}, y=violation, restrict expr to domain={\coordindex}{11:13}]
        {\casegDir/solver_violation.dat};
      \node[caseg label, text=plotViolet, anchor=south west] at (axis cs:1.1,7) {Direct Colloc.};
      \node[caseg label, text=plotInk, anchor=north east] at ([xshift=-1pt,yshift=-2.2pt]axis cs:8,.1784) {0.178};
      \node[caseg label, text=studyRose, anchor=south east] at ([xshift=1pt,yshift=3pt]axis cs:10.6,8.42)
        {Linearized QP};
      \node[caseg label, text=studyRose, anchor=west] at ([xshift=3.2pt]axis cs:9,8.42) {\textbf{8.42}};
      \node[caseg label, text=studyTeal, anchor=east] at ([xshift=-2.5pt]axis cs:9.45,1e-5) {SOCP};
      \node[caseg label, text=studyTeal, anchor=east] at ([xshift=-3.4pt]axis cs:10,9.02e-9)
        {\textbf{9.0\,\casegTimes\,\casegPow{\casegMinus9}}};
    \end{axis}
    \node[caseg panel] at (126,2.2) {(#1) Box Set-Down Solver};}

  \begin{simonplot}%
  \begin{tikzpicture}[x=1pt, y=1pt]
    \useasboundingbox (0,0) rectangle (516,262);

    \casegStrip{0}{214.2}{studyRose}{square*}{Trial 2: Head Under the Table Edge}{crawl_t2}{16.0}{21.0}{23.9}
    \casegStripValue{0}{214.2}{studyRose}{Peak 478\,N}
    \casegOnFrame{0}{214.2}{3}{\casegContactRing{0.6619}{0.5872}}
    \casegStrip{0}{153.6}{studyTeal}{*}{Trial 3: Lean Moved into the Base}{crawl_t3}{22.0}{24.0}{37.0}
    \casegStripValue{0}{153.6}{studyTeal}{0\,N}
    \casegCrawlWaistPlot

    \casegStrip{264}{214.2}{studyRose}{square*}{Trial 2: Falls at 5.8\,s}{door_t2}{4.6}{5.4}{5.8}
    \casegStrip{264}{153.6}{studyTeal}{*}{Trial 5: Mirrored Approach}{door_t5}{3.6}{5.4}{8.6}
    \casegStripValue{264}{153.6}{studyTeal}{0\,N}
    \foreach \casegK in {1,2,3} {
      \casegOnFrame{264}{214.2}{\casegK}{\casegWallOutline}
      \casegOnFrame{264}{153.6}{\casegK}{\casegWallOutline}
    }
    \node[caseg title] at (474,256.2) {Trial Outcome};
    \begin{axis}[
      caseg axis, caseg last tick, at={(440pt,153.6pt)}, width=75pt, height=96.2pt,
      xmin=0, xmax=12, ymin=.22, ymax=5.42, y dir=reverse,
      xtick={0,4,8}, extra x ticks={12}, extra x tick labels={12\,s},
      ytick={1,2,3,4,5}, ytick style={draw=none},
      ymajorgrids=false, xmajorgrids,
      clip=false,
    ]
      \addplot[xcomb, caseg failed, line width=1pt]
        table[x=end_s, y=trial, restrict expr to domain={\thisrow{fell}}{1:1}]{\casegDir/doorway_trials.dat};
      \addplot[xcomb, caseg kept, line width=1pt]
        table[x=end_s, y=trial, restrict expr to domain={\thisrow{fell}}{0:0}]{\casegDir/doorway_trials.dat};
      \node[caseg label, text=plotInk, anchor=base west] at ([xshift=1.5pt,yshift=5.5pt]axis cs:0,1) {Own Batch Error};
      \node[caseg label, text=plotInk, anchor=base west] at ([xshift=1.5pt,yshift=5.5pt]axis cs:0,2) {Rebuilt, 1.5\,cm Bias};
      \node[caseg label, text=plotInk, anchor=base west] at ([xshift=1.5pt,yshift=5.5pt]axis cs:0,3) {Smaller Warp};
      \node[caseg label, text=plotInk, anchor=base west] at ([xshift=1.5pt,yshift=5.5pt]axis cs:0,4) {Flattened Heading};
      \node[caseg label, text=plotInk, anchor=base west] at ([xshift=1.5pt,yshift=5.5pt]axis cs:0,5) {Mirrored};
      \node[caseg label, text=studyRose, anchor=west] at ([xshift=3.4pt]axis cs:5.78,1) {5.8\,s};
      \node[caseg label, text=studyRose, anchor=west] at ([xshift=3.4pt]axis cs:5.84,2) {5.8\,s};
      \node[caseg label, text=studyRose, anchor=west] at ([xshift=3.4pt]axis cs:4.76,3) {4.8\,s};
      \node[caseg label, text=studyRose, anchor=west] at ([xshift=3.4pt]axis cs:4.70,4) {4.7\,s};
      \node[caseg label, text=studyTeal, anchor=base east] at ([xshift=1.4pt,yshift=5.5pt]axis cs:10.72,5) {Goal};
    \end{axis}

    \begin{scope}[shift={(0,0)}] \casegSearchBlock{c} \end{scope}
    \begin{scope}[shift={(264,0)}] \casegSolverBlock{d} \end{scope}

    \node[caseg panel] at (126,135) {(a) Crawling Under a Table};
    \node[caseg panel] at (390,135) {(b) Doorway Side-Step};
  \end{tikzpicture}\par
  \end{simonplot}
  \vspace{-5.4pt}
  \caption{\textbf{Diagnostic case studies of physical failure isolation and program revision.}
    (a)~\emph{Table crawling under SONIC:} observing that executed waist pitch stalls at 0.10\,rad vs.\ 0.51\,rad commanded, SIMON shifts torso pitch into the base, extends crawl cycles, and centers the trajectory, eliminating the 478\,N tabletop collision (shaded band: head-to-table contact window).
    (b)~\emph{Narrow doorway:} after four falls from one approach orientation, mirroring the side-step entry solves the scene cleanly on Trial~5 (dashed outline: cut-away foreground wall).
    (c)~\emph{Declarative lessons without a procedural skill:} transferring text crawl lessons without a verified crawl skill consumes 811 trials across 128 low-clearance scenes vs.\ 478 trials from an empty context using supplied seed clips.
    (d)~\emph{Sequential SOCP set-down:} linearizing norm constraints inside a QP accepts transverse steps that blow up under exact kinematics ($0.178\to 8.42$ violation), whereas an exact SOCP converges to $9.0\times 10^{-9}$ in two Clarabel solves.
    Squares: failed/refuted revisions; circles: retained solutions (as in Fig.~\ref{fig:case-study}).}
  \label{fig:app-cases}
\end{figure*}

\subsection{Structured Context Schema and Monotonic Update Rules}
\label{app:context-schema}

Throughout online synthesis and simulator-free hardware learning, SIMON externalizes state into self-authored Python tools and four structured files:
\begin{itemize}
  \item \textbf{Local Iteration Log ($L$):} Tracks each iteration's target failure cluster, falsifiable hypothesis, code edit, evaluated batch, physics trials spent, net scene gains/losses, diagnostic conclusion, and next scheduling choice.
  \item \textbf{Local Frontier ($F$):} Maps every scene to its best verified program and highest completed task stage; updated strictly monotonically so failed edits revert without regression, and reset when transferring to unseen scenes or objects.
  \item \textbf{Transferable Experience ($E$):} Distills empirically verified physical rules—failure mechanisms, parameter formulas, and tracker limits—backed by explicit trial IDs; unverified conjectures are excluded.
  \item \textbf{Transferable Skill Library ($S$):} Indexes solved, parameterized Python routines by applicability triggers (task family, geometric precondition, and failure signature) alongside calibrated offsets and pass/fail counts.
\end{itemize}

\begin{table*}[t]
  \tablecaption{\textbf{Per-subtask success rates (\%) across all 13 benchmark columns for synthesis, ablations, data generation, and search.}
    Each column pools its scenes (Table~\ref{tab:app-tasks}), each family averages its columns equally, and overall averages the three families (outage-excluded 4\,h scorer: 56.8\% for SONIC vs.\ 56.6\% pure wall-clock in Fig.~\ref{fig:agentic}).
    $^{\dagger}$Uses pretrained AGILE~\cite{zhao2026agile} walking (SIMON uses none from scratch).}{tab:app-online}
  \centering
  \benchfont\fontsize{6.5}{8.1}\selectfont
  \definecolor{HeadGray}{HTML}{4B5563}
  \setlength{\tabcolsep}{5.061pt}%
  \renewcommand{\arraystretch}{1.10}
  \newcommand{\benchhead}[1]{\tabhead{#1}}
  \newcommand{\subhead}[2]{\textcolor{tabAccent}{\bfseries\begin{tabular}[b]{@{}c@{}}#1\\[-1.5pt]#2\end{tabular}}}
  \newcommand{\benchgroup}[1]{%
    \multicolumn{14}{@{}l@{}}{\tabgroup{#1}}}
  \begin{tabular}{@{}l cccc ccccc cccc@{}}
    \tabtop
    & \multicolumn{4}{c}{\benchhead{\textsc{Contextual Navigation}}}
    & \multicolumn{5}{c}{\benchhead{\textsc{Object Grasp and Place}}}
    & \multicolumn{4}{c}{\benchhead{\textsc{Box Transportation}}} \\
    \benchhead{Method / Ablation}
      & \subhead{Obst.}{Avoid} & \subhead{Stairs}{Up/Dn} & \subhead{Low}{Clear.} & \subhead{Narrow}{Gap}
      & \subhead{Table}{Pick} & \subhead{Floor}{Pick} & \subhead{Floor$\to$}{Table} & \subhead{Table$\to$}{Bin} & \subhead{Floor$\to$}{Bin}
      & \subhead{Floor$\to$}{Table} & \subhead{Floor$\to$}{Floor} & \subhead{Table$\to$}{Floor} & \subhead{Pick \&}{Hold} \\
    \tabmid
    \benchgroup{Online Agentic Learning and SIMON Ablations (4\,h / Group, 10 Trials / Scene)} \\
    SIMON w/o self-scheduling (serial scene order)
      & 58.9 & 46.9 & 56.0 & 82.6
      & 25.5 & 32.6 & 23.4 & 25.0 & 33.9
      & 18.9 & 24.2 & 11.5 & 65.6 \\
    SIMON w/ SONIC~\cite{luo2025sonic} replacing \mbox{HERO-S}
      & 98.6 & 53.6 & 96.4 & 98.4
      & 89.8 & 25.0 & 9.9 & 58.1 & 10.2
      & 22.5 & 33.1 & 71.9 & 53.1 \\
    SIMON w/o context $(E,S)$ (isolated per-scene)
      & 99.7 & 99.2 & 28.6 & 100.0
      & 85.7 & 41.1 & 45.3 & 69.5 & 38.5
      & 51.3 & 51.0 & 54.2 & 98.4 \\
    ASPIRE~\cite{lu2026aspire}$^{\dagger}$
      & 95.0 & 88.0 & 93.8 & 100.0
      & 76.8 & 65.6 & 69.8 & 73.4 & 64.6
      & 65.0 & 47.4 & 63.8 & 85.4 \\
    SIMON w/ walking tools \& motion bank
      & 99.1 & 100.0 & 80.5 & 100.0
      & 95.3 & 82.8 & 30.2 & 94.3 & 64.3
      & 95.3 & 88.0 & 100.0 & 100.0 \\
    SIMON w/o supplied kinematics/trace tools
      & 100.0 & 98.4 & 99.2 & 100.0
      & 89.1 & 94.3 & 83.3 & 80.2 & 85.9
      & 92.3 & 93.8 & 96.6 & 88.5 \\
    SIMON w/o tool creation guidance
      & 100.0 & 100.0 & 94.3 & 100.0
      & 94.3 & 91.4 & 67.2 & 91.7 & 94.8
      & 92.2 & 93.8 & 89.3 & 99.0 \\
    \oursrow \textbf{SIMON (from scratch)}
      & \textbf{100.0} & \textbf{100.0} & \textbf{100.0} & \textbf{100.0}
      & \textbf{96.6} & \textbf{98.2} & \textbf{96.4} & \textbf{95.6} & \textbf{98.4}
      & \textbf{97.1} & \textbf{99.0} & \textbf{96.9} & \textbf{100.0} \\
    \tabmid
    \benchgroup{Open-Loop / Black-Box Search and Agent-Free Motion Data Generator (\mbox{SIMON-Gen})} \\
    Kinematic Planner (with SONIC~\cite{luo2025sonic})
      & 5.0 & 29.4 & 0.0 & 0.3
      & 1.8 & 0.0 & 0.0 & 0.8 & 0.0
      & 0.0 & 0.3 & 0.0 & 3.1 \\
    Cross-entropy search~\cite{rubinstein1999cross}$^{\dagger}$
      & 20.8 & 0.0 & 0.3 & 4.9
      & 16.9 & 0.0 & 0.0 & 3.9 & 0.0
      & 0.0 & 0.8 & 1.8 & 0.5 \\
    Best-of-$N$ search~\cite{bergstra2012random}$^{\dagger}$
      & 24.8 & 0.0 & 0.8 & 2.1
      & 18.8 & 0.0 & 0.0 & 1.8 & 0.0
      & 0.0 & 1.3 & 1.0 & 1.6 \\
    Kinematic Planner (with \mbox{HERO-S})
      & 65.9 & 76.3 & 0.0 & 0.0
      & 23.2 & 0.0 & 0.0 & 16.7 & 0.0
      & 18.0 & 6.5 & 13.5 & 47.4 \\
    \oursrow \textbf{SIMON-Gen} (1 trial, \$0 LLM)
      & 98.1 & 98.2 & 95.3 & 100.0
      & 86.2 & 77.9 & 89.1 & 90.4 & 81.2
      & 97.1 & 95.6 & 78.1 & 96.9 \\
    \oursrow \hspace{6pt}\textbf{+ within 5 trials (\$0 LLM)}
      & 99.5 & 99.5 & 96.9 & 100.0
      & 95.6 & 90.9 & 98.4 & 93.5 & 88.3
      & 99.5 & 99.7 & 96.6 & 100.0 \\
    \tabbottom
  \end{tabular}
  \captionbelowtable
  \vspace{-5pt}
\end{table*}

\subsection{Per-Subtask, Sample-Efficiency, and Multi-Session Analysis}
\label{app:online-table}

\noindent\textbf{Where context $(E,S)$ and global tracking matter most.}
Table~\ref{tab:app-online} breaks down Table~\ref{tab:synthesis} across all 13 benchmark subtasks.
Removing transferable context $(E,S)$ leaves flat obstacle avoidance intact ($99.7\%$) but collapses contact- and posture-critical subtasks: low clearance drops to $28.6\%$, floor pick to $41.1\%$, and floor-to-bin to $38.5\%$.
Replacing \mbox{HERO-S} with pelvis-local SONIC~\cite{luo2025sonic} similarly collapses spatial placement—floor-to-table ($9.9\%$), floor-to-bin ($10.2\%$), and box floor-to-table ($22.5\%$)—while supplying pre-built walking tools and a motion bank actually slows short-range floor-to-table adaptation within the 4\,h cap ($30.2\%$ vs.\ $96.4\%$ from scratch).

\smallskip\noindent\textbf{10-trial sample efficiency without wall-clock caps.}
Lifting the 4\,h wall-clock limit to measure pure 10-trial sample efficiency raises SIMON from $98.4\%$ to \textbf{99.0\%} ($100.0\%$ nav, $97.3\%$ grasp-and-place, $99.6\%$ box transportation) and ASPIRE~\cite{lu2026aspire} to $82.1\%$ ($94.2\%$, $73.6\%$, $78.6\%$).
Per-scene CapAgent0~\cite{fu2026capx} rises from $23.2\%$ to $78.3\%$ ($82.8\%$ with SIMON's whole-body kinematics), but requires $>30$\,h wall-clock time and \$9,260--\$9,279/run ($33\times$ SIMON's \$278 cost).

\smallskip\noindent\textbf{Parallel speedup across cooperating sessions.}
Disaggregating Fig.~\ref{fig:ogp-transfer}(d) by family at 4\,h shows that scaling from 1 to 4 and 8 file-sharing SIMON sessions lifts family completion across (Navigation, Grasp \& Place, Box Transportation) from $(100.0\%, 97.0\%, 98.2\%)$ (\$278/run) to $(100.0\%, 99.3\%, 99.3\%)$ (\$711/run) and $(100.0\%, 99.9\%, \textbf{100.0\%})$ ($99.97\%$ unrounded mean; \$1,078/run).

\section{Diagnostic Case Studies of Program and Tool Revision}
\label{app:cases}

Expanding on Sec.~\ref{sec:case}, this appendix traces representative diagnostic loops—including self-caught software bugs and refuted physical hypotheses—illustrated in Figs.~\ref{fig:app-cases} and~\ref{fig:app-public-cases}.
(Navigation cases below come from 20-trial development runs with supplied walking/crawl seeds, and the SOCP case from box-placement development, using \mbox{HERO-S} unless noted otherwise.)

\subsection{Compensating Unexecuted Tracker Degrees of Freedom}

\noindent\textbf{Shifting unexecuted waist lean into base pitch (SONIC crawl).}
Under SONIC~\cite{luo2025sonic}, Kinematic Planner solved $0/64$ table-crawl scenes, and SIMON's first two trials in Fig.~\ref{fig:app-cases}(a) jammed the torso against the tabletop (1,457\,N and 478\,N peak contact).
Inspecting Trial~2's trace revealed that SONIC executed only $0.10$\,rad of a commanded $0.51$\,rad waist pitch and advanced at $0.64\times$ the commanded forward stride across the 64-scene batch.
SIMON authored a pitch-redistribution tool shifting lean from the waist ($0.51\to 0.24$\,rad) into global base pitch ($1.16\to 1.56$\,rad), extended crawl cycles to clear the far edge, and centered lateral alignment: Trial~3 passed with 0\,N contact ($81\%$ batch pass on Trial~3; $100\%$ on Trial~4 after trace-measured lateral centering).
Crucially, such compensations are tracker-specific: replaying 10 SONIC-verified programs under \mbox{HERO-S} failed in $8/10$ cases (including $3/3$ crawls).

\smallskip\noindent\textbf{Freeing saturated ankles via rearward CoM shift (under-desk crouch).}
In the 64 under-desk scenes of Sec.~\ref{sec:case}, an initial crouch walk solved $7/13$ pilot scenes ($54\%$): failed traces tracked the pelvis at $0.45$--$0.52$\,m despite a $0.35$--$0.40$\,m command, and foot-locked offline kinematics showed ankle pitch saturating at $-0.87$\,rad with the CoM 8\,cm ahead of the ankles.
Shifting the pelvis 8\,cm rearward freed ankle travel—paradoxically commanding a slightly \emph{higher} reference ($0.334\to 0.359$\,m) that tracked \emph{lower} in physics ($0.428\to 0.411$\,m; Fig.~\ref{fig:case-study}, bottom).
Predicting $\ge 70\%$ ($40/57$) recovery on remaining scenes, the updated skill solved $86\%$ ($44/51$ unseen scenes on Trial~1 and $5/6$ failed pilot scenes on Trial~2) with zero rail contact.

\subsection{Self-Debugging Code and Refuting Physical Hypotheses}

\looseness=-1 \noindent\textbf{Isolating a thread-safety bug vs.\ physical tracking lag.}
On narrow doorways (Sec.~\ref{sec:case}), SIMON's side-step skill passed an $8/8$ pilot cleanly but dropped to $5/24$ on the next batch.
Cross-checking references against rollouts isolated two distinct causes: 16 of 19 failures stemmed from a concurrency bug in SIMON's own generator (parallel threads mutating one shared MuJoCo state), while physical traces showed the side-stepping pelvis lagging $1.5$--$3$\,cm behind $r$.
\looseness=-1 Isolating synthesis into separate processes, pruning long side-on approaches, and adding a $1.5$\,cm forward lead recovered $17/19$ failed scenes immediately.

\looseness=-1 \smallskip\noindent\textbf{Logging refuted hypotheses and discovering symmetry fallback.}
One doorway outlier still fell four consecutive times at $4.7$--$5.8$\,s (Fig.~\ref{fig:app-cases}(b)).
SIMON hypothesized that commanded entry yaw overshoot caused the fall, reducing commanded overshoot from $\sim 9^\circ$ to $\le 3.7^\circ$—yet executed yaw barely changed ($9.9^\circ\to 9.3^\circ$) and batch pass rate collapsed to $1/14$, refuting the hypothesis.
Reverting via Frontier $F$ to Trial~2 and mirroring the side-step orientation to face the opposite jamb solved the scene cleanly on Trial~5; distilled into $(E,S)$ as a symmetry-fallback trigger, this rule resolved two additional outliers and completed all $128/128$ doorway scenes in 185 total trials.

\subsection{Procedural Skills vs.\ Declarative Lessons in Transfer}

\noindent\textbf{When transferred context eliminates cold start.}
On 128 multi-goal room-navigation scenes (1--3 waypoints each), an empty-context session needed two rounds—first running Kinematic Planner ($84\%$) and then extending waypoint dwell times and wrist clearance ($>20$\,N obstacle brushes) on the remaining 20 scenes.
\looseness=-1 Initialized with text $(E,S)$ (107 experience rules, 16 skill summaries), SIMON audited candidate paths offline, flagged $<0.10$\,m clearance in 63 scenes, and built a $0.50$\,m-inflated router with compliant dwell timing—solving \textbf{128/128 scenes on Trial~1} across all three runs.

\smallskip\noindent\textbf{When declarative lessons without a skill slow search.}
Conversely, on low-clearance crawling (Fig.~\ref{fig:app-cases}(c)), transferring text crawl lessons \emph{without} an executable crawl routine prompted SIMON to invent a slow limb-by-limb quasi-static gait from scratch, spending 421 trials to gain just 16 scenes before discovering a low-sway knee-dragging gait that solved $46/48$ remaining crawls in one iteration (811 total trials vs.\ 478 for an empty-context session adapting supplied crawl clips).

\subsection{From Linearized QPs to Sequential SOCP}

\looseness=-1 \noindent\textbf{Why linearized norm half-spaces fail exact forward kinematics.}
For level bimanual box set-down (Fig.~\ref{fig:app-cases}(d)), direct collocation over eight sequential QPs (35\,s cap each) stalled at a normalized constraint violation of $0.178$ (target $10^{-7}$), and subsequent minimum-step QPs diverged under exact forward kinematics ($0.178\to 8.42$).
SIMON diagnosed a mathematical flaw in its own QP: linearizing a scalar norm constraint $\|\mathbf{e}(q)\|\le\epsilon$ replaces the Euclidean ball with a single tangent half-space, admitting unbounded transverse steps.

\smallskip\noindent\textbf{Exact second-order cone formulation and trade-off logging.}
Bounding the Euclidean norm of the linearized residual vector $\|\mathbf{e}(q_k)+J_k\Delta q\|_2\le\epsilon$ directly yields a second-order cone program (SOCP; 16,458 variables, 3,280 cones)~\cite{lobo1998applications}.
Two Clarabel~\cite{goulart2024clarabel} solves (59 iterations, 4.6\,s total) drove violation from $0.178$ to $2.2\times 10^{-3}$ and $9.0\times 10^{-9}$, settling the box upright within $5^\circ$ (vs.\ $>45^\circ$ tip-over under QP collocation) and raising low/small-object placement from $93/128$ to $101/128$—while explicitly logging higher peak arm self-contact ($71\to 168$\,N) as a side cost in $L$.

\smallskip\noindent\textbf{Generalizable takeaways.}
Across all four simulation cases: (1)~revisions must target \emph{executed} rather than commanded kinematics; (2)~batch diagnostics debug agent-authored solvers alongside physical control; (3)~logging refuted hypotheses and side costs prevents cyclic search; and (4)~transferring executable \emph{procedural skills} outperforms declarative text hints alone.

\subsection{Zero-Demonstration Public Benchmark Case Studies}
\label{app:public-cases}

\begin{figure*}[t]
  \centering
  \providecommand{\pcaseDir}{figs/src/public_cases}
  \providecommand{\pcaseFont}{\plotfont\fontsize{6.5}{7.2}\selectfont}
  \providecommand{\pcaseSmall}{\plotfont\fontsize{6.2}{7}\selectfont}
  \pgfplotsset{
    pcase axis/.style={
      results axis, anchor=south west,
      tick label style={font=\pcaseSmall, inner sep=1pt},
      label style={font=\pcaseFont, inner sep=1pt},
      every axis plot/.append style={line join=round},
      filter discard warning=false, unbounded coords=discard,
    },
    pcase last tick/.style={extra x tick style={grid=none, tick label style={anchor=north east, xshift=1pt}}},
  }
  \tikzset{
    pcase failed/.style={studyRose, mark=square*, mark size=1.3pt, mark options={solid, draw=white, line width=.22pt}},
    pcase kept/.style={studyTeal, mark=*, mark size=1.4pt, mark options={solid, draw=white, line width=.22pt}},
    pcase head/.style={font=\pcaseFont\plotmediumseries, anchor=base west, inner sep=0pt},
    pcase title/.style={font=\pcaseFont\plotmediumseries, anchor=base, inner sep=0pt, text=black},
    pcase time/.style={font=\pcaseFont, anchor=base, inner sep=0pt, text=black},
    pcase label/.style={font=\pcaseSmall, inner sep=0pt},
    pcase guide/.style={plotAxis, densely dotted, line width=.4pt},
    pcase panel/.style={font=\normalfont\rmfamily\fontsize{7.8}{8.8}\selectfont\bfseries,
      text=black, anchor=base, inner sep=0pt},
  }
  \newcommand{\pcaseStrip}[9]{%
    \begin{scope}[shift={(#1,#2)}]
      \draw[#3] plot[mark=#4, mark size=1.25pt] coordinates {(1.45,43.7)};
      \node[pcase head, text=#3] at (5.2,42) {#5};
      \foreach \pcaseI/\pcaseT in {0/#7,1/#8,2/#9} {
        \node[anchor=south west, inner sep=0pt, outer sep=0pt] at (54*\pcaseI,0)
          {\includegraphics[width=52pt,height=39pt,keepaspectratio]{\pcaseDir/#6_\the\numexpr\pcaseI+1\relax.jpg}};
        \node[pcase time] at (54*\pcaseI+26,-7.35) {\pcaseT};
      }
    \end{scope}}
  \newcommand{\pcaseStripValue}[4]{%
    \node[pcase head, font=\pcaseFont, anchor=base east, text=#3] at (#1+160,#2+42) {#4};}
  \newcommand{\pcaseOnFrame}[4]{%
    \begin{scope}[shift={({#1+54*(#3-1)},#2)}, x=52pt, y=39pt] #4 \end{scope}}
  \newcommand{\pcaseContactRing}[2]{%
    \draw[studyRose, line width=.8pt, preaction={draw=white, line width=1.55pt}] (#1,#2) circle[radius=1.85pt];}

  \begin{simonplot}%
  \begin{tikzpicture}[x=1pt, y=1pt]
    \useasboundingbox (0,0) rectangle (516,238);

    \pcaseStrip{0}{190.2}{studyRose}{square*}{1.20\,rad Hinge: Tilt Latch}{simple_fail}{1.2\,s}{2.0\,s}{3.2\,s}
    \pcaseStripValue{0}{190.2}{studyRose}{1.22\,rad}
    \pcaseStrip{0}{129.6}{studyTeal}{*}{0.94\,rad Squat-Hinge}{simple_pass}{2.3\,s}{4.4\,s}{6.1\,s}
    \pcaseStripValue{0}{129.6}{studyTeal}{Lift 0.65\,m}

    \node[pcase title] at (212,232.2) {Pelvis Tilt (rad)};
    \begin{axis}[
      pcase axis, pcase last tick, at={(184.5pt,129.6pt)}, width=66.5pt, height=96.2pt,
      xmin=0, xmax=6.5, ymin=-0.04, ymax=1.40,
      xtick={0,3}, minor xtick={1.5,4.5}, minor tick length=1pt, extra x ticks={6}, extra x tick labels={6\,s},
      ytick={0,0.5,1.0}, yticklabels={0,0.5,1.0},
      clip mode=individual,
    ]
      \fill[studyRose!16] (axis cs:0,1.0) rectangle (axis cs:6.5,1.40);
      \draw[studyRose!70, densely dashed, line width=.55pt] (axis cs:0,1.0) -- (axis cs:6.5,1.0);
      \node[pcase label, text=studyRose, anchor=south west] at ([xshift=1.2pt,yshift=1.3pt]axis cs:0.05,1.0) {Latch};
      \addplot[studyRose, line width=1pt] table[x=t_s, y=tilt_rad]{\pcaseDir/simple_floor_fail.dat};
      \addplot[studyTeal, line width=1.05pt] table[x=t_s, y=tilt_rad]{\pcaseDir/simple_floor_pass.dat};
      \addplot[only marks, pcase failed] coordinates {(3.16,1.221)};
      \addplot[only marks, pcase kept] coordinates {(2.22,0.930)};
      \node[pcase label, text=studyRose, anchor=south] at ([yshift=2.2pt]axis cs:3.25,1.221) {\textbf{1.22}};
      \node[pcase label, text=studyTeal, anchor=north west] at ([xshift=1.2pt,yshift=-3.2pt]axis cs:2.18,0.88) {\textbf{0.93}};
    \end{axis}
    \node[pcase panel] at (126,111) {(a) SIMPLE Floor-Outlier Squat-Hinge};

    \pcaseStrip{264}{190.2}{studyRose}{square*}{Direct Palm IK: Hits Lip}{dojo_edge_fail}{0.0\,s}{0.7\,s}{1.6\,s}
    \pcaseStripValue{264}{190.2}{studyRose}{$-$0.18\,m}
    \pcaseOnFrame{264}{190.2}{2}{\pcaseContactRing{0.4439}{0.5845}}
    \pcaseStrip{264}{129.6}{studyTeal}{*}{Behind-Body Elbow Knot}{dojo_edge_pass}{0.9\,s}{1.6\,s}{2.3\,s}
    \pcaseStripValue{264}{129.6}{studyTeal}{0.00\,m}

    \node[pcase title] at (476,232.2) {Hand Reach Path (m)};
    \begin{axis}[
      pcase axis, pcase last tick, at={(440pt,129.6pt)}, width=75pt, height=96.2pt,
      xmin=-0.04, xmax=0.45, ymin=0.46, ymax=1.25,
      xtick={0,0.2}, extra x ticks={0.4}, extra x tick labels={0.4\,m},
      ytick={0.5,0.7,0.9,1.1},
      clip mode=individual,
    ]
      \fill[studyRose!15] (axis cs:0.175,0.855) rectangle (axis cs:0.45,0.90);
      \draw[plotInk!60, line width=.5pt] (axis cs:0.45,0.90) -- (axis cs:0.175,0.90) -- (axis cs:0.175,0.855) -- (axis cs:0.45,0.855);
      \node[pcase label, text=plotInk, anchor=north west] at ([xshift=1.2pt,yshift=-1.6pt]axis cs:0.175,0.855) {Counter};
      \addplot[studyRose, line width=1pt] table[x=x_m, y=z_m]{\pcaseDir/dojo_arm_direct.dat};
      \addplot[studyTeal, line width=1.05pt] table[x=x_m, y=z_m]{\pcaseDir/dojo_arm_knot.dat};
      \addplot[only marks, pcase failed] coordinates {(0.199,0.563) (0.395,0.821)};
      \addplot[only marks, pcase kept] coordinates {(0.105,1.127) (0.398,0.975)};
      \node[pcase label, text=studyTeal, anchor=south west] at ([xshift=-2pt,yshift=2pt]axis cs:0.06,1.127) {Knot ($\le$0.08)};
      \node[pcase label, text=studyRose, anchor=north west] at ([xshift=2.2pt,yshift=1pt]axis cs:0.20,0.563) {Strikes};
    \end{axis}
    \node[pcase panel] at (390,111) {(b) HumanoidDojo Counter-Edge Clearance};

    \node[pcase title] at (132,96.4) {Max 3D Box Error Across 20 Isaac Looks (cm)};
    \begin{axis}[
      pcase axis, at={(12.6pt,20pt)}, width=238.4pt, height=70.5pt,
      xmin=0, xmax=76, ymin=-0.22, ymax=4.50, y dir=reverse,
      xtick={0,15,30,45,60}, extra x ticks={70}, extra x tick labels={70\,cm},
      ytick={1.30,2.25,3.15,4.05}, ytick style={draw=none}, yticklabels={,,,},
      ymajorgrids=false, xmajorgrids,
      clip=false,
    ]
      \draw[pcase guide] (axis cs:3,-0.22) -- (axis cs:3,4.50);
      \node[pcase label, text=plotInk, anchor=west] at (axis cs:3.8,0.12) {3\,cm Vote Gate};
      \addplot[xcomb, pcase failed, line width=1.1pt] coordinates {(70.0,1.35)};
      \addplot[xcomb, plotViolet, mark=triangle*, mark size=1.35pt, line width=1.05pt] coordinates {(1.04,2.25)};
      \addplot[xcomb, plotBlue, mark=diamond*, mark size=1.35pt, line width=1.05pt] coordinates {(1.03,3.15)};
      \addplot[xcomb, pcase kept, line width=1.2pt] coordinates {(0.77,4.05)};

      \node[pcase label, text=plotInk, anchor=west] at (axis cs:3.8,0.82) {Vertical Profile Fit (1/20 Red-Table Phantom: \textcolor{studyRose}{\textbf{70.0\,cm}})};
      \node[pcase label, text=plotInk, anchor=west] at (axis cs:3.8,2.25) {Red Top-Contour Fit (1.04\,cm; \textcolor{plotViolet}{2/20 Silent})};
      \node[pcase label, text=plotInk, anchor=west] at (axis cs:3.8,3.15) {Texture Homography Fit (1.03\,cm; \textcolor{plotBlue}{1/20 Silent})};
      \node[pcase label, text=studyTeal, anchor=west] at (axis cs:3.8,4.05) {\textbf{3-Detector Consensus Vote (0.77\,cm Max, 20/20 Valid)}};
    \end{axis}
    \node[pcase panel] at (126,2.2) {(c) SIMPLE Monocular 3-Detector Consensus};

    \pcaseStrip{264}{35.5}{studyTeal}{*}{Apex Step, Weight Shift \& Bowed Drop}{dojo_pedal}{Step}{41$^\circ$ Lid}{Drop}
    \pcaseStripValue{264}{35.5}{studyTeal}{Held Open}

    \node[pcase title] at (476,96.4) {Swing Toe Height (cm)};
    \begin{axis}[
      pcase axis, pcase last tick, at={(440pt,20pt)}, width=75pt, height=70.5pt,
      xmin=0, xmax=21, ymin=0, ymax=12.0,
      xtick={0,10}, extra x ticks={20}, extra x tick labels={20\,cm},
      ytick={0,4,8},
      clip mode=individual,
    ]
      \fill[plotInk!14] (axis cs:13.5,0) rectangle (axis cs:20.5,3.8);
      \draw[plotInk!65, line width=.55pt] (axis cs:13.5,0) -- (axis cs:13.5,3.8) -- (axis cs:20.5,3.8);
      \node[pcase label, text=plotInk, anchor=south east] at ([xshift=-1pt,yshift=0.8pt]axis cs:20.5,0.1) {Pedal};
      \addplot[studyRose, densely dashed, line width=.95pt] coordinates {(6.5,0) (8.5,1.2) (10.5,2.4) (12.5,3.1) (13.5,3.2)};
      \addplot[only marks, pcase failed] coordinates {(13.5,3.2)};
      \addplot[studyTeal, line width=1.05pt, smooth] coordinates {(0,0) (3.5,5.8) (7.5,10.0) (11.5,8.6) (13.5,6.8) (16.8,3.8)};
      \addplot[only marks, pcase kept] coordinates {(7.5,10.0) (16.8,3.8)};
      \node[pcase label, text=studyTeal, anchor=west] at ([xshift=2pt,yshift=0.6pt]axis cs:7.5,10.2) {Apex};
      \node[pcase label, text=studyRose, anchor=south] at ([yshift=1.8pt]axis cs:10.0,3.2) {Stub};
    \end{axis}
    \node[pcase panel] at (390,2.2) {(d) HumanoidDojo Foot-Pedal Bin Coordination};
  \end{tikzpicture}\par
  \end{simonplot}
  \vspace{-5.4pt}
  \caption{\textbf{Zero-demonstration diagnostic case studies on SIMPLE and HumanoidDojo (clean Blender Cycles trajectories).}
    (a)~\emph{SIMPLE floor-outlier recovery:} on XMoveBendPick, an uncentered $1.20$\,rad hip hinge staggers $0.36$\,m backward and peaks at $1.22$\,rad, tripping SIMPLE's $1.00$\,rad pelvis-tilt \texttt{fallen} latch; re-centering and shifting bend into a $-0.28$\,m knee squat caps tilt at $0.93$\,rad and lifts the flat cracker box cleanly to $0.65$\,m table height (30/30 validation).
    (b)~\emph{HumanoidDojo counter-edge clearance:} from a $0.17$\,m approach stance, direct palm IK sweeps the hung forearm into the underside of the $0.90$\,m counter lip (shoving the body $0.18$\,m backward across $15\%$ of 2,700 training picks), whereas SIMON's FK-verified behind-body elbow knot (\texttt{raise\_over}, $x\le 0.08$\,m) clears surfaces up to $0.30$\,m above the pelvis with $0.00$\,m push-back.
    (c)~\emph{Self-calibrated monocular consensus:} voting across three agent-authored 20\,ms RGB estimators rejects single-detector dropouts and $70$\,cm red-table phantoms, bounding 3D error to $\le 0.77$\,cm across 20/20 looks without depth or camera intrinsics.
    (d)~\emph{Foot-pedal bin coordination:} aligning standoff to \mbox{HERO-S}'s $7$--$8$\,cm swing-clearance apex clears the raised pedal lip, shifts body weight to open the lid $41^\circ$, and bows the torso $0.36$\,rad to release held trash underneath.}
  \label{fig:app-public-cases}
\end{figure*}

Beyond our 1,856-scene benchmark, inspecting the shared session boards and candidate revisions on SIMPLE~\cite{wei2026simple} and HumanoidDojo-Main~\cite{guo2026humanoiddojo} (Appendix~\ref{app:public-bench}) shows how cooperating SIMON sessions isolate unprivileged perception, kinematic, and multi-contact failures from scratch (Fig.~\ref{fig:app-public-cases}; recorded G1 kinematics and geometric primitives are rendered directly in our clean studio Blender Cycles setup without redistributing third-party scene textures).

\looseness=-1 \smallskip\noindent\textbf{1) SIMPLE: Self-calibrated monocular consensus and tilt-capped floor recovery (Fig.~\ref{fig:app-public-cases}(a,c)).}
Observing only a single uncalibrated head-camera RGB frame and 43 joint angles—with no depth, camera intrinsics, or privileged poses—sessions on XMoveBendPick first calibrated camera intrinsics and flat-foot leg odometry on practice layouts and independently authored three 20\,ms pure-Python 3D box estimators: texture homography matching, red top-face contour fitting, and vertical profile fitting.
Voting with a 3\,cm agreement gate bounded 3D localization error to $\le 0.77$\,cm in $x$ and $\le 0.49$\,cm in $y$ across all 20/20 Isaac evaluations (10 start and 10 standoff looks), filtering out single-detector dropouts ($1$--$2/20$) and a $70$\,cm red-tabletop phantom (Fig.~\ref{fig:app-public-cases}(c)).
For manipulation, offline self-collision checks ruled out upright (no-bend) bimanual clamps ($2$--$6$\,cm upper-arm torso penetration halting the crossing palm $9.5$\,cm short, plus open-thumb collision $4.5$\,cm before the box faces), while a $0.30$\,rad hip hinge with tucked-thumb pad squeezing solved $29/30$ validation layouts—missing only an out-of-distribution layout where the cracker box starts lying flat on the floor ($z=0.035$\,m).
To debug floor recovery without spending blind validation budget, SIMON authored a 205-tick self-knocking practice harness that sweeps the upright box off the table onto randomized floor yaws, exposing two hidden traps: (i)~lifting $0.15$\,m off the floor scored zero because SIMPLE evaluates lift against table height ($z\ge 0.65$\,m); and (ii)~an uncentered $1.20$\,rad deep floor hinge staggered $0.36$\,m backward and tripped SIMPLE's latching \texttt{fallen} flag, which fires the instant pelvis tilt exceeds $1.00$\,rad ($1.22$\,rad peak despite $0.63$--$0.67$\,m pelvis height; Fig.~\ref{fig:app-public-cases}(a)).
Re-centering before descent, projecting post-walk looks through the reference pelvis rather than unstepped leg odometry, and shifting bend into a $-0.28$\,m knee squat capped executed pelvis tilt at $0.93$\,rad—eliminating $10/10$ testbed fall latches and lifting validation to \textbf{30/30} across all eight sessions ($29/30$ one-shot on sealed test; $30/30$ across all three simulated SuperOdometry seeds).

\looseness=-1 \smallskip\noindent\textbf{2) HumanoidDojo: Synthesizing collision-free edge waypoints and multi-contact pedal routines (Fig.~\ref{fig:app-public-cases}(b,d)).}
Across 2,700 training pick episodes in furnished rooms, approaching within $0.10$--$0.20$\,m of counters or shelves with forearms hanging beside the hips caused straight Cartesian palm IK to sweep fingertips $0.27$\,m ahead of the pelvis while still below the surface lip—striking the underside of the edge in $15\%$ of picks, shoving the whole body $0.10$--$0.25$\,m backward off its standing reference, and collapsing grasp success from $16$--$26\%$ to $2$--$6\%$ (Fig.~\ref{fig:app-public-cases}(b)); similarly, across 2,086 squatted picks at low pallets and carts, vertical squats ($\ge 0.08$\,m) drove the knees $0.07$--$0.13$\,m forward into furniture faces, dropping grasp retention from $4\%$ to $0.5\%$.
Conducting a 500-configuration forward-kinematics search over the G1 model, SIMON synthesized a single behind-body elbow-fold waypoint (\texttt{raise\_over}: upper arm swung back, forearm folded vertically beside the chest) keeping every hand point within $\le 0.08$\,m ahead of the pelvis up to $0.33$\,m above it—clearing surfaces up to $0.30$\,m above pelvis height with $0.00$\,m push-back—paired with reference-vs-odometry push-back guards and a slip anchor preventing runaway drift when foot slip causes leg odometry to run ahead of the true pelvis.
On articulated foot-pedal trash bins, stepping from the pedal edge stubbed the toe while stepping from too far back landed past swing apex and slipped off.
Measuring \mbox{HERO-S}'s swing-foot profile showed toe height peaks $7$--$8$\,cm after liftoff (Fig.~\ref{fig:app-public-cases}(d)) and achieves $0.63\times$ single-step travel onto raised plates: back-computing a $0.15$\,m pre-step standoff cleared the $3.8$\,cm lip at swing apex, shifted pelvis weight $(+3,-6)$\,cm with visual lid-open verification ($41^\circ$), and bowed the torso $0.36$\,rad to drop held trash underneath before stepping off.
Combined with Jacobian-transposed virtual force clamping ($\Delta q = J^\top F / K_p$) for wide-box carries and squared floor-line furniture approaches, these revisions drove the frozen 48\,h \mbox{SIMON} program to \textbf{48.3\%--48.8\%} test success across 40 tasks (14.1\% after offline compilation into zero-LLM \mbox{SIMON-Gen}).

\section{SIMON-Gen Data Engine and SIMON Planner Architecture}
\label{app:planner}

\begin{table}[t]
  \tablecaption{\textbf{Architecture and training hyperparameters of \mbox{SIMON Planner}.}
    Depth and language encoders remain frozen; only the DiT backbone and conditioning projections ($\sim$323M parameters) are trained.}{tab:app-planner}
  \centering
  \benchfont\scriptsize
  \definecolor{HeadGray}{HTML}{4B5563}
  \setlength{\tabcolsep}{3.0pt}
  \renewcommand{\arraystretch}{1.04}
  \newcommand{\benchhead}[1]{\tabhead{#1}}
  \newcommand{\benchgroup}[1]{%
    \multicolumn{2}{@{}l@{}}{\tabgroup{#1}}}
  \begin{tabularx}{\linewidth}{@{}l >{\raggedright\arraybackslash}X@{}}
    \tabtop
    \benchhead{Component} & \benchhead{Configuration} \\
    \tabmid
    \benchgroup{Inputs at Each Planning Step (5\,Hz)} \\
    Instruction $\ell$ & Text command, padded to 32 tokens \\
    Egocentric depth & $266\times210$ pixels, $70.7^\circ\times58.5^\circ$ field of view, clipped at 3\,m \\
    \hspace{6pt}recent frames & Latest frame plus 0.2, 0.4, and 0.6\,s history (4 frames) \\
    \hspace{6pt}memory frames & 8 posed frames at $\{1, 1.4, 2, 3, 5, 8, 12, 15\}$\,s lookback \\
    Proprioception $o$ & Base pose and velocity relative to the current base, 29 joint positions and velocities \\
    \hspace{6pt}short history & 8 samples over 0.28\,s, with the current 14 hand joint positions \\
    \hspace{6pt}long history & 13 samples from 0.4 to 5\,s earlier \\
    Odometry & Base height relative to its initial value, planar base speed \\
    Goal $g_{\mathrm{xy}}$ & 2D offset in the current yaw frame with a validity mask \\
    \tabmid
    \benchgroup{Frozen Encoders} \\
    Depth & DeFM ViT-S/14~\cite{patel2026defm}: $19\times15$ patch tokens of width 384 per frame, average-pooled to $6\times5$ except for the current frame \\
    Language & Qwen3-Embedding-0.6B~\cite{zhang2025qwen3embedding}; outputs normalized per dimension \\
    \hspace{6pt}tokens & 32 of width 1,024 from layer 24 of 28, linearly projected to 384 \\
    \hspace{6pt}pooled & Last token of the final layer, linearly projected to 1,024 \\
    \tabmid
    \benchgroup{Diffusion Transformer (DiT)} \\
    Size & 16 layers, 16 heads, width 1,024 \\
    Feed-forward & Width 3,072, GELU~\cite{hendrycks2016gelu}, dropout 0.1 \\
    Motion tokens & 75, one per frame; learned and rotary~\cite{su2024roformer} position embeddings \\
    Condition tokens & 672 tokens (width 384) cross-attended in every layer: 615 depth, 32 language, 21 proprioception, plus odometry, goal, depth--state MLP summary, and null tokens \\
    Adaptive norm & RMSNorm~\cite{zhang2019rmsnorm} before self-attention, feed-forward, and output layers, modulated~\cite{perez2018film} by the flow time and the pooled language embedding \\
    Layer norm & Before cross-attention and on the condition tokens \\
    Query--key norm & RMS-normalized self-attention queries and keys~\cite{henry2020qknorm}, learned gains \\
    \tabmid
    \benchgroup{Flow Matching} \\
    Path & Linear, from Gaussian noise to the standardized chunk \\
    Objective & Velocity regression with logit-normal time sampling~\cite{esser2024scaling} \\
    Sampler & 10 uniform Euler steps \\
    \tabmid
    \benchgroup{Outputs} \\
    Chunk $r$ & 75 frames at 50\,Hz (1.5\,s), replanned every 0.2\,s \\
    Frame & 29 joint positions, base position and 6D rotation, 14 hand joint positions (52 values) \\
    \tabmid
    \benchgroup{Training} \\
    Optimizer & AdamW~\cite{loshchilov2019decoupled}, weight decay $10^{-4}$, gradient-norm clipping at 0.1 \\
    Batch, updates & $\sim$577K updates at batch size 15,360 (warmup ramp over first $\sim$23K) \\
    Learning rate & Cosine decay with warm restarts~\cite{loshchilov2017sgdr} (peaks: $2{\times}10^{-4}$, $1.4{\times}10^{-4}$ at $\sim$138K, $5{\times}10^{-5}$ at $\sim$307K) \\
    Weight averaging & Exponential moving average~\cite{polyak1992acceleration}, decay 0.99 \\
    Condition dropout & All conditions dropped for 10\% of samples~\cite{ho2022classifier} \\
    Augmentation & 80--160\,ms camera latency; depth sensor noise in 50\% of episodes; state-estimation noise; reworded instructions \\
    \tabbottom
  \end{tabularx}
  \captionbelowtable
  \vspace{-5pt}
\end{table}

\subsection{Compiling \mbox{SIMON-Gen} and Procedural Corpus Synthesis}
\label{app:simon-gen-compile}

\looseness=-1 \noindent\textbf{Compiling verified context into agent-free \mbox{SIMON-Gen} ($G^\star$).}
After synthesis finishes on a task family, a coding agent compiles $(E,S)$, best programs in frontier $F$, and self-authored tools into a standalone zero-LLM Python generator $G^\star$ (Fig.~\ref{fig:planner}(a), \texttt{run\_requests.py}) without viewing held-out scenes.
It distills four deterministic modules:
(i)~a \emph{scene-to-skill router} matching $x=(\ell,s_0,g)$ to the highest-coverage skill in $S$ via learned geometric triggers;
(ii)~an \emph{ordered fallback ladder} (\texttt{next\_variant}) turning verified fixes in $E$ and alternate branches in $S$ into rungs $k=1,\dots,K$ conditioned on diagnostics $d_{<k}$ (\eg, wrist/release offsets, mirrored side-steps, deeper crouch pitch, stronger box squeeze);
(iii)~bundled \emph{solvers and guards} (\texttt{build\_case}: leg IK, SOCP/QP, path warps) emitting valid 50\,Hz references $r_k$; and
(iv)~a \emph{verifier loop} (\texttt{run\_physics}) evaluating $r_k$ under \mbox{HERO-S} at \$0 LLM cost until first pass ($91.6\%/97.1\%/97.6\%$ at $k=1/5/10$).
On single-rollout visual benchmarks without $s_0$ (SIMPLE, HumanoidDojo; Appendix~\ref{app:public-bench}), the same compilation pass folds perception, calibration, kinematics, and recovery state machines into one closed-loop Python policy—replacing runtime model queries with deterministic visual and geometric rules at \$0 LLM cost under the same onboard sensory interface.

\smallskip\looseness=-1 \noindent\textbf{Zero-LLM parallel rollout curation.}
Across randomized 3D layouts, \mbox{SIMON-Gen} ($G^\star$) runs on CPU workers with zero LLM queries to curate \textbf{$\sim$600K} verified whole-body trajectories for policy training and evaluation:
\begin{itemize}
  \item \textbf{Contextual navigation:} Composes routes over 3,647 BONES walk segments, 90 BONES-SEED crawl clips~\cite{bones2026seed}, and analytic stair/platform footholds with doorway side-steps and under-bar crouches.
  \item \textbf{Object grasp and place:} Adapts verified GRAIL pickup seeds~\cite{grail2026} across unseen geometries via collision-mesh alignment, mass scaling, 6D wrist iterative learning control, and multi-surface placement trajectories.
  \item \textbf{Box transportation:} Retargets six analytical low-grasp templates across randomized box dimensions, masses, and support heights via whole-body IK with up to 10\,cm inward EE preload and motion-matched carrying.
\end{itemize}

\subsection{Flow-Matching Planner Architecture and Policy Baselines}
\label{app:policy-baselines}

\looseness=-1 \noindent\textbf{323M-parameter DiT over frozen depth and language encoders.}
\mbox{SIMON Planner} (Fig.~\ref{fig:planner}; Table~\ref{tab:app-planner}) is a 16-layer Diffusion Transformer~\cite{peebles2023scalable} (width 1,024; $\sim$323M trainable parameters) conditioned via cross-attention~\cite{vaswani2017attention} and adaptive RMSNorm~\cite{zhang2019rmsnorm,perez2018film} on:
(i)~frozen Qwen3-Embedding-0.6B~\cite{zhang2025qwen3embedding} token and pooled embeddings of $\ell$;
(ii)~frozen DeFM ViT-S/14~\cite{patel2026defm} patch tokens from four recent egocentric depth frames (0.6\,s window) plus an eight-frame posed-depth spatial memory spanning 15\,s; and
(iii)~5\,s proprioception history, odometry, and masked 2D goal $g_{\mathrm{xy}}$.
Trained with conditional flow matching~\cite{lipman2023flow}, the planner replans at 5\,Hz using 10 uniform Euler steps to emit 75-frame (1.5\,s at 50\,Hz) whole-body reference chunks $r$ (pelvis pose + 29 body joints + 14 Dex3 hand joints).

\looseness=-1 \smallskip\noindent\textbf{Closed-loop baseline implementations (Table~\ref{tab:main}).}
All closed-loop baselines run on the same 1,856 held-out scenes, timeouts, completion/contact verifiers (Appendix~\ref{app:benchmark}), and three seeds (0--20\,ms actuator delays):
{\setlength{\leftmargini}{11pt}%
\begin{itemize}\setlength{\itemsep}{1pt}\setlength{\topsep}{2pt}\setlength{\parsep}{0pt}
  \item \looseness=-1 \textbf{End-to-End Visual IL:} Behavior-clones the same $\sim$600K \mbox{SIMON-Gen} rollouts (no DAgger/RL): from head depth, $\ell$, proprioception, and masked $g_{\mathrm{xy}}$, it predicts 5-step chunks of 43-D 50\,Hz PD targets executed by \mbox{HERO-S}, driving PD control directly without \mbox{HERO-S} at test time (25K-step validation peak; without a balance stabilizer, further open-loop PD cloning plateaus under rapid posture-drift falls, consistent with 36K-step closed-loop End-to-End RL reaching $7.3\%$).
  \item \looseness=-1 \textbf{End-to-End RL and Hierarchical RL~\cite{he2026viral}:} Train multi-task policies in 50\,Hz MuJoCo Warp (8,192 parallel envs on $4{\times}$\,L40S GPUs, up to 36K iterations, three seeds, dev-set checkpoint selection, leak guards). Observing T5 embeddings of $\ell$, proprioception, and privileged scene state without test-time references, both warm-start with BC on \mbox{SIMON-Gen} before model-based RL under imitation, progress, completion/fall ($\pm 5$), object, and contact rewards. \emph{End-to-End RL} outputs 50\,Hz PD targets (29 joints + 2 hand scalars); \emph{Hierarchical RL} follows VIRAL~\cite{he2026viral} to emit 1.5\,s (75-frame) references at 5\,Hz to frozen \mbox{HERO-S} ($6.8\pm 0.2\%$ in Table~\ref{tab:main}; model-free PPO: $6.8\pm 0.5\%$).
  \item \looseness=-1 \textbf{FIBER / FIBER$^{\ddagger}$~\cite{lin2026fiber} and GRAIL$^{\dagger}$~\cite{grail2026} (zero-shot released checkpoints):} FIBER runs the authors' delay-trained v26 planner (226K steps) over its frozen controller from torso depth (native pickup modes on Table/Floor Pick for \cmark; privileged A$^\star$~\cite{hart1968astar} waypoints and carry-phase cues for $^{\ddagger}$\xmark). With no visual student released, GRAIL$^{\dagger}$ runs its state-based adaptor on G1 Dex3 given Kinematic Planner references, live 6D object poses, and hand contact forces.
\end{itemize}}

\subsection{Language Command and Goal-Masking Interface}
\label{app:planner-commands}

\begin{table*}[p]
  \newcommand{\cslot}[1]{$\langle$\textup{#1}$\rangle$}%
  \newcommand{\w}[1]{\emph{#1}}%
  \newcommand{\wb}[1]{\textbf{\emph{#1}}}%
  \tablecaption{\textbf{Language instruction catalog and goal-conditioning modes of \mbox{SIMON Planner}.}
    Each row lists the primary command (bold italic), training paraphrases, and (after the semicolon) augmentation rewordings.
    A 2D goal $g_{\mathrm{xy}}$ is \emph{required} when supplied for all training episodes, \emph{optional} when trained both with and without a goal, and \emph{none} when masked out so targets (doors, stairs, tables, objects, bins, or supports) are localized purely from egocentric depth.
    Template slots: \cslot{object} spans 90 household nouns (\eg, \emph{the apple}, \emph{the mug}, \emph{the toy dog}) plus generic nouns (\emph{the item/object/thing}); \cslot{bin} spans tabletop receptacles (\emph{the small bin}, \emph{the little trash can}, \emph{the desk bin}) and floor receptacles (\emph{the garbage can}, \emph{the tall bin}, \emph{the large wastebin}); \cslot{item} spans \emph{the box, ball, bucket, tub, or water container}; and \cslot{support} spans \emph{the table, coffee table, bench, sofa, couch, desk, cube, larger box, or support}.}{tab:app-commands}
  \centering
  \benchfont\scriptsize
  \setlength{\tabcolsep}{3.0pt}
  \renewcommand{\arraystretch}{1.06}
  \newcommand{\benchhead}[1]{\tabhead{#1}}
  \newcommand{\benchgroup}[1]{%
    \multicolumn{4}{@{}l@{}}{\tabgroup{#1}}}
  \begin{tabularx}{\linewidth}{@{}>{\raggedright\arraybackslash}p{74pt} >{\raggedright\arraybackslash}X
      >{\raggedright\arraybackslash}p{27pt} >{\raggedright\arraybackslash}p{88pt}@{}}
    \tabtop
    \benchhead{Behavior} & \benchhead{Training Phrasings} & \benchhead{Goal} & \benchhead{Execution Notes} \\
    \tabmid
    \benchgroup{Posture Hold and Reset (Callable Any Time)} \\
    Stand still & \wb{stand still}, \w{wait}, \w{stay still}, \w{remain in place}, \w{stand and wait} & none & Pre- and post-task stationary stance \\
    Reset & \wb{reset}, \w{go back to the ready pose}, \w{return to your rest position} & none & Post-task home posture return \\
    \tabmid
    \benchgroup{Contextual Navigation (Rubber Hands)} \\
    Walk to destination & \wb{walk to the destination location}, \w{walk to the destination}, \w{go to / navigate to the destination (location)}; \w{walk to the spot (that is) marked for you}, \w{walk to the place that is marked for you} & required & Sequential goals revealed one at a time \\
    Follow waypoints & \wb{follow the waypoints}, \w{go through / walk along the waypoints}, \w{navigate using waypoints}, \w{walk to the goal along the waypoints}; \w{follow the waypoints one by one / one after another}, \w{follow each waypoint in turn} & required & Tracks active waypoint \\
    Return to boxes & \wb{go back to the pile of boxes at the destination location}, \w{walk (back) to the boxes at the destination location}; \w{head over to the stack of boxes / the stacked boxes / the pile of boxes} & required & Goal anchored at box stack \\
    Approach chair / person / table & \wb{approach the chair / the person / the table}, \w{go to / walk to \ldots}, \w{walk up to the chair / the table}, \w{walk to the human}; \w{move (up / right) alongside the chair}, \w{go (up / over) to the person and face them}, \w{walk (right) up / over to the edge of the table} & none & Halts beside chair, facing person, or at table edge \\
    Turn around & \wb{turn around}, \w{turn around in place}, \w{turn back}, \w{turn to face the other way}; \w{turn around on the spot until you face the opposite way / the other way}, \w{\ldots until you are facing the opposite way} & none & $180^\circ$ in-place turn \\
    Avoid obstacle & \wb{walk forward and avoid the obstacle}, \w{avoid the obstacle and keep walking}, \w{go past / walk around the obstacle}, \w{walk forward and go around the obstacle}; \w{steer around the object / the thing blocking your way}, \w{steer around the object that blocks your way} & none & Clears obstacle and continues forward \\
    Cross curbs & \wb{cross the curbs}, \w{go over / step over / walk across / walk over the curbs}; \w{lift each foot over the (low) curbs ahead}, \w{lift each foot over the low kerbs ahead} & none & High-clearance stepping \\
    Step onto platform & \wb{walk onto the platform}, \w{climb onto / get onto / step onto the platform}, \w{stand on the platform}; \w{lift one foot and then the other (up) onto the top of the raised platform}, \w{\ldots up onto the top of the low platform} & none & Settles atop platform \\
    Cross platform & \wb{pass the platform}, \w{cross the platform}, \w{walk over the platform}, \w{pass the obstacle}$^\ast$; \w{go over the platform to the floor on the (its) other side}, \w{go across the platform to the floor on the other side} & none & Traverses platform to far floor \\
    Climb stairs & \wb{walk onto the stair}, \w{climb (onto) the stairs}, \w{go up / walk up the stairs}; \w{climb up the staircase / the stairway to the next storey}, \w{climb up the staircase to the storey above} & none & Settles on top landing \\
    Descend stairs & \wb{walk down from the stairs}, \w{descend / go down / walk down the stairs}; \w{lower yourself step by step down to the bottom / the foot of the stairs}, \w{lower yourself one step at a time down to the bottom of the stairs} & none & Settles on bottom floor \\
    Duck under bar & \wb{pass under the obstacle by staying low}, \w{bend down and pass under / crouch and go under / duck under the obstacle}, \w{stay low and pass under the obstacle}; \w{duck down under / beneath the low bar}, \w{duck down under the low rail} & none & Crouched walk under overhead bar \\
    Crawl under table & \wb{crawl under the table to pass it}, \w{crawl under the table}, \w{crawl beneath the table to the other side}, \w{get down and crawl under the table}; \w{crawl on (your) hands and knees beneath / under the table} & none & Hands-and-knees crawl, then stands up \\
    Pass doorway & \wb{pass the door}, \w{go / walk through the door}, \w{pass through the doorway}; \w{enter the adjoining room through / by the doorway}, \w{enter the neighbouring room by the doorway} & none & Side-steps narrow doorway \\
    Pass narrow gap & \wb{pass the obstacle}$^\ast$, \w{go / squeeze through the gap}, \w{pass between the obstacles}; \w{squeeze sideways through the narrow gap / the narrow slit / the tight gap} & none & Lateral squeeze through gap \\
    Traverse corridor & \wb{go through the corridor}, \w{pass / walk through the narrow corridor}, \w{walk down the narrow passage}; \w{follow the narrow hallway to its (the) far end}, \w{follow the slim hallway to its far end} & none & Follows corridor centerline \\
    \tabmid
    \benchgroup{Object Grasp and Place (Dex3 Hands)} \\
    Table pick and hold & Free-form prompts (\eg, \wb{pick up the thing from the table and hold it}), 10 templates (\eg, \w{lift \cslot{object} up from the table and keep it held in your hand}, including approach-then-pick variants); 28 paraphrases (\eg, \w{from the table, lift \cslot{object} and keep it held up above the table}) & none & Ends standing with object held \\
    Floor pick and hold & Prompts (\eg, \wb{pick the thing up off the ground}), 10 templates (\eg, \w{pick up \cslot{object} from the floor at your feet and hold it close}, including approach-then-pick); 28 paraphrases (\eg, \w{at your feet on the floor, gather \cslot{object} up and hold it clear of the floor}) & none & Squat/kneel pick, ends standing \\
    Floor to table & Prompts (\eg, \wb{put the object that is on the floor onto the table}), 8 templates (\eg, \w{set \cslot{object} down on the table after picking it up from the floor}); 16 paraphrases (\eg, \w{move \cslot{object} from the floor and set it down on the table top}) & none & Controlled place, release, and retract \\
    Table to bin & Prompts (\eg, \wb{dispose of the object in the bin on the table}), 8 templates (\eg, \w{toss \cslot{object} from the table into \cslot{bin} that stands on the same table}); 16 paraphrases (\eg, \w{on the table top, pop \cslot{object} in \cslot{bin} that sits next to it}) & none & Deposits into tabletop bin \\
    Floor to bin & Prompts (\eg, \wb{throw away the can lying on the ground}), 8 templates (\eg, \w{throw \cslot{object} from the floor into \cslot{bin} that stands on the floor}); 16 paraphrases (\eg, \w{using \cslot{bin} standing on the floor, dump \cslot{object} lying on the floor into it}) & none & Both feet planted during drop \\
    \tabmid
    \benchgroup{Box Transportation (Rubber Hands)} \\
    Floor to support & \wb{pick up \cslot{item} and place it onto the \cslot{support}}; \w{place / position / rest \cslot{item} on top of the \cslot{support}} & none & Carries or steps to support surface \\
    Floor to floor goal & \wb{pick up \cslot{item}, carry it, and place it to the destination}; \w{pick \cslot{item} up off the floor and carry it to the target}, \w{carry \cslot{item} from its spot on the floor to the target} & required & Goal specifies floor drop point \\
    Unstack and carry & \wb{unstack the top box, carry it, and place it to the destination}; \w{carry the topmost box to the target after taking it off the pile}, \w{move the top box to the target by first lifting it off the stack} & required & Lifts top box and delivers to goal \\
    Table to floor & \wb{pick up \cslot{item} and put it on the ground}; goal-conditioned: \w{bring / carry / walk the box across to the goal and leave it there}; unconditioned: \w{lower / take the box off the table (bed) and set it down on the floor right beside it} (likewise for \w{tub}) & optional & Carries to goal (80\%) or sets down beside support (20\%; $g_{\mathrm{xy}}{=}\mathbf{0}$ in Table~\ref{tab:main}) \\
    Pick and hold & \wb{hold the item}, \w{hold \cslot{item}}, \w{hold \cslot{item} in hand}, \w{pick up \cslot{item}}, \w{stand still and hold \cslot{item}} & none & Bimanual lift and stationary hold \\
    \tabbottom
  \end{tabularx}
  \par\vspace{2pt}{\scriptsize\raggedright $^\ast$\,\w{pass the obstacle} applies to both platform crossing and narrow-gap traversal; egocentric depth disambiguates the geometry.\par}
  \captionbelowtable
\end{table*}

\looseness=-1 \noindent\textbf{Live command switching and yaw-frame goal gating.}
Table~\ref{tab:app-commands} lists all behaviors and phrasings of \mbox{SIMON Planner}.
At each 5\,Hz replanning tick, the caller supplies a natural-language command $\ell$—replaceable mid-execution—and an optional odometry-frame 2D target, which the planner rotates into its current yaw frame as $g_{\mathrm{xy}}$.
The goal mask is active only for behaviors marked \emph{required} or \emph{optional} in Table~\ref{tab:app-commands} (never during \emph{stand still}, \emph{reset}, or visually grounded object/obstacle tasks where targets are localized directly in depth).
Standard benchmark episodes run 1\,s of \emph{stand still}, execute the task command until completion, and conclude with 3\,s of \emph{reset}.

\section{Sim-to-Real Deployment Stack}
\label{app:deploy}

\subsection{Control Loop and Multi-Rate Sensing}
\label{app:deploy-rates}

\noindent\textbf{Offboard compute and stereo-depth alignment.}
Table~\ref{tab:app-deploy} summarizes the real-time deployment stack on Unitree G1 (Sec.~\ref{sec:data}).
The robot's onboard computer streams synchronized $640{\times}480$ head RealSense stereo-IR pairs and LiDAR-inertial packets to a single offboard laptop running Fast-FoundationStereo~\cite{wen2026fastfoundationstereo} (15\,Hz, TensorRT FP16), \mbox{SIMON Planner} (5\,Hz), \mbox{HERO-S} (50\,Hz, ONNX), and SuperOdometry~\cite{zhao2025resilient} (200\,Hz fusion of 10\,Hz LiDAR scans and 200\,Hz IMU).
Stereo disparity is reprojected directly into the simulated $266{\times}210$ pinhole depth intrinsics with identical 3\,m clipping—requiring no point-cloud meshing, fiducial markers, or real-world fine-tuning—while Qwen3 command embeddings are precomputed offline ($0$\,ms runtime language overhead) and \mbox{HERO-S}'s waist-roll output passes through two cascaded 10\,Hz critically damped low-pass filters.

\begin{table}[t]
  \tablecaption{\textbf{Runtime modules and execution rates of the sim-to-real deployment stack} (hardware compilation details in Appendix~\ref{app:deploy-trt}).}{tab:app-deploy}
  \centering
  \benchfont\scriptsize
  \definecolor{HeadGray}{HTML}{4B5563}
  \setlength{\tabcolsep}{2.8pt}
  \renewcommand{\arraystretch}{1.10}
  \newcommand{\benchhead}[1]{\tabhead{#1}}
  \begin{tabularx}{\linewidth}{@{}l X r >{\hspace{7pt}}l@{}}
    \tabtop
    \benchhead{Module} & \benchhead{Model} & \benchhead{Rate} & \benchhead{Inference} \\
    \tabmid
    Stereo depth & Fast-FoundationStereo~\cite{wen2026fastfoundationstereo} & 15\,Hz & TensorRT FP16 \\
    Depth encoder & DeFM ViT-S/14~\cite{patel2026defm} & 5\,Hz & PyTorch FP16 \\
    Planner & 16-layer DiT, 10 Euler steps & 5\,Hz & TensorRT FP16 \\
    Tracker & \mbox{HERO-S} & 50\,Hz & ONNX Runtime \\
    Odometry & SuperOdometry~\cite{zhao2025resilient} & 200\,Hz & -- \\
    Language & Qwen3-Embedding-0.6B~\cite{zhang2025qwen3embedding} & \multicolumn{1}{c}{--} & Precomputed per command \\
    \tabbottom
  \end{tabularx}
  \captionbelowtable
  \vspace{-4pt}
\end{table}

\subsection{Prefix-Conditioned Real-Time Chunking}
\label{app:deploy-rtc}

\looseness=-1 \noindent\textbf{Seamless 60\,ms chunk handoff without trajectory discontinuities.}
Because DiT generation exceeds a single 20\,ms tracker tick, \mbox{SIMON Planner} employs real-time chunking (RTC) with training-time prefix conditioning~\cite{black2025training}.
During training, 81\% of samples clamp a random 1--10 frame prefix (20--200\,ms) to ground-truth motion at flow time $t_{\mathrm{flow}}{=}1$ with zero prefix loss.
At deployment, each new chunk clamps its first three frames (60\,ms) to the currently executing chunk's scheduled frames over the inference window, guaranteeing $C^0$-continuous reference handoff whenever inference finishes within three 50\,Hz ticks (60\,ms).
Across 802 replanning decisions in a continuous 160\,s apartment run, median end-to-end decision latency was 26.2\,ms (95th percentile: 29.7\,ms), achieving glitch-free handoff within 40\,ms on 99.0\% of ticks and within 60\,ms on 99.8\%.

\subsection{Mixed-Precision TensorRT Compilation}
\label{app:deploy-trt}

\noindent\textbf{Single-graph 10-step DiT execution in 24.8\,ms.}
For hardware deployment, conditioning projections and all 10 Euler integration steps of the DiT are compiled into a single static TensorRT FP16 graph that re-clamps the three RTC prefix frames at every integration step (retaining FP32 strictly inside normalization-statistics reductions to prevent residual-stream overflow).
\looseness=-1 DeFM encodes only the latest depth frame in PyTorch FP16 while caching historical frame tokens, yielding a 24.8\,ms median 5\,Hz decision time on an NVIDIA RTX PRO 5000 Blackwell laptop GPU (TensorRT~10.13).

\section{Real-World Robot Platform and Online Learning Runtime}
\label{app:hardware}

\subsection{Hardware Configuration}

\noindent\textbf{Calibrated Unitree G1 platform.}
All hardware experiments run on a joint-calibrated 29-DoF Unitree G1 humanoid equipped with 3-finger, 7-DoF Dex3 hands for manipulation and rubber hands for crawling and box transportation, driven at 50\,Hz by the deployment stack of Appendix~\ref{app:deploy}.

\subsection{Simulator-Free Online Learning Loop}

\noindent\textbf{Three-stage physical verification cycle.}
During real-world agentic learning at test time (Sec.~\ref{sec:hardware}), simulation is disabled, sessions run Claude Opus~5.5 (low effort: tea can, mini-fridge) or Fable~5.2 (high effort: other four tasks) without fast mode (unsupported by our API), and each hardware trial executes three stages:
\begin{enumerate}
  \item \textbf{Egocentric 3D scene estimation:} From the home stance, a head RGB-D snapshot fits support planes and 3D object/appliance primitives (\eg, cylinders, trays, cabinet bounds, and handle keypoints in the robot frame) to populate $s_0$ while scoring the preceding trial's outcome.
  \item \looseness=-1 \textbf{Zero-cost offline kinematic and safety audit:} Before hardware dispatch, Python checks verify 50\,Hz IK residuals, joint-velocity bounds, reachability, and self/support-plane clearance (plus agent-authored appliance checks).
  \item \looseness=-1 \textbf{Closed-loop execution and diagnostic readout:} Verified references $(R,H)$ execute at 50\,Hz through \mbox{HERO-S}, automatically retracing to the home stance and returning post-trial RGB-D contact sheets alongside phase-aligned SuperOdometry tracking residuals (Fig.~\ref{fig:artifacts}(c)) without external motion capture.
\end{enumerate}

\smallskip\noindent\textbf{Between-trial resets and layout randomization.}
Between trials, an operator resets objects only when displaced, tipped, or dropped.
Rather than replaying one static arrangement, the operator actively varies and randomizes the layout across trials without notifying the agent: routine resets introduce centimeter- to decimeter-scale shifts and orientation changes (and swap floor snack-bag products, positions $0.47$--$0.75$\,m ahead and up to $0.31$\,m right, and shelf groupings across trials), while later trials further introduce harder out-of-distribution placements—left--right mirrored layouts requiring opposite-hand skills (red tea can, flower, book, paper ball), deeper table setbacks, rotated book-row gaps, and added carry-path obstacles (shaded regions in Fig.~\ref{fig:al-time}(b); mini-fridge placement remains fixed).
Because the operator provides no verbal layout cues, SIMON must re-estimate every modified layout solely from the pre-trial head RGB-D snapshot.

\looseness=-1 \smallskip\noindent\textbf{API token and cost breakdown.}
Because \mbox{HERO-S} executes each 50\,Hz trajectory on G1 without runtime VLM calls (\$0 during motion) and a single coding-agent session reuses prompt cache ($>96\%$ cache-read share), real-world test-time learning incurs modest API cost.
Across all six tasks in Table~\ref{tab:real} (bottom), usage is $\sim$203M input tokens (196M cached) and $\sim$1.14M output tokens, totaling $\sim$\$311 at list price (incl.\ server perception): $\sim$\$4.0 on red-tea-can placement with simulation $(E,S)$ (5.16M input, 0.57M/solved layout, 55 turns; vs.\ $\sim$\$3.3--\$4.0 and 5.19M input, 1.04M/solved layout from empty context) and \$43--\$74 per unseen multi-stage task (with general sim $(E,S)$ packs, zero task priors)—\$43 on mini-fridge fetching (30.3M input, 0.15M output, 170 turns), \$61 on paper-ball sweeping (41.5M input, 0.22M output, 200 turns), \$63 on book shelving (28.4M input, 0.23M output, 155 turns), \$67 on flower insertion (43.9M input, 0.27M output, 200 turns), and \$74 on snack restocking (54.0M input, 0.24M output, 238 turns), or $\sim$\$4--\$7/trial.
Table~\ref{tab:real} scores 10 slots/task, excluding Stage-I warm-ups from two-stage counts/times: Mini-Fridge splits door (first 10 of 11: 9/10; 10/11 all) and open-door fetch (4/10); Paper Ball runs 1 warm-up + 10 full (first 10 grasps 9/10 [8/10 full, 9/11 all]; 5/10 ball entry [3/10 w/ brush return]; 89 vs.\ 106\,min all); Flower runs 7 warm-ups + 9 filmed full (9/9 filmed grasps [9/10 slots; 10/10 w/ unfilmed post-swap 10th full after 1 extra warm-up; 14/16 filmed]; 5/10 full [4/9 filmed]); Book runs 1 warm-up + 9 full (9/10 grasps [8/9 full]; 4/9 full scored as 4/10); Snack runs 1 warm-up + 10 full (9/10 full grasps [10/11 all]; 9/10 full, 9/9 given grasp).

\subsection{Real-World Test-Time Agentic Learning Case Studies}
\label{app:rw-al-cases}

Expanding on Sec.~\ref{sec:hardware} (Fig.~\ref{fig:al-process}; Table~\ref{tab:real}), we trace all six G1 tasks.
Each session accumulates 6--23 verified experience rules ($1.8$--$11.7$\,KB) and 2--4 parameterized skills ($1.8$--$5.2$\,KB; $3.6$--$16.8$\,KB total, plus 13--22 Python scripts), cutting mean deliberation from $17.4$ to $4.9$\,min over Trials~6--10 (Fig.~\ref{fig:al-time}) with zero weight updates.

\looseness=-1 \smallskip\noindent\textbf{1) Red tea can placement (9/10 with sim context vs.\ 5/10 empty context; Fig.~\ref{fig:al-process}(a)).}
Without simulation priors, early grasps at closure $0.75$ wrapped only the near side of the $14.4$\,cm cylinder, tipping the can at lift (Trial~2) and letting it pivot during a $2.4$\,s carry (Trial~3, after an offline collision check rejected a candidate edit).
On Trial~4, SIMON raised closure to $0.90$, shifted the palm $1.5$\,cm forward for full wrap, elevated the carry, and slowed transport to $3.5$\,s for the first upright placement; it mirrored the skill to the left hand on Trial~5 and turned the torso for a far layout on Trial~6 (5/10; $1.04$M input tokens/solved).
When seeded with simulation grasp-and-place $(E,S)$ ($176$ lessons, $54$ skills, $142.7$\,KB), opposed-thumb wrapping and slow set-down transferred immediately—solving Layout~1 on Trial~1 in $1.1$\,min (vs.\ $20.6$\,min Trial~1 mean on the five unseen tasks), lifting success to \textbf{9/10} (incl.\ 1 rim-leaning operator-confirmed pass; 8/10 by agent alone), and halving token cost ($0.57$M/solved).
Hardware trials overrode mismatched simulation constants: releasing $1$--$2$\,cm above the tray floor failed G1's $0.5$\,cm wrist clearance check ($-0.1$\,cm) and was rewritten to $3$\,cm above the rim, side-grasp gap was tightened from $3$\,cm (miss) and $1.5$\,cm (thumb jam) to $2$\,cm, and top-border clipping on deep-tray cans prompted full-frame checks.
\emph{Learned skills:} mirrored left/right cylindrical side-grasp and slow-carry placement with $0.90$ preload and calibrated rim clearance.

\looseness=-1 \smallskip\noindent\textbf{2) Mini-fridge opening and low-shelf retrieval (Stage~I 9/10, Stage~II 4/10; Fig.~\ref{fig:al-process}(b)).}
On Door Trial~1, the door swung open, but the retracting arm swept it shut; SIMON retracted over the inner edge on Trial~2, pulled to ${\sim}95^\circ$ on Trial~3, and merged both into a closed-door two-pull $95^\circ$ opener from Trial~4 (9/10 Stage~I; Stage~II fetches from open door).
During low-shelf fetching, squat-reach Trial~1 overshot $2$--$3$\,cm beyond the can axis and tipped it; SIMON compensated by planning the wrist $5.5$\,cm short on Fetch Trial~2 (lifting the can) and $7.5$\,cm short with a $40^\circ$ hand roll by Trial~5 to clear the cabinet ($3.4\times$ faster deliberation).
Remaining Stage~II misses reflect an open-loop ceiling: the $3$\,cm top-grasp tolerance matches the $3.4$\,cm pelvis odometry spread across deep squats.
\emph{Learned skills:} two-pull $95^\circ$ door opener with inner-edge retraction and foot-locked squat-IK retriever ($5.5$--$7.5$\,cm bias, $40^\circ$ roll).

\looseness=-1 \smallskip\noindent\textbf{3) Bimanual paper-ball sweeping (Stage~I 9/10, Stage~II 5/10; Fig.~\ref{fig:al-process}(c)).}
After establishing bimanual tool grasps (9/10), dispatch~3 (Trial~2) pinched the brush mid-handle with three fingertips; bristle friction at the lip torqued the brush $\sim 50^\circ$ in-hand and stalled the sweep.
On dispatch~5 (Trial~4), SIMON switched to a form-closure finger hook under the brush neck (no pinch), driving a straight $20$\,cm push over the lip without twist, and added vertical lift and brush return as a motion-quality objective after Trial~5, succeeding from dispatch~8 (Trial~7; 5/10 scored by ball in pan, 3/10 w/ brush return; misses came from unchased lateral rolls).
\emph{Learned skills:} dustpan stabilizer with neck-hooked brush grip, $20$\,cm lip-clearing sweep, and vertical lift.

\looseness=-1 \smallskip\noindent\textbf{4) Narrow-vase flower insertion (Stage~I 9/10, Stage~II 5/10; Fig.~\ref{fig:al-process}(d)).}
Grasp-only Trial~1 pinched $11$\,cm from the stem tip and lifted only the light end; Trial~3 shifted to $22$\,cm near the center of mass to lift the full flower (9/10 Stage~I).
Blind insertion on Trial~2 (reusing a pre-grasp stem pose at $18^\circ$ tilt) caught the $4.5$--$9$\,cm rim and tipped the light vase.
Combining a mid-trial head-camera pause (from Trial~3) with step-frame bias alignment on Trial~5 fit the 3D stem tip, axis, and vase rim in depth for a $10^\circ$-tilt, $7$\,cm insertion (5/10 overall; misses came from $1.8$--$3.0$\,cm cross-body lateral lag during descent and shoulder-pitch winding telemetry reaching $148^\circ\text{C}$ under $12$\,N$\cdot$m holds).
\emph{Learned skills:} $22$\,cm CoM stem grasp, mid-trial depth stem/rim estimator, and aligned $10^\circ$/$7$\,cm insertion routine.

\begin{table*}[t]
  \tablecaption{\textbf{Architectural and capability comparison of SIMON with concurrent agentic robot learning frameworks.}
    \emph{Data Gen.}: unattended \$0-LLM dataset synthesis for policies; \emph{Sim-to-Real}: real-humanoid transfer via per-task \emph{code}, visuomotor \emph{DiT}, or context $(E,S)$; \emph{Real AL}: online humanoid-hardware learning ($^{\ast}$real fixed/wheeled arms only; sim humanoid); \emph{Retarget.}: rollout-revised retargeting ($^{\dagger}$our G1 adaptation via AGILE~\cite{zhao2026agile} + arm IK).}{tab:app-concurrent}
  \centering
  \benchfont\fontsize{6.45}{7.55}\selectfont
  \setlength{\tabcolsep}{2.3pt}
  \renewcommand{\arraystretch}{0.94}
  \newcommand{\benchhead}[1]{\tabhead{#1}}
  \newcommand{\subhead}[2]{\textcolor{tabAccent}{\bfseries\begin{tabular}[b]{@{}c@{}}#1\\[-1.5pt]#2\end{tabular}}}
  \newcommand{\benchgroup}[1]{%
    \multicolumn{9}{@{}l@{}}{\fontsize{6.35}{7.4}\selectfont\tabgroup{#1}}}
  \begin{tabularx}{\linewidth}{@{}l >{\raggedright\arraybackslash}p{0.155\linewidth} >{\raggedright\arraybackslash}X >{\raggedright\arraybackslash}X >{\raggedright\arraybackslash}p{0.136\linewidth} c c c c@{}}
    \tabtop
    & & & & & \multicolumn{4}{c}{\benchhead{\textsc{Downstream Regimes \& Hardware}}} \\
    \benchhead{Method} & \benchhead{Motion / External Priors} & \benchhead{Synthesized Representation}
      & \benchhead{Physical Verification \& Feedback} & \benchhead{Cross-Task Persistence}
      & \subhead{\$0-LLM}{Data Gen.} & \subhead{Sim-to-}{Real} & \subhead{Test-Time}{Real AL} & \subhead{Motion}{Retarget.} \\
    \tabmid
    \benchgroup{Decoupled Skill-Discovery and Per-Task Code-Policy Agents} \\
    ASPIRE~\cite{lu2026aspire}$^{\dagger}$
      & Learned walker~\cite{zhao2026agile} + arm IK
      & Decoupled walk vel.\ + arm IK skill scripts
      & Sim rollout checks \& failure traces
      & Skill library
      & \xmark & \xmark & \xmark & \xmark \\
    HuGo~\cite{choi2026hugo}
      & Frozen WBC command API
      & Per-task closed-loop WBC command script
      & Rollout trajectories \& selected video frames
      & \xmark\ (per-task script)
      & \xmark & \cmark\,(code) & \cmark & \xmark \\
    AGenCode~\cite{liu2026agencode}
      & Online web search priors
      & Per-task low-level code policy ($o_t{\mapsto}a_t$)
      & Sim training-instance rollout feedback
      & \xmark\ (per-task script)
      & \xmark & \cmark\,(code) & \xmark & \xmark \\
    \tabmid
    \benchgroup{Exploration-, Prior-, World-Model-, and Harness-Driven Humanoid Agents} \\
    RAX~\cite{huang2026rax}
      & 3 teleop demos (or 0-act.\ var.)
      & Compiled 50\,Hz ref.\ program (heading + joints)
      & Stage-level sim rollouts over local SONIC~\cite{luo2025sonic}
      & Composed session skills
      & \xmark & \xmark & \xmark$^{\ast}$ & \xmark \\
    ATLAS~\cite{ren2026atlas}
      & 1 human video~\cite{shen2024gvhmr,araujo2025gmr} + walker
      & Fixed harness: SAM~3~\cite{carion2026sam} prompts \& grasp params
      & Online session-RL wrist offsets + 1D force
      & \xmark\ (RL reset/task)
      & \xmark & \xmark & \cmark & \xmark \\
    WB-RSI~\cite{zhang2026wbrsi}
      & Traj.\ priors + Wan2.1~\cite{wan2025video} WM
      & 6-mode FSM orchestrator, 6-view sweep, wrist
      & Video WM rollout scoring over SONIC~\cite{luo2025sonic}
      & Segment memory $(D_{\mathrm{succ}},D_{\mathrm{corr}},B_{\mathrm{fail}})$
      & \xmark & \xmark & \cmark & \xmark \\
    InterHarness~\cite{zhu2026interharness}
      & Sparse tracker + grasp checks
      & Skill-composed sim code + executable checks
      & VLM critic on rendered rollouts $\to$ checks
      & Skill \& check library
      & \cmark & \xmark & \xmark & \xmark \\
    \tabmid
    \oursrow \textbf{SIMON (Ours)}
      & \textbf{None} (offline, 50\,Hz from scratch)
      & \textbf{Open-ended 50\,Hz $\prog(x)$, perception \& solvers}
      & \textbf{\mbox{HERO-S} $(\dBase,\dEE)$ residuals / real RGB-D}
      & \textbf{Language RSI $(E,S)$ \& tools}
      & \textbf{\cmark} & \textbf{\cmark\,(DiT or $(E,S)$)} & \textbf{\cmark} & \textbf{\cmark} \\
    \tabbottom
  \end{tabularx}
  \captionbelowtable
\end{table*}

\looseness=-1 \smallskip\noindent\textbf{5) Book shelving into a narrow gap (Stage~I 9/10, Stage~II 4/10; Fig.~\ref{fig:al-process}(e)).}
Cross-body reaches landed $3.9$\,cm aside / $3.1$\,cm high on Trial~1 (one-finger hold) and $4.5$\,cm aside / $4.4$\,cm high on Trial~4, letting the book twist out of the pinch and fall flat.
Joint logs on Trial~4 exposed a hardware stop: cross-body shoulder roll stalled at $9^\circ$ ($-9.2^\circ$ torso-adduction limit) vs.\ $31^\circ$ commanded.
On Trial~5, SIMON shifted stance with an upright waist and upper arm beside the torso, tightening landing accuracy to $1.4$\,cm aside / $0.8$\,cm high with a two-finger pinch and seating the book upright against the bookend (4/10 overall; remaining misses reflected near-zero torsional stiffness of top pinches—a $1$\,cm offset tilts $\sim 11^\circ$ and grazes spin $60^\circ$—and an early return-to-ready path sweeping the bookend).
\emph{Learned skills:} side-arm book grasp avoiding shoulder-roll stop, upright gap insertion, and clear-of-bookend retraction.

\looseness=-1 \smallskip\noindent\textbf{6) Floor snack-bag restocking (Stage~I 9/10, Stage~II 9/10; Fig.~\ref{fig:al-process}(f)).}
With the top shelf occluded at start, SIMON walked forward on Trial~1 and added a waist-pan shelf scan for matching categories.
On Trial~4, it inserted a pre-pick look-down depth check measuring 3D bag corners ($0.38$\,m ahead, $0.22$\,m right) to cancel $6$--$7$\,cm of drift over $\sim 3$\,m walks.
On Trial~7, reaching in front of the knee deflected the wrist $7.5$\,cm aside / $5$\,cm high; routing outboard of the knee from Trial~8 (shown on Trial~9) cut error to $<1$\,cm / $3$\,cm and placed the bag beside its group (\textbf{9/10} both stages).
\emph{Learned skills:} walk-and-pan occluded-shelf recognition, look-down drift cancellation, outboard-of-knee floor grasp, and matched placement.

\section{Agentic Motion Retargeting Protocol and Ablations}
\label{app:retarget}

\looseness=-1 \noindent\textbf{Benchmark setup and model-based RL evaluation.}
We evaluate all 53 large-box clips of OMOMO~\cite{li2023omomo} Subject~16 in OmniRetarget's split~\cite{OmniRetarget25} (Fig.~\ref{fig:retarget}), preserving unscaled $1.0\times$ box geometry across all baselines (vs.\ UMR's~\cite{cao2026umr} default $0.77\times$ scale).
Each reference trains per-clip model-based RL trackers~\cite{liao2026supermimic} in MuJoCo Warp under matched rewards, randomizations (box mass $0.1$--$2.0$\,kg, CoM $\pm 8$\,cm, inertia $50$--$150\%$), and terminations ($>1.0$\,m/$45^\circ$ box, $>0.5$\,m torso-height, $>0.25$\,m ankle/wrist-height, or fall), scored over $53\times 3\times 512=81{,}408$ rollouts/checkpoint.

\looseness=-1 \smallskip\noindent\textbf{Rollout-medoid distillation and update-schedule ablations.}
Each update ($r^{(k)}\to r^{(k+1)}$) rolls out 128 episodes, averages $\le 16$ medoid-nearest successes (or 8 longest rollouts if $<8$ pass), 4\,Hz low-pass filters, and warm-starts RL.
Against fixed-reference controls trained for the same $6\text{K}+3\text{K}+3\text{K}=12\text{K}$ steps ($82.8\%\to 86.0\%$ SIMON; $88.9\%\to 91.4\%$ OmniRetarget), two updates lift tracking to \textbf{90.8\%} and \textbf{93.4\%} ($+4.8/+2.1$ unrounded pts; paired 95\% bootstrap: $[1.5\%,6.7\%]$ / $[0.1\%,6.3\%]$ at 9K; $[-0.2\%,10.2\%]$ / $[-0.8\%,4.4\%]$ at 12K).
A finer three-round $6\text{K}+3\times 2\text{K}=12\text{K}$ schedule reaches $84.3\%\to 89.0\%\to 88.4\%$ (SIMON) and $90.8\%\to 92.5\%\to 90.4\%$ (OmniRetarget), saturating at two updates.

\section{Comparison with Concurrent Work}
\label{app:concurrent}

{\tolerance=2500\emergencystretch=1.5em\looseness=-1 Table~\ref{tab:app-concurrent} compares SIMON with concurrent agents:\par}
\begin{enumerate}\setlength{\itemsep}{0pt}
  \item \looseness=-1 \textbf{Zero-prior offline synthesis vs.\ external priors:} ASPIRE~\cite{lu2026aspire} ($-21.9$ pts, Table~\ref{tab:synthesis}) and HuGo~\cite{choi2026hugo} command decoupled walkers or WBC APIs, AGenCode~\cite{liu2026agencode} uses web search, RAX~\cite{huang2026rax} uses 3 teleop demos/task on HumanoidArena (dropping w/o actions), ATLAS~\cite{ren2026atlas} needs a human video~\cite{shen2024gvhmr,araujo2025gmr}, and WB-RSI~\cite{zhang2026wbrsi} uses trajectory priors and a Wan2.1~\cite{wan2025video} WM; SIMON authors coupled 50\,Hz code offline from scratch.
  \item \looseness=-1 \textbf{Full-body programs vs.\ fixed harnesses or policies:} ATLAS and WB-RSI restrict outputs to SAM~3~\cite{carion2026sam} grasp harnesses or a 6-mode FSM, while AGenCode writes direct action scripts ($o_t{\mapsto}a_t$); SIMON authors 50\,Hz kinematic programs $\prog(x)$, active perception, and solvers (\eg, Clarabel SOCP~\cite{goulart2024clarabel}).
  \item \looseness=-1 \textbf{Spatial residuals vs.\ local trackers, RL, or WMs:} RAX and WB-RSI run over local SONIC~\cite{luo2025sonic} (no root translation), ATLAS trains per-task wrist RL, and InterHarness~\cite{zhu2026interharness} turns VLM critiques into checks; SIMON diagnoses spatial residuals $(\dBase,\dEE)$ over frozen global \mbox{HERO-S} (RGB-D + SuperOdometry on G1).
  \item \looseness=-1 \textbf{Language RSI and \$0 compilation vs.\ per-task scripts:} HuGo, AGenCode, and ATLAS reset scripts or RL per task, and ATLAS/WB-RSI query VLMs/WMs online; SIMON distills $(E,S)$ and compiles \$0-LLM \mbox{SIMON-Gen} to train a 5\,Hz DiT.
  \item \looseness=-1 \textbf{Unified scope:} Unlike sim-humanoid RAX/InterHarness or online-only ATLAS/WB-RSI, SIMON unifies sim-to-real, real-world AL, and retargeting (Secs.~\ref{sec:data}--\ref{sec:retarget}).
\end{enumerate}

\section{Why Do as \texorpdfstring{``SIMON Says''}{"SIMON Says"}}
\label{app:name}

\looseness=-1 In the classic children's game \emph{Simon Says} (\eg, \emph{Jacques a dit}, \emph{O'Grady says}), a leader—``Simon''—issues movement commands that players execute whenever prefaced by ``Simon says''~\cite{wiki2026simonsays}.
Our title, \emph{Do as SIMON Says}, pairs the acronym for agentic \textbf{S}elf-\textbf{I}mproving \textbf{M}oti\textbf{on} synthesis with this physical contract: given a natural-language command, SIMON writes, verifies, and continually refines the 50\,Hz whole-body motion program specifying \emph{how} to move, and the humanoid executes what SIMON says—in simulation and in the real world alike.

\end{document}